\documentclass[10pt,twocolumn,letterpaper]{article}
\usepackage[pagenumbers]{cvpr}

\usepackage{cuted} 

\usepackage{currfile} 

\usepackage{caption} 

\newtheorem{proposition}{Proposition}

\usepackage{tikz,amssymb}
\usetikzlibrary{arrows.meta,shapes.geometric}
\definecolor{probeink}{HTML}{49403B}
\definecolor{probemem}{HTML}{A16F54}
\definecolor{probememfill}{HTML}{F3E4D7}
\definecolor{probegen}{HTML}{927682}
\definecolor{probegenfill}{HTML}{F1E8EC}
\definecolor{probewarm}{HTML}{A58B53}
\definecolor{probewarmfill}{HTML}{F6F0DF}

\newcommand{\probeimage}[2]{\includegraphics[width=#1\linewidth]{figures/probing/#2}}

\usepackage{float}

\usepackage{placeins}

\definecolor{cvprblue}{rgb}{0.21,0.49,0.74}
\usepackage[pagebackref,breaklinks,colorlinks,allcolors=cvprblue]{hyperref}
\def\confName{CVPR}
\def\confYear{2027}

\title{From Pixels to Structure: Compact State-Space Memory for Video World Models}
\author{
  Qinwei Ma$^{1}$\thanks{Equal contribution. Contact: \texttt{qinweimartin@gmail.com}, \texttt{gumq24@mails.tsinghua.edu.cn}.} \quad
  Meiqi Gu$^{2}$\footnotemark[1] \quad
  Jingzhe Shi$^{3}$ \\
  Yinqi Lai$^{2}$ \quad
  Hazel Yim-Hei Chan$^{2}$ \quad
  Alex Lamb$^{1}$ \\[6pt]
  {\normalsize
    $^1$College of AI, Tsinghua University \quad
    $^2$IIIS, Tsinghua University \quad
    $^3$ECE, Princeton University
  }
}

\begin{document}
\maketitle
\begin{abstract}

Video world models predicting agent views should have effective memory of the space. Past image views offer abundant visual evidence for the world but each capturing only a partial view, requiring the world model to extract the underlying shared environment: its layout, appearance, and geometry: these are naturally compacted. 
However, existing DiT-based world models might be limited by transformer algorithm capacity, with no prior designed for such compact nature. A question comes: can these models be  augmented with light and compressed representations that offer extracted and useful information about the environment?
We introduce state-space memory to learn such an accumulated representation implicitly and use it to condition a diffusion world model alongside visual context. Context frames provide detailed visual evidence, while state-space memory learns to represent the underlying environment structure shared across views. We evaluate our approach across video world modeling settings and observe improved generation quality. These findings point toward video world models that learn to remember the shared world behind their observations, motivating memory representations grounded in the underlying structure of visual experience.
\end{abstract}

\begin{figure*}[t]
  \centering
  \includegraphics[width=.492\textwidth]{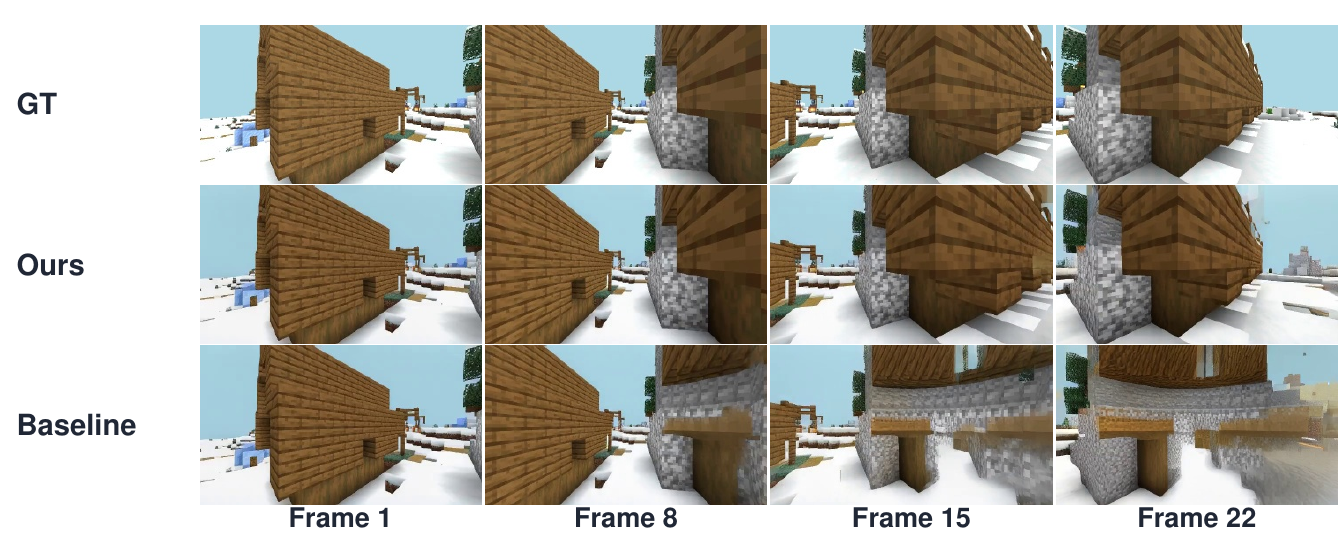}\hfill
  \includegraphics[width=.492\textwidth]{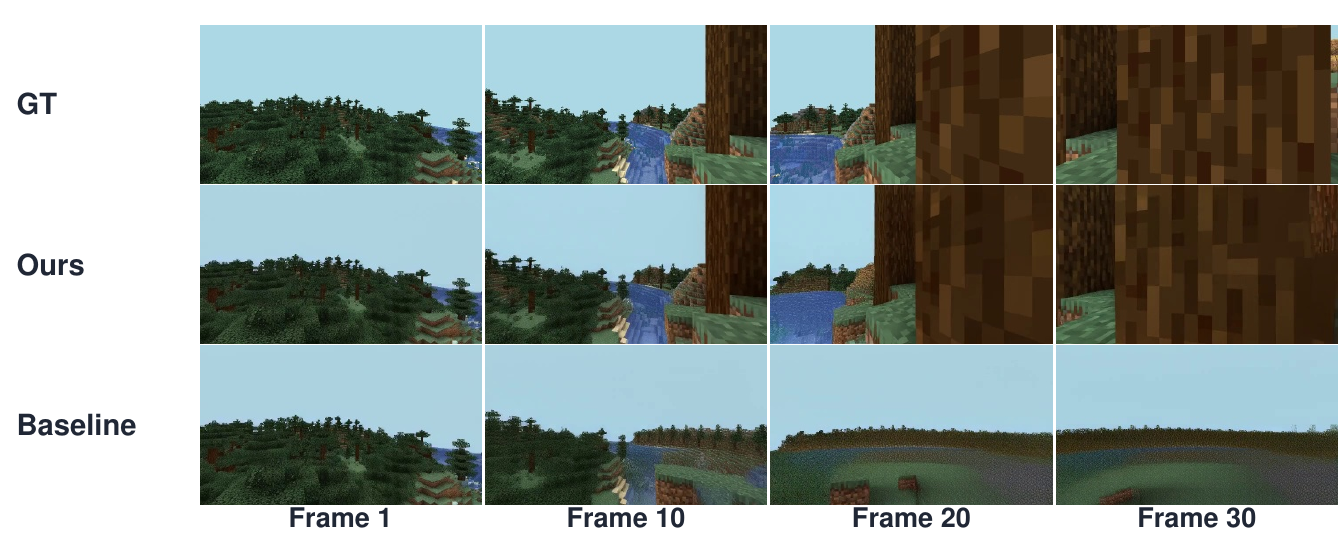}
  \caption{On the same trajectories, ours preserves terrain and scene layout more faithfully than the baseline as the camera returns. Columns align generated views with ground truth at the same frames; see Sec.~\ref{sec:setup} for evaluation details.}
  \label{fig:exp-oasis-main-samples}
\end{figure*}

\section{Introduction}
\label{sec:intro}

Video world models such as Genie, DIAMOND, and Oasis generate controllable visual environments~\cite{bruce2024genie,alonso2024diamond,oasis2024}. To sustain a consistent world as an agent moves, they must relate changing, partial 2D views to a shared environment. Its layout, appearance, and geometry connect observations across time, suggesting that memory can summarize what these views reveal together. Explicit frame context preserves rich visual evidence, but does not itself provide an accumulated representation of this shared structure~\cite{wu2025spatialmemory}. How can a world model learn a compact memory of the environment that complements the details in its context frames?

Recent memory mechanisms make these relationships accessible in different ways. WorldMem stores historical images with states such as poses and timestamps, using these explicit cues in transformer attention to relate retrieved observations to the target view~\cite{xiao2025worldmem}. Long-term spatial memory makes scene structure explicit: Wu et al.~\cite{wu2025spatialmemory} maintain a persistent point cloud and condition generation on its renderings, together with recent and historical images. This introduces a geometric prior through a chosen 3D representation and a separate reconstruction model used to update it. The shared structure behind observations is useful, but must its representation be supplied in this form? We explore how self-supervised learning can turn visual history into useful state-space memory that fits video world-model architectures, with minimal additional priors or task-specific engineering.

State-space models offer a way to accumulate such a representation through recurrent updates. Mamba makes these updates input-dependent, allowing incoming content to affect what is retained~\cite{gu2023mamba}. For video world modeling, Po et al.~\cite{po2025longcontext} combine block-wise Mamba scans with local attention in a diffusion backbone and evaluate spatial retrieval and reasoning. We learn a separate \emph{state-space memory} branch through self-supervised prediction and adapt it to condition an existing diffusion generator alongside visual context. Integrations with Oasis and WorldMem demonstrate improved generative quality and memory capabilities with both local observations and retrieved historical references. Figure~\ref{fig:exp-oasis-main-samples} shows examples of improved visual consistency when revisiting the same environment.

Beyond demonstrating effectiveness, we investigate what makes state-space memory useful for video generation. Our analyses show that state-space memory retains coarse environmental structure and helps the generator locate and use relevant evidence in its context frames, which supply detailed appearance. This structure persists even after earlier images leave the visual context, but is insufficient to recover their visual details directly without the relevant context frames.

Increasing memory token width improves generation over part of the tested range, including sharp improvements at some widths, but further increases are not consistently beneficial. Stronger standalone prediction and more clearly decodable spatial information likewise do not necessarily translate into better downstream generation. Together, these findings suggest that useful memory is shaped not only by what it retains, but also by how it helps the generator use visual evidence.

Our contributions are:

\begin{itemize}
    \item \textbf{Complementary state-space memory.} We introduce a recurrent memory branch learned through self-supervised prediction and jointly adapted to condition diffusion world models alongside explicit visual context.
    \item \textbf{Effectiveness across benchmarks and settings.} We demonstrate improved generation quality and memory capabilities on LoopNav and Memory Maze, across diffusion Transformer and U-Net backbones. Combining our memory with WorldMem further shows its complementary value alongside explicit historical-frame retrieval.
    \item \textbf{Understanding what makes memory useful.} Through controlled ablations and probing, we examine what memory retains and how it helps the generator use available visual evidence. We identify differences between standalone prediction, decodable spatial information, and downstream generation quality, and use an explanatory capacity model to interpret the benefits and limits of increasing memory width.
\end{itemize}

\section{Related Work}
\label{sec:related}

\paragraph{Historical frames as memory.}
WorldMem~\cite{xiao2025worldmem} and Context-as-Memory~\cite{yu2025contextmemory} retrieve historical views, while FramePack~\cite{zhang2025framepack} and WorldPack~\cite{oshima2025worldpack} compress frames to cover longer histories. WorldMem reads retrieved images through state-aware attention; Context-as-Memory concatenates them with generation targets. These methods preserve explicit visual evidence. We study how accumulated state-space memory complements local observations and WorldMem's retrieval bank.

\paragraph{Geometric and learned spatial memory.}
GEN3C uses a persistent 3D cache~\cite{ren2025gen3c}; Wu et al.\ combine a point map with recent and historical frames~\cite{wu2025spatialmemory}. GIM-World learns geometry-supervised memory tokens~\cite{wei2026gimworld}, and SMART combines camera-addressed recurrent slots with visual context~\cite{cetin2026smart}. These methods establish complementary roles for spatial summaries and images. We learn state-space memory through observation prediction and jointly adapt it to the generator.

\paragraph{Recurrent and hybrid video memory.}
Po et al.\ integrate state-space scans with frame-local attention~\cite{po2025longcontext}; LOCI uses recurrent readouts to shape attention to retained observations~\cite{xia2026loci}. StateSpaceDiffuser pretrains a state-space branch through next-latent prediction and freezes it for diffusion conditioning alongside recent frames~\cite{savov2025statespacediffuser}. We examine how jointly adapted state-space memory contributes to generation on held-out LoopNav and Memory Maze maps.

\paragraph{Memory capacity, content, and use.}
Echo-Memory compares storage and readout choices~\cite{king2026echomemory}, while LOCI probes camera decodability and attention~\cite{xia2026loci}. We connect memory width, predictive accuracy, decodable content, and generation utility alongside local or retrieved observations, testing when retained information improves rollouts. Related context--data tradeoffs arise in forecasting~\cite{shi2024timeseriesscaling} and language modeling~\cite{shi2026intrinsicentropy}; our compression--estimation model interprets latent-width trends. Appendix~\ref{sec:related-extended} expands these comparisons and discusses environment knowledge versus online memory.

\section{Method}
\label{sec:method}

\subsection{Overview and preliminaries}
\label{sec:preliminaries}
\begin{figure*}[t]
 \centering
 \includegraphics[width=\textwidth]{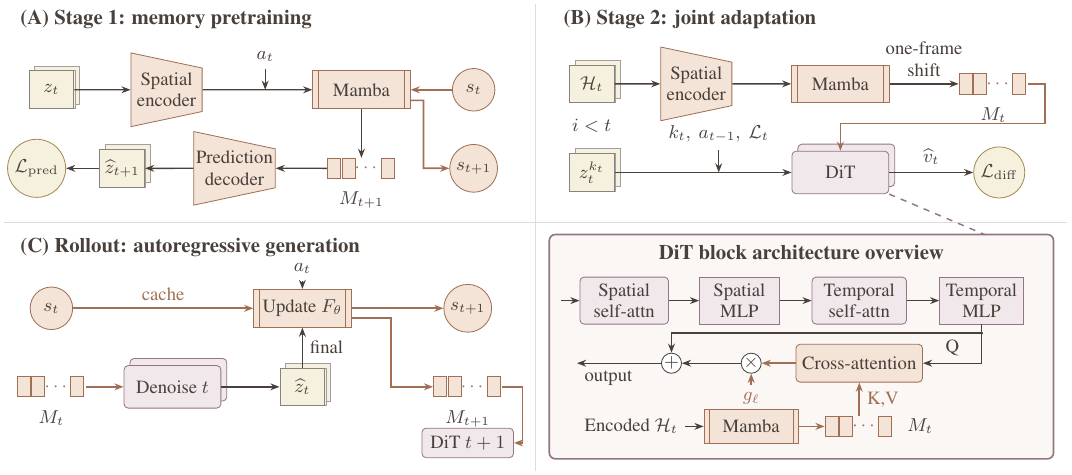}
 \caption{\textbf{Learning and using state-space memory.} (A) Next-latent prediction pretrains memory. (B) Diffusion training jointly adapts memory and DiT using causally shifted tokens. (C) To generate frame $t$, $M_t$ summarizes history through $t-1$ and stays fixed during denoising; the finalized $\widehat z_t$ and outgoing $a_t$ update memory once for $t+1$. Inset: gated cross-attention reads memory tokens into each DiT block.}
 \label{fig:method-pipeline}
 \label{fig:stage2-architecture}
\end{figure*}

Our design couples a recurrent state-space memory with a diffusion generator's explicit visual context. Figure~\ref{fig:method-pipeline}(A--C) summarizes memory model training, joint adaptation, and autoregressive generation. Frames $x_t$ are encoded as VAE latents $z_t=E(x_t)$~\cite{rombach2022ldm}; $a_t$ is the outgoing action from $t$ to $t+1$. Mamba~\cite{gu2023mamba} accumulates inputs $u_t$ through input-dependent state-space updates, schematically
\begin{equation}
 h_t=\overline A_t h_{t-1}+\overline B_t u_t,
 \qquad y_t=C_t h_t+D u_t.
 \label{eq:ssm-prelim}
\end{equation}
Here $h_t$ is an internal recurrent state and $y_t$ its corresponding output. The DiT~\cite{peebles2023dit} uses diffusion forcing~\cite{chen2024df}, with independently sampled frame noise levels $k_t$:
\begin{equation}
 z_t^{k_t}=\alpha_{k_t}z_t+\sigma_{k_t}\epsilon_t,
 \qquad\epsilon_t\sim\mathcal N(0,I).
 \label{eq:df-prelim}
\end{equation}

\subsection{State-space memory and conditioning}
\label{sec:formulation}
\label{sec:conditioning}
We formulate memory as a recurrent summary of shared environment information that complements visual context, then examine how its capacity affects prediction.

\paragraph{Shared environment, complementary evidence.}
Let $\mathcal H_t=\{(z_i,a_i):i<t\}$ be the observed history. Its views share persistent environment properties $e$, while viewpoint and scene state $q_t$ change:
\begin{equation}
 z_t\sim p(z_t\mid e,q_t),\qquad
 q_{t+1}\sim p(q_{t+1}\mid q_t,a_t,e).
 \label{eq:environment}
\end{equation}
Under the observation and controlled Markov assumptions in Appendix~\ref{sec:predictive-belief}, history determines the next observation through the predictive belief $b_t=p(e,q_t\mid\mathcal H_t)$:
\begin{equation}
 p(z_t\mid\mathcal H_t)=\int p(z_t\mid e,q_t)b_t(e,q_t)\,de\,dq_t.
 \label{eq:belief-prediction}
\end{equation}
The belief admits recursive updates~\cite{kaelbling1998pomdp} (Appendix~\ref{sec:predictive-belief}), motivating a learned summary of predictive information alongside detailed visual observations~\cite{oord2018cpc}:
\begin{align}
 (s_{t+1},M_{t+1})&=F_\theta(s_t,z_t,a_t),
 \label{eq:recurrence}\\
 p(z_t\mid\mathcal H_t)&\approx
 p_\phi(z_t\mid\mathcal L_t,M_t,a_{t-1}),
 \label{eq:predictive-state}
\end{align}
Here $s_t$ is a fixed-size recurrent cache, $M_t$ its emitted spatial tokens, and $\mathcal L_t$ the visual context, including retrieved views where available. Memory summarizes frames before $t$ and stays fixed while $z_t$ is denoised; the completed frame then updates it. Training preserves this causal ordering while allowing noisy history (Sec.~\ref{sec:diffusion-memory}).

Our auxiliary studies connect this motivation to task structure: memory helps predict previously explored locations in a controlled environment, but offers little benefit in two-stage speech and music prediction (Appendices~\ref{sec:synthetic} and~\ref{sec:audio-study}). This suggests that useful memory depends on both shared structure and its relevance to prediction.

\paragraph{An explanatory model of capacity.}
\label{par:capacity-interpretation}
To interpret gains at small latent widths and their eventual saturation or reversal, we model memory's predictive value beyond the generator's existing evidence with a finite linear surrogate~\cite{belkin2020weakfeatures}. Its effective dimension $d$ counts retained predictive directions; latent width counts channels per memory token. Assume a fixed dictionary of Gaussian residual features with $p$ directions, inverse-rank contributions $\lambda_j=c/j$ with $c>0$, and a least-squares reader fitted on $n$ independent samples (Appendix~\ref{sec:theory-assumptions}). For $1\ll d\ll\min(p,n)$, excess squared test risk above the full-history noise floor $\sigma^2$ is approximated by
\begin{equation}
 \mathcal E_n(d)\approx c\log(p/d)+\frac{\sigma^2d}{n}.
 \label{eq:capacity-scaling}
\end{equation}
Compression loss decreases with capacity, while finite-sample estimation cost increases. Their balance explains approximately constant gains per capacity doubling at small widths, followed by diminishing gains and possible reversal; limited readout capacity can also induce saturation. We use this model to interpret the width trends in Fig.~\ref{fig:exp-width}. Assumptions and derivations appear in Appendices~\ref{sec:theory-assumptions}--\ref{sec:theory-scaling}, with empirical sensitivity analysis in Appendix~\ref{sec:deletion-sensitivity}.

\subsection{Two-stage learning}
\label{sec:pretraining}
Training proceeds in two stages: we first train Mamba to predict the next observation, then adapt its representation jointly with the diffusion generator. The first stage learns from observation sequences; the second learns to use that memory alongside visual context.

\paragraph{Stage 1: training the memory model.}
We train Mamba by standard next-frame prediction in latent space. It reads each observation latent $z_t$ and outgoing action $a_t$, recursively updates its state via Eq.~\eqref{eq:recurrence}, and emits $M_{t+1}$. A decoder maps this output to the next-latent prediction:
\begin{equation}
 \widehat z_{t+1}=D_\psi(M_{t+1}),\qquad
 \mathcal L_{\rm pred}=\mathbb E_t\,
 \rho_\beta(\widehat z_{t+1}-z_{t+1}),
 \label{eq:pretrain}
\end{equation}
where $\rho_\beta$ is SmoothL1, averaged over latent coordinates and valid transitions. This loss trains the memory model and decoder.

\paragraph{Stage 2: joint adaptation.}
We initialize memory from Stage 1 and provide its output $M_t$ as an additional condition to the diffusion generator alongside explicit visual context $\mathcal L_t$. We jointly adapt memory and the generator with the diffusion objective:
\begin{equation}
 \begin{aligned}
 \widehat v_t&=\widehat v_\phi(z_t^{k_t};\mathcal L_t,M_t,a_{t-1},k_t),\\
 \mathcal L_{\rm diff}&=\mathbb E_{t,k_t,\epsilon_t}
 \left[w_t\|\widehat v_t-v_t\|^2\right],
 \end{aligned}
 \label{eq:diffusion-loss}
\end{equation}
where $v_t=\alpha_{k_t}\epsilon_t-\sigma_{k_t}z_t$ is the velocity target and $w_t$ is the diffusion loss weight. The inset in Figure~\ref{fig:stage2-architecture} shows the generator's memory interface. Optimization settings for both stages are given in Appendix~\ref{sec:implementation}.

\subsection{Design details}
\label{sec:design-details}
We organize memory spatially, train it to handle noisy histories, and introduce it into the generator through a gated residual interface.

\paragraph{Spatial Mamba.}
Memory must accumulate evidence over time while retaining spatial organization that the diffusion reader can access. A convolutional encoder mixes local spatial features into a grid of tokens, which are fused with the outgoing action $a_t$ and processed by temporal Mamba layers sharing weights across grid positions. The persistent cache holds layerwise SSM and convolutional states, while emitted tokens retain the grid layout for spatial attention.

\paragraph{Mamba-DF.}
\label{sec:diffusion-memory}
To make memory robust to imperfect history during generation, we extend the backbone's diffusion-forcing training to Mamba. Within the training window, Mamba receives the same noise-corrupted frame latents as the denoiser, together with their noise levels. Implementation and inference details are given in Appendices~\ref{sec:implementation} and~\ref{sec:extras}.

\paragraph{Gated residual conditioning.}
To introduce memory gently into the pretrained generator, we add a gated cross-attention residual to each DiT block:
\begin{equation}
 X'_t=X_t+g\,\mathrm{Attn}(Q_t,K_t,V_t)W_O,
 \label{eq:cross-attention}
\end{equation}
where queries come from DiT features and keys and values from memory tokens. The learnable gate $g$ starts near zero and controls the memory contribution. Implementation details are given in Appendix~\ref{sec:implementation}.

\section{Experiments}
\label{sec:experiments}

\subsection{Experimental setup}
\label{sec:setup}
\paragraph{Datasets.}
We use the latest official LoopNav release. There are substantial differences from the earlier version used by most prior work, which prevents direct score comparison with some other related methods. We therefore focus on comparisons under a shared evaluation protocol. LoopNav~\cite{lian2025loopnav} evaluates action-conditioned Minecraft video generation: TURN rotates the camera away and back, ABA retraces an outward path, and ABCA returns by a different route. We test OASIS on TURN, where its recent-frame window must recover earlier views, and WorldMem on all three tasks to assess whether state-space memory complements pose-based retrieval. In Memory Maze~\cite{pasukonis2023memorymaze}, DynamiCrafter~\cite{xing2023dynamicrafter}, a diffusion U-Net, generates first-person maze navigation from a short visual prompt and recorded actions.

\paragraph{Evaluation.}
Both benchmarks use action-conditioned autoregressive generation. We score entire LoopNav returns: OASIS generates at 20 FPS from up to 31 recent frames; WorldMem runs at 10 FPS with up to seven recent frames and eight retrieved references. Memory Maze starts from four ground-truth frames at 3 FPS and generates 15 chunks of 12 frames, each conditioned on the latest four frames. We score all 180 generated frames. Appendix~\ref{sec:exp-protocols} specifies checkpoints, splits, metrics, training, and sampling.

\subsection{Main results}
\label{sec:main-results}
\begin{figure}[t]
  \centering
  \includegraphics[width=\columnwidth]{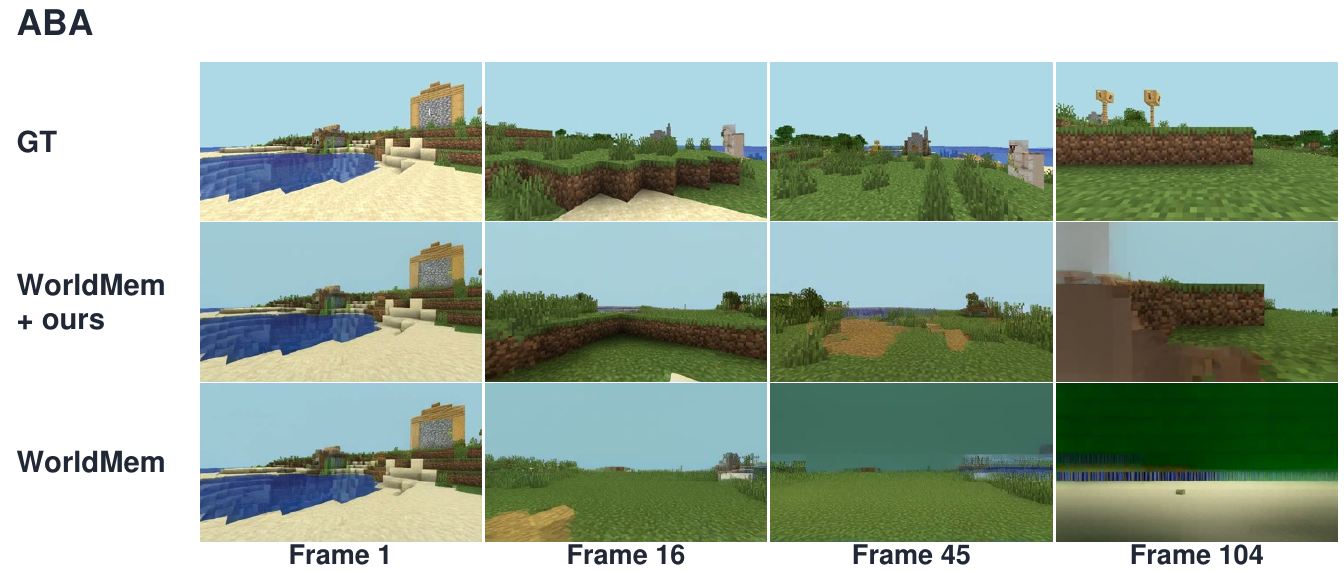}\par
  \includegraphics[width=\columnwidth]{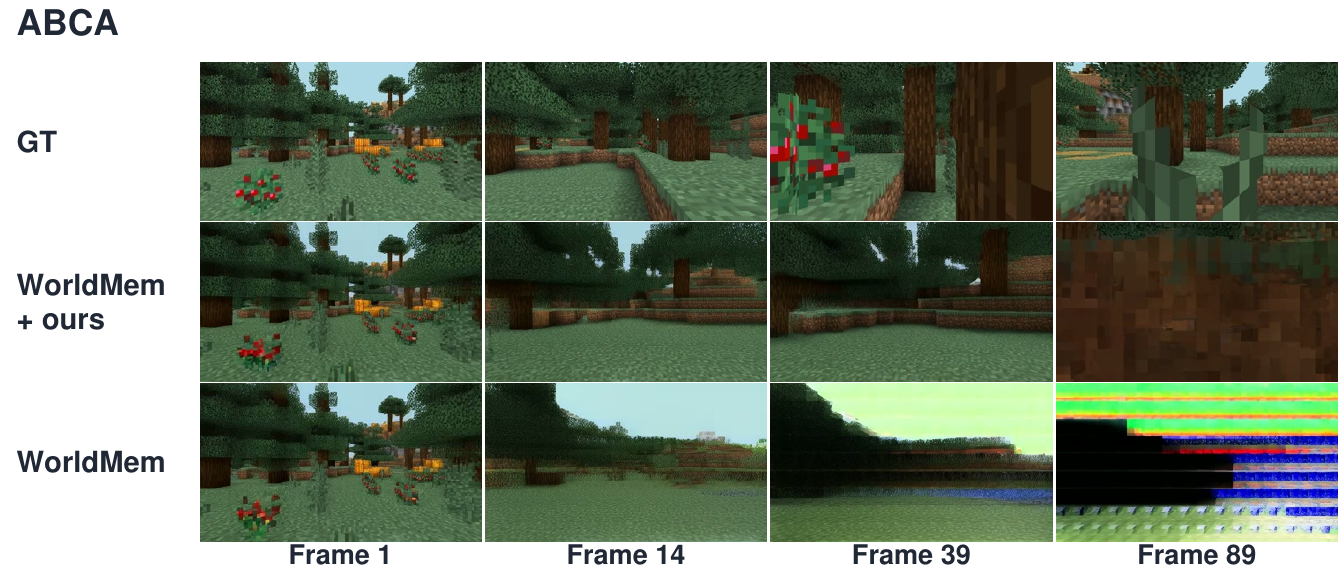}
  \caption{Matched return views on ABA (top) and ABCA (bottom). WorldMem and WorldMem + ours follow the same trajectory with the same retrieval policy; columns align both predictions with ground truth.}
  \label{fig:exp-rollout-samples}
\end{figure}

\begin{figure}[t]
  \centering
  \includegraphics[width=\columnwidth]{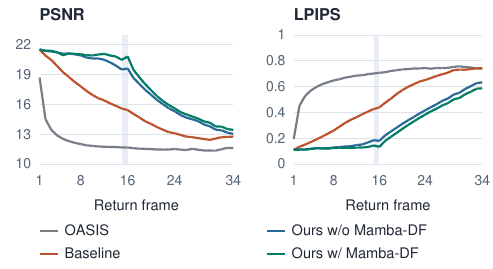}
  \caption{OASIS TURN rollout quality. OASIS denotes the released initialization checkpoint; shading marks the frame 15--16 transition.}
  \label{fig:exp-oasis-curves}
\end{figure}

\begingroup\setlength{\intextsep}{7pt plus 2pt minus 1pt}

\paragraph{OASIS on TURN.}
We first evaluate whether state-space memory helps OASIS reconstruct earlier views during a return. In Fig.~\ref{fig:exp-oasis-curves}\footnote{Per-frame rollout curves in Figs.~\ref{fig:exp-oasis-curves}, \ref{fig:exp-width-by-frame}, and~\ref{fig:exp-fullft-curves} average trajectories reaching each return frame and show only frames reached by more than 24 trajectories.}, the baseline fine-tuned on TURN and our models\footnote{We use $d=2048$ for OASIS to balance quality and cost; larger memories can improve quality at greater computational cost (Sec.~\ref{sec:ablations}).} start at similar quality, but the baseline steadily loses fidelity while memory preserves it through much of the early return. Frame 16 is the last point whose corresponding ground-truth outbound view remains in context; subsequent predictions can no longer rely on that matching real image. This explains the sharp quality drop after the middle of the return, for all methods. The gains from our method are also reflected in the aggregate results in Table~\ref{tab:exp-oasis-main}. Mamba-DF further improves the trajectory (examples in Fig.~\ref{fig:exp-oasis-main-samples}). Section~\ref{sec:exp-probing} examines how memory and visual context are used during revisits.

\begin{table}[!ht]
  \centering
  \caption{Generation quality on LoopNav TURN.}
  \label{tab:exp-oasis-main}
  \small
  \setlength{\tabcolsep}{1.5pt}
  \begin{tabular}{@{}lrrrr@{}}
    \toprule
    Variant & PSNR $\uparrow$ & SSIM $\uparrow$ & LPIPS $\downarrow$ & DreamSim $\downarrow$ \\
    \midrule
    Released OASIS & 12.315 & 0.4047 & 0.6512 & 0.3498 \\
    Baseline & 16.619 & 0.5022 & 0.3859 & 0.2020 \\
    Ours w/o Mamba-DF & 19.251 & 0.5911 & 0.2178 & 0.0926 \\
    Ours w/ Mamba-DF & \textbf{19.607} & \textbf{0.6009} & \textbf{0.1977} & \textbf{0.0824} \\
    \bottomrule
  \end{tabular}
\end{table}

\begin{table}[!ht]
  \centering
  \caption{WorldMem results on LoopNav.}
  \label{tab:exp-worldmem-main}
  \footnotesize
  \setlength{\tabcolsep}{1.5pt}
  \begin{tabular}{@{}llrrrr@{}}
    \toprule
    Task & Variant & PSNR $\uparrow$ & SSIM $\uparrow$ & LPIPS $\downarrow$ & DreamSim $\downarrow$ \\
    \midrule
    Overall & WorldMem + ours & 14.027 & 0.4082 & 0.5010 & 0.2718 \\
     & WorldMem & 13.414 & 0.4013 & 0.5431 & 0.3581 \\
    TURN & WorldMem + ours & 18.351 & 0.5007 & 0.2083 & 0.0709 \\
     & WorldMem & 18.042 & 0.4914 & 0.2291 & 0.0820 \\
    ABA & WorldMem + ours & 11.494 & 0.3516 & 0.6707 & 0.4021 \\
     & WorldMem & 10.743 & 0.3490 & 0.7256 & 0.5373 \\
    ABCA & WorldMem + ours & 12.236 & 0.3724 & 0.6239 & 0.3424 \\
     & WorldMem & 11.456 & 0.3636 & 0.6747 & 0.4548 \\
    \bottomrule
  \end{tabular}
\end{table}

\paragraph{WorldMem with retrieved references.}
Explicit retrieval supplies earlier images, testing the value of state-space memory when historical evidence is already available. With the same retrieval policy, adding state-space memory improves all three tasks (Table~\ref{tab:exp-worldmem-main}). WorldMem already performs strongly on TURN's fixed-location rotations; larger gains occur on the translated, multi-location ABA and ABCA returns. In Fig.~\ref{fig:exp-rollout-samples}, initially similar views diverge as the return proceeds: ours better retains recognizable terrain and layout. This suggests that retrieving earlier frames is not enough, since relating it to the current view remains a further challenge. A recurrent summary can help the generator use these references alongside its recent context. Appendix~\ref{sec:exp-qualitative} shows the corresponding retrieved frames, local context, and additional returns.

\paragraph{Memory Maze.}
To test the approach across environments and generator architectures, we pair state-space memory with DynamiCrafter diffusion U-Net in Memory Maze. The challenge is sustained chunkwise navigation from a short prompt. Our model improves mean PSNR and LPIPS with half as many Stage~2 updates as the longer-trained baseline (Table~\ref{tab:exp-memmaze-main}); Appendix Table~\ref{tab:exp-memmaze-chunks} provides further analysis.

Together, OASIS, WorldMem, and Memory Maze show that accumulated state-space memory benefits both recent-context and retrieval-based generation across two architectures.

\begin{table}[!ht]
  \centering
  \caption{Generation quality on Memory Maze.}
  \label{tab:exp-memmaze-main}
  \small
  \setlength{\tabcolsep}{2.5pt}
  \begin{tabular}{@{}lrr@{}}
    \toprule
    Variant & PSNR $\uparrow$ & LPIPS $\downarrow$ \\
    \midrule
    Baseline & 17.192 & 0.5045 \\
    \textbf{Ours} & \textbf{18.057} & \textbf{0.4474} \\
    \bottomrule
  \end{tabular}
\end{table}

\endgroup

\subsection{Ablations}
\label{sec:ablations}

\begin{figure}[t]
  \centering
  \includegraphics[width=\columnwidth]{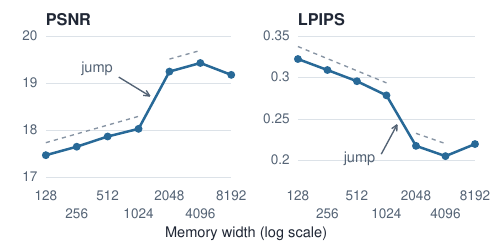}
  \caption{Mean OASIS TURN quality versus memory width (log scale). Dashed endpoint guides show trends within $128$--$1024$ and $2048$--$4096$; arrows mark the intervening jump.}
  \label{fig:exp-width}
\end{figure}

\begin{figure}[t]
  \centering
  \includegraphics[width=\columnwidth]{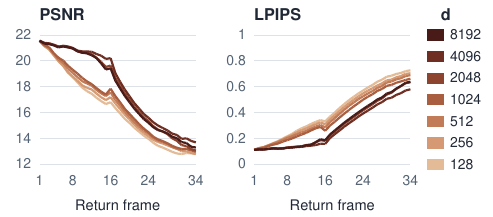}
  \caption{Per-frame OASIS TURN quality across seven memory widths, without Mamba-DF.}
  \label{fig:exp-width-by-frame}
\end{figure}

\paragraph{Memory width.}
\textbf{Wider memory improves generation, but not indefinitely.} We sweep Mamba widths using OASIS on TURN.
Figure~\ref{fig:exp-width} shows three regimes, with gradual improvements in both PSNR and LPIPS at comparable rates over $128$--$1024$ and $2048$--$4096$ on the log-width axis, a signigicant jump from $1024$ to $2048$, and a reversal at $8192$.
Figure~\ref{fig:exp-width-by-frame} shows where these differences emerge during the return rollout.

On the log-width axis, the trends from $128$ to $1024$ and from $2048$ to $4096$ are approximately \emph{linear and parallel}: each doubling yields similar gains in PSNR and roughly similar reductions in LPIPS (Fig.~\ref{fig:exp-width}).
This behavior is consistent with the compression-dominated regime of the capacity model in Sec.~\ref{sec:formulation}: retaining more predictive directions reduces information loss, with approximately constant gains for multiplicative increases in effective capacity.

We observe an intriguing phenomenon: a jump from $1024$ to $2048$ exceeding this smooth trend.
This improvement is much larger than the neighboring per-doubling gains and extends across much of the early and middle return (Figs.~\ref{fig:exp-width} and~\ref{fig:exp-width-by-frame}).
One possible illustration of this jump is its relevance to the output dimension of the projection: the key and value projections each output $1024$ dimensions (which is aligned with the DiT latent size), so when the Mamba width exceeds this certain value, its additional capacity offers more input directions from which these two projections can extract complementary information.

Additional capacity eventually stops helping.
The regular gain at $4096$ reverses at $8192$ (Fig.~\ref{fig:exp-width}).%
\footnote{All Stage~1 runs use BF16, and all Stage~2 runs use FP16 except $d=8192$. At $d=8192$, FP16 produced NaNs at the first Stage~2 step, so this run uses BF16 for Mamba in Stage~2.}
The capacity model in Sec.~\ref{sec:formulation} offers a qualitative explanation: the benefit of retaining additional information can be offset by finite-data estimation cost; limited readout capacity can also cause saturation.
Appendix~\ref{sec:exp-mm-width} reports the complementary Memory Maze sweep as additional evidence that shows the similar phenomenon.

\paragraph{Mamba-DF.} 
With matched noise level descriptor during inference,
\textbf{applying Mamba-DF enables more robust memory} 
(Table~\ref{tab:exp-core-ablations}). We use $k$ to denote the diffusion timestep, a descriptor of the history's noise level. With the same Mamba-DF checkpoint and clean history latents, we evaluate it in two different settings. In the matched setting, we condition Mamba on the low-noise timestep ($k=14$) for past frames inside the current DiT window and earlier frames use $k=0$, matching the timesteps that the OASIS implementation in the LoopNav repository passes to DiT in these frames. In the mismatched setting, all history frames use $k=0$. The history latents remain clean in both settings.
Mamba-DF in the matched setting improves all reported metrics over the one without Mamba-DF, while assigning a clean history descriptor causes a large drop. 
In further experiment,s we use the matched setting unless stated otherwise. Appendix~\ref{sec:extras} details the implementation.

\begin{figure}[t]
  \centering
  \includegraphics[width=\columnwidth]{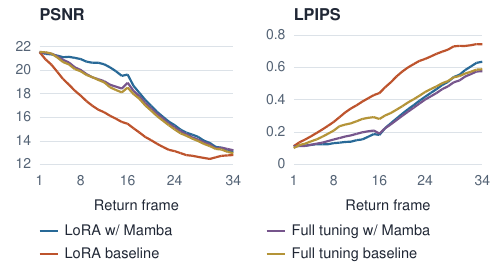}
  \caption{Full fine-tuning and LoRA, each with and without our mamba memory, on OASIS TURN.}
  \label{fig:exp-fullft-curves}
\end{figure}

\paragraph{Full fine-tuning versus LoRA.}
\textbf{With Mamba, LoRA yields better rollout quality than full DiT fine-tuning}, though adding Mamba yields a smaller gain over full fine-tuning baseline than it does under LoRA.
Figure~\ref{fig:exp-fullft-curves} compares each training strategy with its own baseline. On OASIS TURN, the LoRA model achieves better performance on average, especially early in the return frames. Full fine-tuning indeed improves the baseline relative to LoRA, while adding Mamba produces a smaller gain over that baseline. 
We observe that, in the later frames where the backbone model doesn't see the corresponding context, the performance of full-finetuned models quickly catches up and they even outperform the LoRA counterparts. We hypothesize that full fine-tuning might enable the backbone to memorize the common patterns better, making it generate more visually plausible images without the relevant context, even in held-out maps.

\begin{table}[t]
  \centering
  \caption{Mamba-DF and inference noise conditioning.}
  \label{tab:exp-core-ablations}
  \small
  \setlength{\tabcolsep}{1.5pt}
  \begin{tabular}{@{}lrrrr@{}}
    \toprule
    Variant & PSNR $\uparrow$ & SSIM $\uparrow$ & LPIPS $\downarrow$ & DreamSim $\downarrow$ \\
    \midrule
    Ours w/o Mamba-DF & 19.251 & 0.5911 & 0.2178 & 0.0926 \\
    w/ Mamba-DF, $k=0$ & 12.803 & 0.3745 & 0.6385 & 0.2718 \\
    w/ Mamba-DF, $k=14$ & 19.607 & 0.6009 & 0.1977 & 0.0824 \\
    \bottomrule
  \end{tabular}
\end{table}

\paragraph{Other ablations.}
\textbf{Learning memory before adapting it.} Both skipping Stage~1 and freezing Mamba after Stage~1 lead to worse rollouts than our current stage1 then staeg2 training described in Sec.~\ref{sec:pretraining} (see details in Appendix Table~\ref{tab:exp-oasis-ablations}).
\textbf{Does additional access to earlier states help?} Compared with reading a single evolving state, adding a fixed mamba state from before the return brings little improvement, and attending to multiple mamba states in the DiT window also brings no help in rollout quality (Appendix Tables~\ref{tab:exp-oasis-fixed} and~\ref{tab:exp-oasis-temporal}).

\subsection{Probing and Interpretation Studies}
\label{sec:understanding}
\label{sec:exp-probing}

To better understand memory states, we study three questions. We test Stage~2 through history interventions and native attention, and Stage~1 with separately trained probing decoders. This distinguishes information accessible to a probe from information used during generation. Together, these probes connect what memory retains with how the generator uses it.

\paragraph{(PQ1) Is scene-specific information in memory states used by DiT? A: Yes, replacing it with another scene's states worsens performance.}
Replacing Mamba's outbound observations with an equal-length history from another village, while fixing the DiT prefix and target actions, degrades both LoRA and full-tuning rollouts (Table~\ref{tab:exp-prefix-dreamsim}). The drop is larger in closed loop than when reusing the matched rollout's context, indicating amplification through autoregressive feedback. Even a modest initial mismatch can therefore accumulate over a return. Appendix~\ref{sec:exp-prefix-examples} gives a paired example.

\begin{table}[t]
  \centering
  \caption{History mismatch on five TURN trajectories. Paired reuses the matched rollout context.}
  \label{tab:exp-prefix-dreamsim}
  \footnotesize
  \setlength{\tabcolsep}{3pt}
  \begin{tabular}{lrrr}
    \toprule
    Variant & Matched & Closed loop & Paired \\
    \midrule
    \multicolumn{4}{@{}l}{\textit{PSNR $\uparrow$}} \\
    LoRA & 17.45 & 15.91 & 17.20 \\
    Full fine-tuning & 17.73 & 16.31 & 17.59 \\
    \midrule
    \multicolumn{4}{@{}l}{\textit{DreamSim $\downarrow$}} \\
    LoRA & 0.1307 & 0.1777 & 0.1349 \\
    Full fine-tuning & 0.1240 & 0.1451 & 0.1252 \\
    \bottomrule
  \end{tabular}
\end{table}

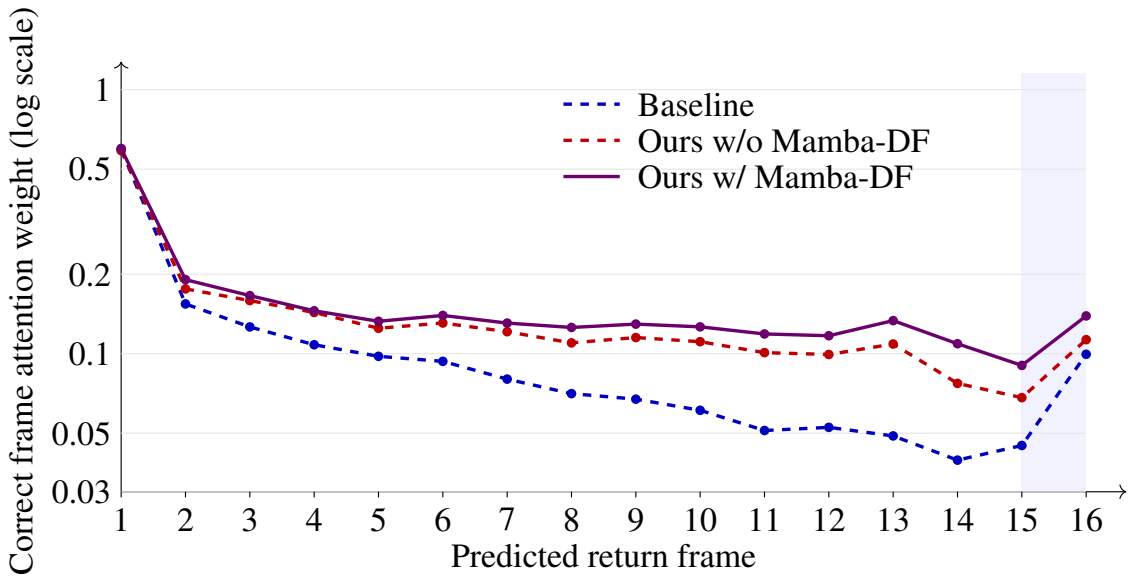
\begin{figure}[htbp]
  \centering
  \captionsetup{font=footnotesize}
  \resizebox{.90\linewidth}{!}{\begin{tikzpicture}[font=\large]
\fill[blue!5] (11.2,0) rectangle (12,5.2);
\draw[->] (0,0)--(12.5,0);
\draw[->] (0,0)--(0,5.35);
\draw[gray!20] (0,0.0000)--(12,0.0000);
\node[left] at (0,0.0000) {0.03};
\draw[gray!20] (0,0.7284)--(12,0.7284);
\node[left] at (0,0.7284) {0.05};
\draw[gray!20] (0,1.7167)--(12,1.7167);
\node[left] at (0,1.7167) {0.1};
\draw[gray!20] (0,2.7051)--(12,2.7051);
\node[left] at (0,2.7051) {0.2};
\draw[gray!20] (0,4.0116)--(12,4.0116);
\node[left] at (0,4.0116) {0.5};
\draw[gray!20] (0,5.0000)--(12,5.0000);
\node[left] at (0,5.0000) {1};
\draw (0.0,0)--(0.0,-.07);
\node[below] at (0.0,-.07) {1};
\draw (0.8,0)--(0.8,-.07);
\node[below] at (0.8,-.07) {2};
\draw (1.6,0)--(1.6,-.07);
\node[below] at (1.6,-.07) {3};
\draw (2.4000000000000004,0)--(2.4000000000000004,-.07);
\node[below] at (2.4000000000000004,-.07) {4};
\draw (3.2,0)--(3.2,-.07);
\node[below] at (3.2,-.07) {5};
\draw (4.0,0)--(4.0,-.07);
\node[below] at (4.0,-.07) {6};
\draw (4.800000000000001,0)--(4.800000000000001,-.07);
\node[below] at (4.800000000000001,-.07) {7};
\draw (5.6000000000000005,0)--(5.6000000000000005,-.07);
\node[below] at (5.6000000000000005,-.07) {8};
\draw (6.4,0)--(6.4,-.07);
\node[below] at (6.4,-.07) {9};
\draw (7.2,0)--(7.2,-.07);
\node[below] at (7.2,-.07) {10};
\draw (8.0,0)--(8.0,-.07);
\node[below] at (8.0,-.07) {11};
\draw (8.8,0)--(8.8,-.07);
\node[below] at (8.8,-.07) {12};
\draw (9.600000000000001,0)--(9.600000000000001,-.07);
\node[below] at (9.600000000000001,-.07) {13};
\draw (10.4,0)--(10.4,-.07);
\node[below] at (10.4,-.07) {14};
\draw (11.200000000000001,0)--(11.200000000000001,-.07);
\node[below] at (11.200000000000001,-.07) {15};
\draw (12.0,0)--(12.0,-.07);
\node[below] at (12.0,-.07) {16};
\draw[blue!75!black,dashed,very thick] plot coordinates {(0.0000,4.2593) (0.8000,2.3357) (1.6000,2.0500) (2.4000,1.8281) (3.2000,1.6843) (4.0000,1.6216) (4.8000,1.4009) (5.6000,1.2203) (6.4000,1.1515) (7.2000,1.0130) (8.0000,0.7617) (8.8000,0.8011) (9.6000,0.6943) (10.4000,0.3934) (11.2000,0.5753) (12.0000,1.7097)};
\fill[blue!75!black] (0.0000,4.2593) circle (1.7pt);
\fill[blue!75!black] (0.8000,2.3357) circle (1.7pt);
\fill[blue!75!black] (1.6000,2.0500) circle (1.7pt);
\fill[blue!75!black] (2.4000,1.8281) circle (1.7pt);
\fill[blue!75!black] (3.2000,1.6843) circle (1.7pt);
\fill[blue!75!black] (4.0000,1.6216) circle (1.7pt);
\fill[blue!75!black] (4.8000,1.4009) circle (1.7pt);
\fill[blue!75!black] (5.6000,1.2203) circle (1.7pt);
\fill[blue!75!black] (6.4000,1.1515) circle (1.7pt);
\fill[blue!75!black] (7.2000,1.0130) circle (1.7pt);
\fill[blue!75!black] (8.0000,0.7617) circle (1.7pt);
\fill[blue!75!black] (8.8000,0.8011) circle (1.7pt);
\fill[blue!75!black] (9.6000,0.6943) circle (1.7pt);
\fill[blue!75!black] (10.4000,0.3934) circle (1.7pt);
\fill[blue!75!black] (11.2000,0.5753) circle (1.7pt);
\fill[blue!75!black] (12.0000,1.7097) circle (1.7pt);
\draw[red!75!black,dashed,very thick] plot coordinates {(0.0000,4.2420) (0.8000,2.5226) (1.6000,2.3774) (2.4000,2.2296) (3.2000,2.0330) (4.0000,2.0986) (4.8000,1.9905) (5.6000,1.8513) (6.4000,1.9178) (7.2000,1.8661) (8.0000,1.7301) (8.8000,1.7072) (9.6000,1.8374) (10.4000,1.3478) (11.2000,1.1704) (12.0000,1.8915)};
\fill[red!75!black] (0.0000,4.2420) circle (1.7pt);
\fill[red!75!black] (0.8000,2.5226) circle (1.7pt);
\fill[red!75!black] (1.6000,2.3774) circle (1.7pt);
\fill[red!75!black] (2.4000,2.2296) circle (1.7pt);
\fill[red!75!black] (3.2000,2.0330) circle (1.7pt);
\fill[red!75!black] (4.0000,2.0986) circle (1.7pt);
\fill[red!75!black] (4.8000,1.9905) circle (1.7pt);
\fill[red!75!black] (5.6000,1.8513) circle (1.7pt);
\fill[red!75!black] (6.4000,1.9178) circle (1.7pt);
\fill[red!75!black] (7.2000,1.8661) circle (1.7pt);
\fill[red!75!black] (8.0000,1.7301) circle (1.7pt);
\fill[red!75!black] (8.8000,1.7072) circle (1.7pt);
\fill[red!75!black] (9.6000,1.8374) circle (1.7pt);
\fill[red!75!black] (10.4000,1.3478) circle (1.7pt);
\fill[red!75!black] (11.2000,1.1704) circle (1.7pt);
\fill[red!75!black] (12.0000,1.8915) circle (1.7pt);
\draw[violet!85!black,very thick] plot coordinates {(0.0000,4.2688) (0.8000,2.6377) (1.6000,2.4393) (2.4000,2.2505) (3.2000,2.1198) (4.0000,2.1926) (4.8000,2.0977) (5.6000,2.0432) (6.4000,2.0849) (7.2000,2.0508) (8.0000,1.9625) (8.8000,1.9401) (9.6000,2.1283) (10.4000,1.8406) (11.2000,1.5713) (12.0000,2.1867)};
\fill[violet!85!black] (0.0000,4.2688) circle (1.7pt);
\fill[violet!85!black] (0.8000,2.6377) circle (1.7pt);
\fill[violet!85!black] (1.6000,2.4393) circle (1.7pt);
\fill[violet!85!black] (2.4000,2.2505) circle (1.7pt);
\fill[violet!85!black] (3.2000,2.1198) circle (1.7pt);
\fill[violet!85!black] (4.0000,2.1926) circle (1.7pt);
\fill[violet!85!black] (4.8000,2.0977) circle (1.7pt);
\fill[violet!85!black] (5.6000,2.0432) circle (1.7pt);
\fill[violet!85!black] (6.4000,2.0849) circle (1.7pt);
\fill[violet!85!black] (7.2000,2.0508) circle (1.7pt);
\fill[violet!85!black] (8.0000,1.9625) circle (1.7pt);
\fill[violet!85!black] (8.8000,1.9401) circle (1.7pt);
\fill[violet!85!black] (9.6000,2.1283) circle (1.7pt);
\fill[violet!85!black] (10.4000,1.8406) circle (1.7pt);
\fill[violet!85!black] (11.2000,1.5713) circle (1.7pt);
\fill[violet!85!black] (12.0000,2.1867) circle (1.7pt);
\node at (6,-.8) {Predicted return frame};
\node[rotate=90] at (-1.2,2.5) {Correct frame attention weight (log scale)};
\draw[blue!75!black,dashed,very thick] (5.5,4.82)--(6.2,4.82);\node[right] at (6.3,4.82) {Baseline};
\draw[red!75!black,dashed,very thick] (5.5,4.37)--(6.2,4.37);\node[right] at (6.3,4.37) {Ours w/o Mamba-DF};
\draw[violet!85!black,very thick] (5.5,3.92)--(6.2,3.92);\node[right] at (6.3,3.92) {Ours w/ Mamba-DF};
\end{tikzpicture}}
  \caption{Temporal attention weight to matched outbound views on ten TURN trajectories (log scale).}
  \label{probe-attn}
\end{figure}

\paragraph{(PQ2) Can memory help temporal reasoning? A: Yes, memory improves temporal self-attention weight allocation.} Though memory is added fully through spatial cross-attention (with no cross-frame cross-attention, Fig.~\ref{fig:stage2-architecture}), we observe better weight allocation in temporal self-attention layers.
On ten held-out TURN trajectories, we match each return view to the closest outbound view by yaw. As shown in Fig.~\ref{probe-attn}, memory concentrates more temporal attention weight to the matching view; Mamba-DF strengthens this effect.\footnote{The frame15--16 PSNR recovery motivates a window-boundary control, but changing trajectory cohorts and context complicate attribution. Appendix~\ref{sec:probe-window} examines the first-slot effect.} This implies memory state can provide better cross-scene features for temporal reasoning. Appendix~\ref{sec:probe-qk-decomposition} gives further details.

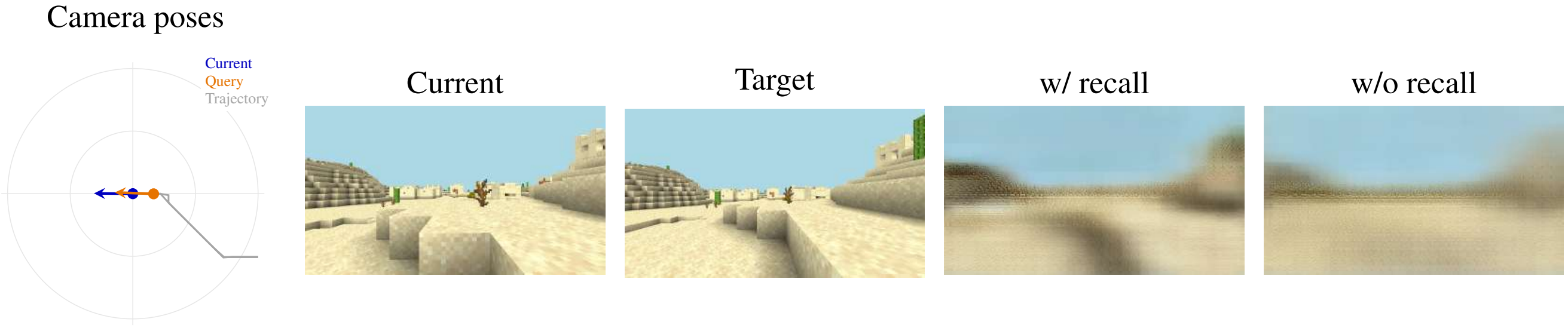
\begin{figure*}[t]\centering
\begin{minipage}[c]{.19\linewidth}\centering Camera poses\par\smallskip
\resizebox{\linewidth}{!}{\begin{tikzpicture}[>=stealth,font=\scriptsize]
\path[use as bounding box] (-2.35,-2.35) rectangle (2.35,2.35);
\draw[gray!20] (0,0) circle (1);\draw[gray!20] (0,0) circle (2);
\draw[gray!20] (-2.1,0)--(2.1,0);\draw[gray!20] (0,-2.1)--(0,2.1);
\draw[gray!70,thick] plot coordinates {(-0.0263,-0.0117) (-0.0263,-0.0117) (-0.0263,-0.0117) (-0.0263,-0.0117) (-0.0263,-0.0117) (-0.0263,-0.0117) (-0.0263,-0.0117) (-0.0263,-0.0117) (-0.0263,-0.0117) (-0.0263,-0.0117) (-0.0263,-0.0117) (-0.0263,-0.0117) (-0.0263,-0.0117) (-0.0263,-0.0117) (-0.0263,-0.0117) (-0.0263,-0.0117) (-0.0263,-0.0117) (-0.0263,-0.0117) (-0.0263,-0.0117) (-0.0263,-0.0117) (-0.0263,-0.0117) (-0.0263,-0.0117) (-0.0263,-0.0117) (-0.0263,-0.0117) (-0.0263,-0.0117) (-0.0263,-0.0117) (-0.0263,-0.0117) (-0.0263,-0.0117) (-0.0263,-0.0117) (-0.0263,-0.0117) (-0.0263,-0.0117) (-0.0263,-0.0117) (-0.0263,-0.0117) (-0.0263,-0.0117) (-0.0263,-0.0117) (-0.0263,-0.0117) (-0.0263,-0.0117) (-0.0263,-0.0117) (-0.0263,-0.0117) (-0.0263,-0.0117) (-0.0263,-0.0117) (-0.0263,-0.0117) (-0.0263,-0.0117) (-0.0263,-0.0117) (-0.0263,-0.0117) (-0.0263,-0.0117) (-0.0263,-0.0117) (-0.0263,-0.0117) (-0.0263,-0.0117) (-0.0263,-0.0117) (-0.0263,-0.0117) (-0.0263,-0.0117) (-0.0263,-0.0117) (-0.0263,-0.0117) (-0.0263,-0.0117) (-0.0263,-0.0117) (-0.0263,-0.0117) (-0.0263,-0.0117) (-0.0263,-0.0117) (-0.0263,-0.0117) (-0.0263,-0.0117) (-0.0263,-0.0117) (-0.0263,-0.0117) (-0.0263,-0.0117) (-0.0263,-0.0117) (-0.0263,-0.0117) (-0.0263,-0.0117) (-0.0263,-0.0117) (-0.0263,-0.0117) (-0.0263,-0.0117) (-0.0263,-0.0117) (-0.0263,-0.0117) (-0.0263,-0.0117) (-0.0263,-0.0117) (-0.0263,-0.0117) (-0.0263,-0.0117) (-0.0263,-0.0117) (-0.0263,-0.0117) (-0.0263,-0.0117) (-0.0263,-0.0117) (-0.0263,-0.0117) (-0.0263,-0.0117) (-0.0263,-0.0117) (-0.0263,-0.0117) (-0.0263,-0.0117) (-0.0263,-0.0117) (-0.0263,-0.0117) (-0.0121,-0.0107) (0.0097,-0.0091) (0.0357,-0.0072) (0.0641,-0.0052) (0.0936,-0.0030) (0.1239,-0.0007) (0.1403,0.0004) (0.1636,0.0010) (0.1904,0.0010) (0.2192,0.0009) (0.2491,0.0007) (0.2795,0.0006) (0.3103,0.0006) (0.3412,0.0006) (0.3722,0.0004) (0.4034,0.0004) (0.4203,0.0004) (0.4297,0.0004) (0.4347,0.0004) (0.4375,0.0004) (0.4389,0.0004) (0.4398,0.0004) (0.4402,0.0004) (0.4402,0.0004) (0.4402,0.0004) (0.4496,-0.0101) (0.4643,-0.0264) (0.4817,-0.0459) (0.5006,-0.0670) (0.5205,-0.0891) (0.5407,-0.1116) (0.5518,-0.1240) (0.5677,-0.1408) (0.5865,-0.1600) (0.6067,-0.1805) (0.6276,-0.2017) (0.6491,-0.2234) (0.6710,-0.2452) (0.6928,-0.2670) (0.7147,-0.2889) (0.7366,-0.3110) (0.7587,-0.3329) (0.7808,-0.3550) (0.8028,-0.3770) (0.8249,-0.3991) (0.8468,-0.4210) (0.8689,-0.4431) (0.8910,-0.4652) (0.9131,-0.4871) (0.9350,-0.5092) (0.9571,-0.5312) (0.9791,-0.5533) (1.0012,-0.5754) (1.0232,-0.5973) (1.0452,-0.6194) (1.0673,-0.6415) (1.0894,-0.6634) (1.1113,-0.6855) (1.1334,-0.7076) (1.1554,-0.7296) (1.1774,-0.7517) (1.1995,-0.7736) (1.2215,-0.7957) (1.2436,-0.8178) (1.2657,-0.8397) (1.2876,-0.8618) (1.3097,-0.8838) (1.3318,-0.9059) (1.3539,-0.9280) (1.3758,-0.9499) (1.3979,-0.9720) (1.4199,-0.9941) (1.4319,-1.0061) (1.4385,-1.0127) (1.4421,-1.0163) (1.4440,-1.0182) (1.4451,-1.0193) (1.4457,-1.0199) (1.4457,-1.0199) (1.4457,-1.0199) (1.4457,-1.0199) (1.4597,-1.0189) (1.4815,-1.0175) (1.5077,-1.0156) (1.5360,-1.0137) (1.5656,-1.0117) (1.5817,-1.0105) (1.6047,-1.0098) (1.6314,-1.0100) (1.6601,-1.0101) (1.6899,-1.0101) (1.7203,-1.0103) (1.7511,-1.0103) (1.7820,-1.0103) (1.8132,-1.0103) (1.8442,-1.0104) (1.8754,-1.0104) (1.9064,-1.0104) (1.9376,-1.0104) (1.9688,-1.0105) (2.0000,-1.0105) (2.0000,-1.0105) (2.0000,-1.0105) (2.0000,-1.0105) (2.0000,-1.0105) (2.0000,-1.0105) (2.0000,-1.0105) (2.0000,-1.0105) (2.0000,-1.0105) (2.0000,-1.0105) (2.0000,-1.0105) (2.0000,-1.0105) (2.0000,-1.0105) (2.0000,-1.0105) (2.0000,-1.0105) (2.0000,-1.0105) (2.0000,-1.0105) (2.0000,-1.0105) (2.0000,-1.0105) (2.0000,-1.0105) (2.0000,-1.0105) (2.0000,-1.0105) (2.0000,-1.0105) (2.0000,-1.0105) (2.0000,-1.0105) (2.0000,-1.0105) (2.0000,-1.0105) (2.0000,-1.0105) (2.0000,-1.0105) (2.0000,-1.0105) (2.0000,-1.0105) (2.0000,-1.0105) (2.0000,-1.0105) (2.0000,-1.0105) (1.9859,-1.0105) (1.9639,-1.0105) (1.9378,-1.0105) (1.9095,-1.0105) (1.8797,-1.0105) (1.8797,-1.0105) (1.8656,-1.0105) (1.8438,-1.0105) (1.8176,-1.0105) (1.7893,-1.0105) (1.7596,-1.0105) (1.7251,-1.0105) (1.7109,-1.0105) (1.6890,-1.0105) (1.6630,-1.0105) (1.6346,-1.0105) (1.6050,-1.0105) (1.6050,-1.0105) (1.5908,-1.0105) (1.5689,-1.0105) (1.5427,-1.0105) (1.5144,-1.0105) (1.4847,-1.0105) (1.4544,-1.0105) (1.4544,-1.0105) (1.4544,-1.0105) (1.4544,-1.0105) (1.4544,-1.0105) (1.4544,-1.0105) (1.4544,-1.0105) (1.4544,-1.0105) (1.4544,-1.0105) (1.4544,-1.0105) (1.4438,-1.0012) (1.4275,-0.9866) (1.4080,-0.9692) (1.3868,-0.9503) (1.3646,-0.9307) (1.3419,-0.9105) (1.3189,-0.8901) (1.3189,-0.8901) (1.3189,-0.8901) (1.3088,-0.8803) (1.2932,-0.8649) (1.2746,-0.8467) (1.2544,-0.8267) (1.2333,-0.8059) (1.2117,-0.7846) (1.1897,-0.7631) (1.1676,-0.7414) (1.1676,-0.7414) (1.1577,-0.7314) (1.1422,-0.7160) (1.1237,-0.6975) (1.1037,-0.6774) (1.0826,-0.6565) (1.0611,-0.6351) (1.0394,-0.6135) (1.0175,-0.5917) (1.0175,-0.5917) (1.0075,-0.5816) (0.9919,-0.5661) (0.9736,-0.5478) (0.9534,-0.5277) (0.9324,-0.5066) (0.9111,-0.4853) (0.8893,-0.4636) (0.8588,-0.4330) (0.8488,-0.4230) (0.8334,-0.4076) (0.8149,-0.3891) (0.7948,-0.3690) (0.7738,-0.3481) (0.7524,-0.3266) (0.7306,-0.3049) (0.7306,-0.3049) (0.7206,-0.2948) (0.7052,-0.2794) (0.6867,-0.2609) (0.6666,-0.2408) (0.6457,-0.2199) (0.6242,-0.1985) (0.6025,-0.1767) (0.5700,-0.1442) (0.5700,-0.1442) (0.5700,-0.1442) (0.5700,-0.1442) (0.5700,-0.1442) (0.5700,-0.1442) (0.5700,-0.1442) (0.5700,-0.1442) (0.5700,-0.1442) (0.5700,-0.1301) (0.5700,-0.1081) (0.5700,-0.0822) (0.5700,-0.0537) (0.5700,-0.0241) (0.5700,-0.0241) (0.5700,-0.0241) (0.5700,-0.0241) (0.5700,-0.0241) (0.5700,-0.0241) (0.5700,-0.0241) (0.5700,-0.0241) (0.5700,-0.0241) (0.5700,-0.0241) (0.5700,-0.0241) (0.5700,-0.0241) (0.5700,-0.0241) (0.5700,-0.0241) (0.5700,-0.0241) (0.5700,-0.0241) (0.5560,-0.0217) (0.5345,-0.0180) (0.5088,-0.0137) (0.4808,-0.0091) (0.4515,-0.0042) (0.4515,-0.0042) (0.4515,-0.0042) (0.4515,-0.0042) (0.4373,-0.0039) (0.4155,-0.0035) (0.3894,-0.0030) (0.3610,-0.0026) (0.3314,-0.0022) (0.3010,-0.0014) (0.3010,-0.0014) (0.3010,-0.0014) (0.2869,-0.0013) (0.2651,-0.0012) (0.2390,-0.0010) (0.2105,-0.0009) (0.1809,-0.0007) (0.1506,-0.0004) (0.1506,-0.0004) (0.1364,-0.0004) (0.1145,-0.0003) (0.0884,-0.0003) (0.0601,-0.0001) (0.0303,-0.0001) (0.0000,-0.0000)};
\fill[blue!75!black] (0,0) circle (2.5pt);
\draw[->,very thick,blue!75!black] (0,0)--(-.62,.005);
\fill[orange!90!black] (.3314,-.0022) circle (2.5pt);
\draw[->,very thick,orange!90!black] (.3314,-.0022)--(-.288,.020);
\node[anchor=north east,fill=white,inner sep=2pt,align=left] at (2.25,2.25) {\textcolor{blue!75!black}{Current}\\\textcolor{orange!90!black}{Query}\\\textcolor{gray!70}{Trajectory}};
\end{tikzpicture}}
\end{minipage}\hfill
\begin{minipage}[c]{.19\linewidth}\centering Current\par\smallskip\includegraphics[width=\linewidth]{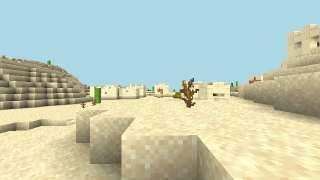}\end{minipage}\hfill
\begin{minipage}[c]{.19\linewidth}\centering Target\par\smallskip\includegraphics[width=\linewidth]{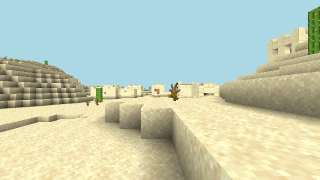}\end{minipage}\hfill
\begin{minipage}[c]{.19\linewidth}\centering w/ recall\par\smallskip\includegraphics[width=\linewidth]{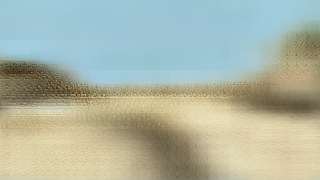}\end{minipage}\hfill
\begin{minipage}[c]{.19\linewidth}\centering w/o recall\par\smallskip\includegraphics[width=\linewidth]{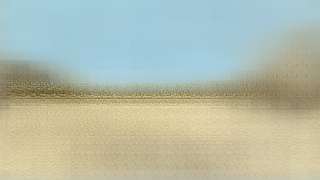}\end{minipage}
\caption{Pose-conditioned reconstruction from mixed-task Stage~1 memory with and without auxiliary recall. Camera poses locate the current and target views; recall improves visual detail in the queried view.}
\label{fig:probe-main-pose}
\end{figure*}

\paragraph{Results of pre-temporal reader}
If memory helps form temporal comparisons, can earlier injection strengthen that pathway? Our pre-temporal variant moves the gated memory residual from after the temporal MLP to between the spatial MLP and causal temporal attention (Fig.~\ref{fig:stage2-architecture}), conditioning the current block's queries, keys, and values on memory. Moving the reader yields only a small additional improvement with Mamba-DF (Table~\ref{tab:exp-pretemporal-main}), probably because standard placement already affects later blocks' attention. We keep the standard order fixed across main memory variants.

\begin{table}[ht]
  \centering
  \caption{Pre-temporal reader (PQ2) and k-recall (PQ3) show visible yet small improvements.}
  \label{tab:exp-pretemporal-main}
  \label{tab:exp-krecall}
  \small
  \setlength{\tabcolsep}{3pt}
  \begin{tabular}{@{}lrrr@{}}
    \toprule
    Variant & PSNR $\uparrow$ & SSIM $\uparrow$ & LPIPS $\downarrow$ \\
    \midrule
    Ours w/ Mamba-DF & 19.607 & 0.6009 & 0.1977 \\
    \midrule
    \quad + Pre-temporal reader & 19.641 & 0.6036 & 0.1957 \\
    \quad + k-recall & 19.633 & 0.6035 & 0.1962 \\
    \bottomrule
  \end{tabular}
\end{table}

\paragraph{(PQ3) Can scene-related information be probed from memory states? A: Yes, historical scene information can be probed.}
The attention results concern the generator after joint adaptation. To examine what predictive pretraining already retains, we freeze Stage~1 Mamba and fit pose-conditioned decoders on recorded memory--pose--image tuples, with disjoint training and test trajectories. The queried views recover coarse scene structure under rotation and translation (Fig.~\ref{fig:probe-main-pose}). In Appendix~\ref{sec:memory-probing}, we further probe historical visual and motion information, in both LoopNav and Memory Maze settings. 
Together, these results support a division of labor in which state-space memory retains broad spatial and historical context, while explicit frames supply visual detail that the generator can attend to.

\paragraph{From decodable memory to generation utility.}
To better encode historical scene-related information, we design a \textbf{k-recall auxiliary loss} in Stage~1: Mamba also predicts (or recalls) views from $k$ frames ago. This auxiliary past-latent prediction gives the Stage~1 decoder more detail in the displayed queried view (Fig.~\ref{fig:probe-main-pose}). Mamba weights trained with k-recall in Stage~1 show small Mamba-DF rollout gains (Table~\ref{tab:exp-krecall}, also Appendix~\ref{sec:exp-krecall}). This implies the extra detail recovered by a dedicated decoder is useful, but might overlap with explicit frames or be difficult for the diffusion reader to use.

\section{Discussions and Future Work}
\label{sec:limitations}

Our experiments are modest in scale and use world models with limited visual context. We are particularly excited to test whether state-space memory remains useful at larger scales, when generators can access much longer histories or the full observation sequence. Such settings would help us understand how organizing shared information complements direct access to observations.

We mainly study navigation through relatively persistent environments. Memory helps us use contextual evidence but retains insufficient visual detail to reconstruct older views alone. Combining recurrent summaries with detailed visual memories, and extending to dynamic scenes, are natural next steps. Our auxiliary studies (Appendices~\ref{sec:synthetic} and~\ref{sec:audio-study}) further motivate investigating when shared structure makes memory useful.

In our ablation and probing experiments, the k-recall objective is shown to improve probing details and can bring visible but small improvements. Though small, we would like to explore objectives, joint training strategies, and other methods that might bring more significant improvement from similar intuition.


We also observe different preferences for Mamba-DF on LoopNav and Memory Maze. Understanding how these choices depend on the base model could help us develop more transferable training recipes with less setting-specific tuning.

\section{Conclusion}
\label{sec:conclusion}

We introduced a learned state-space memory that accumulates visual history and conditions diffusion world models alongside explicit observations. Across navigation settings and generator architectures, this complementary representation improves generation and combines effectively with historical-frame retrieval, yielding a more stable memorizing ability throughout the generation process. Our analyses connect these gains to how memory organizes and supports the use of visual evidence, and show that memory capacity and standalone reconstruction quality alone do not determine its value to generation. These findings encourage learning world memory from the shared structure of visual experience, especially through an extra state-space model.
\clearpage
\section*{LLM Usage Statement}
We used OpenAI Codex and GPT models to assist with manuscript drafting and editing, literature organization, code development for implementation and auxiliary experiments, and figure preparation. These tools supported an iterative research and writing process guided by the authors. The authors are responsible for the final manuscript, experimental results, interpretations, and references.

{
    \small
    \bibliographystyle{ieeenat_fullname}
    \bibliography{main}
}
\clearpage
\appendix
\maketitlesupplementary

\FloatBarrier
\section{Shared-environment setting and explanatory capacity model}
\label{sec:proof}
We first connect the shared environment to a recursively updated predictive belief, then derive the compression--estimation tradeoff used to interpret the empirical capacity trends. The explanatory model adapts Gaussian feature-subset OLS risk~\cite[Theorem~1 and Sec.~2.2]{belkin2020weakfeatures} to a multi-output target after conditioning on the generator's existing evidence. The following exact results and approximations give mathematical support within this linear surrogate.

\subsection{Shared environment and predictive belief}
\label{sec:predictive-belief}
Use the main text's pre-observation history $\mathcal H_t=(z_0,a_0,\ldots,z_{t-1},a_{t-1})$. The environment $e$ is fixed within an episode; $q_t$ is the dynamic state before observing $z_t$. Write the observation and transition kernels as $O(z\mid e,q)$ and $K(q'\mid e,q,a)$. We assume
\begin{align}
 p(z_t\mid e,q_t,\mathcal H_t)&=O(z_t\mid e,q_t),\\
 p(q_{t+1}\mid e,q_t,\mathcal H_t,z_t,a_t)
 &=K(q_{t+1}\mid e,q_t,a_t).
 \label{eq:controlled-markov}
\end{align}
Actions are supplied controls, or are drawn from a known policy $\pi_t(a_t\mid\mathcal H_t,z_t)$ conditioned solely on observed history and the current observation. Under this assumption, the selected action is conditionally independent of hidden $e,q_t$ given $(\mathcal H_t,z_t)$.

Let $b_t(e,q)=p(e,q_t=q\mid\mathcal H_t)$. Marginalizing the observation kernel gives Eq.~\eqref{eq:belief-prediction}. Bayes' rule after $z_t$, followed by the controlled transition, gives
\begin{equation}
 b_{t+1}(e,q')=
 \frac{\int K(q'\mid e,q,a_t)O(z_t\mid e,q)b_t(e,q)\,dq}
 {\int O(z_t\mid \tilde e,\tilde q)b_t(\tilde e,\tilde q)\,d\tilde e\,d\tilde q}.
 \label{eq:belief-recursion}
\end{equation}
The policy factor cancels under the stated assumption; the denominator is $p(z_t\mid\mathcal H_t)$. The equation holds for observations of positive likelihood, with sums replacing integrals for discrete variables. Starting from a prior on $(e,q_0)$, this is a recursive update using exactly $(b_t,z_t,a_t)$: outgoing $a_t$ affects prediction of $z_{t+1}$, not $z_t$.

Equal beliefs give equal next-observation distributions and, by induction through Eq.~\eqref{eq:belief-recursion}, equal future observation laws under the same supplied controls or the same policy on subsequent observations. More generally, histories are predictively equivalent if all such controlled future laws coincide; recording every view is unnecessary for distinguishing them. A history-dependent policy that itself distinguishes two pasts must also retain its own decision state.

The belief describes uncertainty about both the shared environment and the current state. State-space memory learns a compact prediction-relevant summary, with explicit context preserving visual detail. The following model asks how retaining finitely many directions of the predictive signal, beyond context, trades approximation against estimation.

\subsection{Surrogate assumptions and conditional signal}
\label{sec:theory-assumptions}
Here $H$ denotes history, $C$ the generator's existing evidence, and $Y$ its prediction target. The belief motivates summarizing the history-dependent predictive signal; the dictionary and spectral assumptions below specify a tractable approximation. Let $(H,C,Y)$ have finite second moments, with $Y\in\mathbb R^q$. Define $\mu_{HC}=\mathbb E[Y\mid H,C]$ and $\mu_C=\mathbb E[Y\mid C]$, and let $R_{HC}$ and $R_C$ be their respective squared prediction risks. Conditional expectation is an orthogonal projection, so
\begin{equation}
 \begin{aligned}
 R_C&=\mathbb E\|Y-\mu_{HC}\|^2
       +\mathbb E\|\mu_{HC}-\mu_C\|^2\\
    &=R_{HC}+\mathbb E\|\mu_{HC}-\mu_C\|^2.
 \end{aligned}
 \label{eq:conditional-value}
\end{equation}
This identity holds under the stated finite-second-moment assumption. For the exact finite-sample result, we impose the following additional conditions.

\noindent\fbox{\begin{minipage}{\dimexpr\linewidth-2\fboxsep-2\fboxrule\relax}
\small
\textbf{Surrogate assumptions.}
The history dictionary $Z=\psi(H)\in\mathbb R^p$, its order, the context baseline $\mu_C$, and the centering functions are fixed independently of reader-training data and known to the reader. Its residual satisfies $X=Z-\mathbb E[Z\mid C]$, with $X\mid C\sim\mathcal N(0,I_p)$.

The target obeys $Y=\mu_C+BX+\varepsilon\in\mathbb R^q$, with $q\ge p$, fixed orthogonal columns $b_j$ of $B$, and ordered $\lambda_j=\|b_j\|^2$. Noise is independent of $(H,C)$, has zero mean and total variance $\sigma^2>0$.

The reader fits $Y-\mu_C$ on $X_{1:d}$ by fully optimized, unregularized multi-output OLS without an intercept. Training samples are i.i.d.; testing uses an independent sample from the same law. Integers satisfy $0\le d\le\min(p,n-2)$.

For the finite inverse-rank idealization, additionally assume $\lambda_j=c/j$, $1\le j\le p$, with $c>0$ and finite $p$. The exact OLS identity itself allows any nonnegative spectrum.
\end{minipage}}

\paragraph{Conditional signal and its spectrum.}
The conditional Gaussian law makes $X$ independent of $C$, with independent standard Gaussian coordinates. A dimension-$d$ memory supplies $Z_{1:d}$; the reader uses $C$ to center it, so the encoder accesses history only. Coordinates determined by $C$ have zero residual variance and are excluded. Explicitly, the assumed target model is
\begin{equation}
 Y=\mu_C+\sum_{j=1}^p b_jX_j+\varepsilon.
 \label{eq:conditional-model}
\end{equation}
Noise may follow any distribution satisfying the stated independence and moment assumptions, with correlated output coordinates allowed; $\sigma^2$ denotes total noise variance across output coordinates. The model gives
\begin{equation}
 \mu_{HC}=\mu_C+BX,\quad
 R_{HC}=\sigma^2,\quad R_C=\sigma^2+\|B\|_F^2.
 \label{eq:surrogate-bayes}
\end{equation}
The nonzero eigenvalues of $\operatorname{Cov}(\mu_{HC}-\mu_C)=BB^\top$ are the nonzero $\lambda_j$. Define the remaining predictive tail by
\begin{equation}
 T_d=\sum_{j=d+1}^p\lambda_j,\qquad
 T_{d+1}=T_d-\lambda_{d+1}\le T_d.
 \label{eq:predictive-tail}
\end{equation}
Nonnegative contributions already imply a nonincreasing tail. Ordering them by magnitude defines the leading directions. Under the linear model below, the population-optimal truncation risk $\sigma^2+T_d$ is likewise nonincreasing for any nonnegative spectrum. More generally, population best risk cannot increase over nested predictor classes because a larger class can retain the previous predictor.

\paragraph{Learning rule and risk.}
For the fitted matrix $\widehat W_d\in\mathbb R^{q\times d}$, define
\begin{equation}
 \begin{aligned}
 R_n(d)&=\mathbb E_{\mathcal D,0}
 \|Y_0-\mu_{C_0}-\widehat W_dX_{0,1:d}\|^2,\\
 \mathcal E_n(d)&=R_n(d)-\sigma^2,
 \end{aligned}
 \label{eq:risk-definition}
\end{equation}
where $\mathcal D$ is the training set and $0$ denotes the test tuple. The expectation holds the dictionary, ordering, and context baseline fixed while averaging over independent reader-training and test samples.

\paragraph{Why multi-output and orthogonal directions matter.}
Isotropy gives risk $\sigma^2+\|B-A\|_F^2$ for any linear map $A$ on $X$. Truncating the singular values of $B$ therefore yields
\begin{equation}
 \inf_{\operatorname{rank}(A)\le d}
 \mathbb E\|Y-\mu_C-AX\|^2=\sigma^2+T_d.
 \label{eq:population-tail}
\end{equation}
Orthogonal, ordered columns make retaining $X_{1:d}$ attain this optimum. This is a statement about linear compression of the fixed dictionary. For a scalar target with signal $b^\top X$, an oracle can encode that entire signal as the single feature $b^\top X$. For general output directions, Eq.~\eqref{eq:conditional-risk} still gives the risk of a fixed coordinate subset with $T_d=\sum_{j>d}\|b_j\|^2$; orthogonal, ordered columns additionally identify this tail with the optimal rank-$d$ spectral tail.

\subsection{Exact risk and derivation within the surrogate}
\label{sec:theory-proof}
\begin{proposition}[Exact risk of the linear surrogate]
\label{prop:capacity-formal}
Under the boxed surrogate assumptions, for $0\le d\le\min(p,n-2)$,
\begin{equation}
 R_n(d)=(\sigma^2+T_d)\left(1+\frac{d}{n-d-1}\right).
 \label{eq:conditional-risk}
\end{equation}
In particular, the finite spectrum $\lambda_j=c/j$ gives
\begin{equation}
 R_n(d)=[\sigma^2+c(H_p-H_d)]\frac{n-1}{n-d-1}.
 \label{eq:zipf-risk}
\end{equation}
\end{proposition}
Subtracting $\sigma^2$ and applying the approximations in Appendix~\ref{sec:theory-scaling} gives Eq.~\eqref{eq:capacity-scaling}. We derive the exact identity first.

For $d>0$, write $W_d=[b_1,\ldots,b_d]$ and
\begin{equation}
 U_d=\sum_{j>d}b_jX_j+\varepsilon,\qquad
 \tau_d^2=\mathbb E\|U_d\|^2=\sigma^2+T_d.
 \label{eq:omitted-signal}
\end{equation}
The omitted coordinates and noise are independent of $X_{1:d}$. Let $\mathbf X\in\mathbb R^{n\times d}$ contain the retained training features, $\mathbf U$ the corresponding residual rows, and $\mathbf Y$ the centered targets. Then
\begin{equation}
 \begin{aligned}
 \mathbf Y&=\mathbf XW_d^\top+\mathbf U,\qquad
 S=\mathbf X^\top\mathbf X,\\
 \widehat W_d^\top-W_d^\top&=S^{-1}\mathbf X^\top\mathbf U.
 \end{aligned}
 \label{eq:ols-coefficients}
\end{equation}
The design is full rank almost surely. Given $\mathbf X$, residual rows are independent and mean zero, with common covariance $\Omega_d=\operatorname{Cov}(\varepsilon)+\sum_{j>d}b_jb_j^\top$ of trace $\tau_d^2$. Summing coefficient variances over output coordinates gives
\begin{equation}
 \mathbb E[\|\widehat W_d-W_d\|_F^2\mid\mathbf X]
 =\tau_d^2\operatorname{tr}(S^{-1}).
 \label{eq:coefficient-variance}
\end{equation}
The calculation allows correlated output coordinates through $\Omega_d$. On a new test tuple, $X_{0,1:d}$ has identity covariance and is independent of $U_{d,0}$, so the cross term vanishes:
\begin{equation}
 \mathbb E_0[\|Y_0-\mu_{C_0}-\widehat W_dX_{0,1:d}\|^2\mid\mathcal D]
 =\tau_d^2+\|\widehat W_d-W_d\|_F^2.
 \label{eq:test-decomposition}
\end{equation}

For completeness, the inverse-Gram expectation follows directly from a Schur complement. Let $\mathbf x_j$ be column $j$ of $\mathbf X$ and $P_{-j}$ project onto the other $d-1$ columns. Then
\begin{equation}
 (S^{-1})_{jj}=
 [\mathbf x_j^\top(I-P_{-j})\mathbf x_j]^{-1}.
 \label{eq:schur-inverse}
\end{equation}
Conditioned on those other columns, the denominator has law $\chi_k^2$ with $k=n-d+1$. Integration of its density gives
\begin{equation}
 \mathbb E[(\chi_k^2)^{-1}]
 =\frac{\Gamma(k/2-1)}{2\Gamma(k/2)}=\frac1{k-2},
 \quad k>2.
 \label{eq:inverse-chi-square}
\end{equation}
Consequently $\mathbb E\operatorname{tr}(S^{-1})=d/(n-d-1)$. Substitution into Eqs.~\eqref{eq:coefficient-variance}--\eqref{eq:test-decomposition} proves Eq.~\eqref{eq:conditional-risk}. At $d=0$, no coefficients are fitted and $R_n(0)=\sigma^2+T_0=R_C$ directly.

\paragraph{Estimation versus optimization.}
The population-optimal risk on retained features is $R_d^*=\sigma^2+T_d$; the estimation error is $R_n(d)-R_d^*=\tau_d^2d/(n-d-1)$. Fully optimized OLS has zero optimization error. Projecting training residuals onto the complement of the design span also gives
\begin{equation}
 \mathbb E\widehat R_{\rm train}(d)=\tau_d^2(1-d/n).
 \label{eq:ols-training-risk}
\end{equation}
Thus fully minimized empirical loss can decrease while expected test risk rises. The test-minus-train gap is $\tau_d^2[d/(n-d-1)+d/n]$, distinct from estimation error. All statements concern expectations over training samples.

\subsection{Marginal gains and capacity interpretation}
\label{sec:theory-scaling}
\paragraph{Exact gain criterion.}
For $d+1\le\min(p,n-2)$, use $T_{d+1}=T_d-\lambda_{d+1}$ to obtain
\begin{equation}
 R_n(d+1)-R_n(d)=
 \frac{(n-1)[\tau_d^2-(n-d-1)\lambda_{d+1}]}
 {(n-d-2)(n-d-1)}.
 \label{eq:capacity-difference}
\end{equation}
The denominator is positive, hence
\begin{equation}
 R_n(d+1)<R_n(d)
 \iff \lambda_{d+1}>\frac{\sigma^2+T_d}{n-d-1}.
 \label{eq:capacity-gain}
\end{equation}
Equality gives a flat step, and reversing the inequality gives degradation. The criterion compares the next direction's signal against estimation cost; an interior optimum occurs when this balance changes sign within the feasible range. Increasing $n$ at fixed $d$ reduces risk by derivative $-\tau_d^2d/(n-d-1)^2$ and lowers the inclusion threshold.

\paragraph{Finite inverse-rank spectrum.}
For $\lambda_j=c/j$, the retained signal is $cH_d$ and the tail is exactly $T_d=c(H_p-H_d)$, including $T_p=0$. Integral comparison gives, for $1\le d\le p$,
\begin{equation}
 c\log\frac{p+1}{d+1}\le T_d\le c\log\frac pd,
 \label{eq:finite-spectrum}
\end{equation}
so
\begin{equation}
 0\le c\log(p/d)-T_d\le c\log(1+1/d)\le c/d.
 \label{eq:tail-error}
\end{equation}
Thus the log approximation has a small additive error when $d$ is large; its relative error is small if $d\log(p/d)\gg1$. For fixed $a>1$ and $\lfloor ad\rfloor\le p$, the captured signal between $d$ and $\lfloor ad\rfloor$ is $c(H_{\lfloor ad\rfloor}-H_d)=c\log a+O(c/d)$. This is the source of approximately constant gains per multiplicative capacity increase. Keeping $p$ finite matters: an infinite $c/j$ spectrum with fixed $c$ would have divergent total signal.

\paragraph{Leading risk versus learning cost.}
For $d/n$ small, the exact estimation term in Eq.~\eqref{eq:conditional-risk} is
\begin{equation}
 \frac{(\sigma^2+T_d)d}{n-d-1}
 =\frac{(\sigma^2+T_d)d}{n}
 \left[1+O\!\left(\frac{d+1}{n}\right)\right].
 \label{eq:learning-approximation}
\end{equation}
Replacing this term itself by $\sigma^2d/n$ additionally requires $T_d\ll\sigma^2$. In particular, a large Zipf tail also contributes to coefficient-estimation error. A distinct statement is that the \emph{total excess risk} admits the expansion
\begin{equation}
 \begin{aligned}
 \mathcal E_n(d)&=T_d+\sigma^2d/n+\mathcal R_{n,d},\\
 \mathcal R_{n,d}&=\frac{T_dd}{n-d-1}
 +\frac{\sigma^2d(d+1)}{n(n-d-1)}\ge0,
 \end{aligned}
 \label{eq:scaling-remainder}
\end{equation}
with the bound
\begin{equation}
 \mathcal R_{n,d}\le\frac{d+1}{n-d-1}(T_d+\sigma^2d/n).
 \label{eq:remainder-bound}
\end{equation}
Consequently $T_d+\sigma^2d/n$ can approximate total excess risk relatively well when $d/n$ is small even if it poorly approximates the learning term alone. Combining the log-tail approximation with this expansion gives the illustrative curve $c\log(p/d)+\sigma^2d/n$. Using its continuous stationary point $cn/\sigma^2$ to approximate the exact optimum requires control of marginal errors, particularly a small tail relative to $\sigma^2$ near the candidate optimum. We determine the exact optimum with the inclusion criterion.

\paragraph{When an optimal capacity occurs.}
Substituting the finite inverse-rank spectrum into Eq.~\eqref{eq:capacity-gain} gives
\begin{equation}
 R_n(d+1)<R_n(d)
 \iff \frac{c}{d+1}>\frac{\sigma^2+c(H_p-H_d)}{n-d-1}.
 \label{eq:zipf-gain}
\end{equation}
Let $G_d=(n-d-1)\lambda_{d+1}-(\sigma^2+T_d)$. For consecutive feasible increments,
\begin{equation}
 G_{d+1}-G_d=(n-d-2)(\lambda_{d+2}-\lambda_{d+1})\le0.
 \label{eq:gain-monotonicity}
\end{equation}
There is therefore at most one change from improving to worsening risk for an ordered spectrum. An interior optimum occurs if this threshold is crossed within the feasible range; a boundary optimum is also possible. The noise-driven cost $\sigma^2d/(n-d-1)$ increases with $d$, whereas the full estimation term need not increase everywhere because $T_d$ decreases. More independent samples reduce risk and lower the inclusion threshold. This characterizes when the surrogate has a finite-sample interior optimum.

A spectral cutoff makes the population tail vanish; a fixed projection that admits no further directions can instead create saturation. Under a pure inverse-rank spectrum, a constant noise floor shifts the population risk vertically while preserving its dependence on log dimension. The exact OLS formulas apply for $0\le d\le\min(p,n-2)$.

\subsection{Interpreting network width and training data}
\label{sec:theory-scope}
For diffusion, $Y$ can be $v_t$ and $C$ includes the noisy target, noise level, action, and explicit visual context. The signal spectrum is then conditional on this evidence; a feature useful in standalone next-latent prediction need not contribute the same gain during diffusion conditioning. Comparisons across noise levels or contexts can change the spectrum. With a fitted context baseline, gains are measured relative to that fitted predictor; Eq.~\eqref{eq:conditional-value} uses the conditional-mean baseline.

The surrogate dimension $d$ counts independent residual input features whose reader coefficients are estimated. Mamba token width counts channels per emitted token, internal \texttt{d\_state} sets the SSM state size, and DiT hidden width specifies the feature dimension at each token and layer. The reader accesses memory across spatial tokens and layers. If a fixed projection admits only $k=\min(d,r)$ leading directions into learning, Eq.~\eqref{eq:conditional-risk} uses $k$ throughout and plateaus for $d\ge r$; ignored inputs incur no extra estimation cost. Merely fixing output rank is different: scalar OLS still estimates $d$ coefficients despite output rank at most one.

Our two-stage training learns the dictionary and jointly adapts a nonlinear reader, with dependence introduced by reusing training episodes across stages. The surrogate isolates the compression--estimation tradeoff for a fixed dictionary and a fully optimized linear reader. Its $n$ counts independent training samples under the boxed assumptions; video frames within a trajectory are correlated. Regularization, learned feature selection, fitted context baselines, and non-Gaussian residuals can change the risk. The result motivates examining this tradeoff using fixed representations and held-out episodes, while the video experiments measure generation quality under the two-stage training procedure.

\subsection{Deletion sensitivities as motivation}
\label{sec:deletion-sensitivity}
\begin{figure*}[t]
 \centering
 \includegraphics[width=\textwidth]{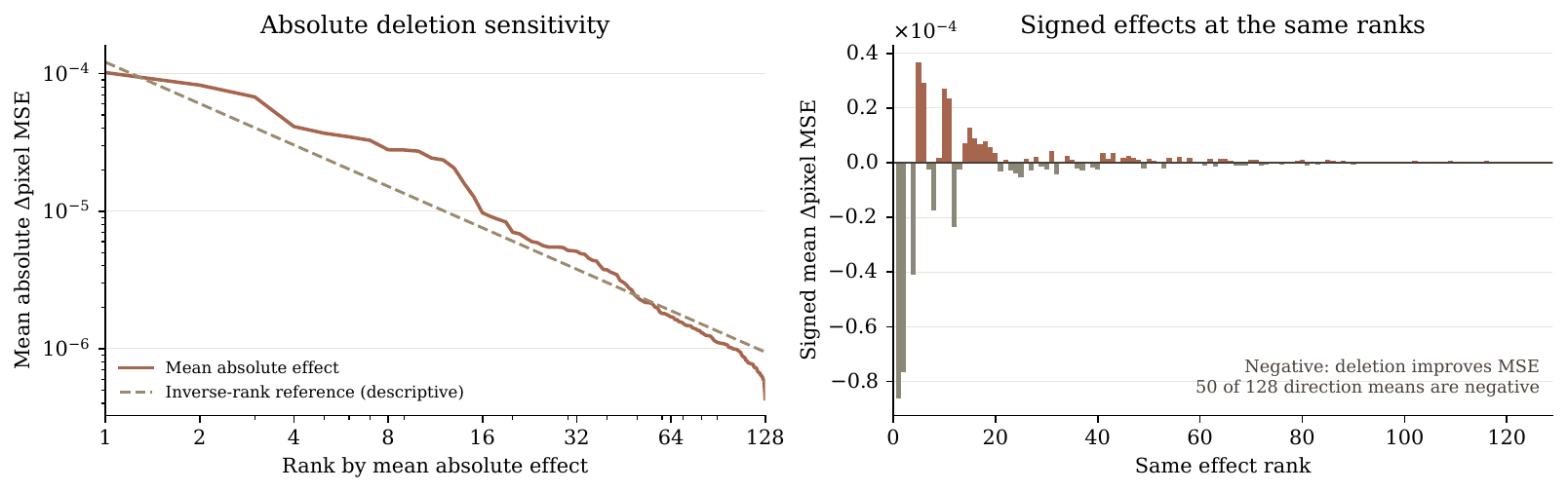}
 \caption{\textbf{Ranked single-direction deletion sensitivity.} Left: mean absolute pixel-MSE change over 12 paired next-frame cases, sorted by effect rather than PCA variance; all 128 directions are retained. The inverse-rank reference has its scale fitted in log space over the full rank range. Right: signed mean effects at the same ranks; negative values indicate improvement after deletion. These are fixed-checkpoint conditioning sensitivities.}
 \label{fig:deletion-sensitivity}
\end{figure*}

Figure~\ref{fig:deletion-sensitivity} summarizes single-direction interventions in one width-128 checkpoint. The 128 directions come from a shared channel PCA fitted to 46,080 memory tokens (960 TURN-test trajectories, four queries, 12 spatial tokens). Deleting direction $u_j$ replaces each memory token $M$ by $M-[(M-\mu)^\top u_j]u_j$, preserving the fitted mean $\mu$. The same deletion acts on all 12 spatial tokens in every non-BOS memory slot supplied to the DiT; the recurrent cache is unchanged.

The evaluation uses 12 fixed return targets, one per village, with true latent histories and paired sampling noise. Each condition generates only the next frame (20 DDIM steps, $\eta=0$, history level 14, at most 32 context frames), with no generated-frame feedback. Define $\Delta_{ij}$ as pixel MSE after deleting direction $j$ minus raw pixel MSE for case $i$, and rank directions by $s_j=12^{-1}\sum_i|\Delta_{ij}|$. Thus $s_j$ measures the magnitude of a direction's fixed-checkpoint conditioning effect, averaging absolute changes across cases before ranking. The curve is roughly Zipf-like overall, with systematic departures across ranks; the inverse-rank line is a descriptive reference.

The first 16 directions account for 69.1\% of the sum of absolute effects, and the first 32 for 81.1\%. These fractions describe concentration of the summed absolute conditioning effects. Of 1,536 case--direction pairs, 693 have negative $\Delta_{ij}$, and 50 directions have negative signed means. For a generated-image change $\delta f_j$ and raw residual $r=f-y$, the pixel-MSE change is exactly $(2\langle r,\delta f_j\rangle+\|\delta f_j\|^2)/m$, where $m$ counts pixel scalars. Deletion effects include this signed cross term and interactions between directions, whereas the surrogate defines $\lambda_j$ as nonnegative contributions to conditional predictive signal. The final PCA direction is nearly zero-variance and numerically sensitive; it remains in the plot. These descriptive measurements cover one checkpoint and the 12 fixed village cases.

\paragraph{Connection to width and LPIPS.}
The finite inverse-rank model offers a qualitative account of an approximately linear LPIPS decrease against log width over a limited small-width range. Here $d$ counts effective predictive directions and $w$ denotes the architecture's token width. Translating the log shape would additionally require, for example, $d(w)\approx aw^\kappa$ with $a,\kappa>0$, and perceptual risk to track the surrogate over that range. The observed sensitivity shape motivates the finite-spectrum idealization; quantitative evaluation of the width-to-quality relationship requires the matched capacity study in Sec.~\ref{sec:understanding}.

\section{Controlled study of history use}
\label{sec:synthetic}
Our motivation is that repeated observations of a persistent world contain information that a compact memory can accumulate and make useful to a predictor. We examine this idea in a simple environment where the value of past observations is explicit. The study asks whether Mamba can recover information unavailable in a local context, and whether increasing its capacity or supervising its memory more directly improves prediction. We find useful historical recall, while the capacity and supervision controls show that the benefit depends on how the predictor learns to use memory.

\subsection{Experimental setting and comparisons}
\paragraph{A persistent world with controllable sharing.}
Each episode takes place on a ring of 64 positions. Every position has a fixed scalar value, and an agent moves one position left or right at each step. Given the observed positions, their values, and the next action, the model predicts the value at the next position. The world changes between episodes but remains fixed within an episode, so revisiting a position provides a direct test of memory.

We generate the values from $K$ independent hidden coefficients. With fewer coefficients, nearby positions share more information; when $K=64$, every position has an independent value. This varies the structure of the world while keeping its size and observation variance fixed. Training trajectories favor nearby unexplored positions. We test both this exploration policy and unbiased random walks, which change the order and timing of revisits.

\paragraph{What information does memory add?}
We compare a Transformer that sees only the last four observations (\emph{Local}) with the same predictor augmented by one recurrent Mamba memory token (\emph{Local+Mamba}). Mamba processes the entire observed prefix, and the two models receive the same next-value prediction objective. Our main metric is MSE on revisits: these targets have already been observed, although their values may no longer be present in the local window. An ideal full-history memory would predict them exactly. We also examine first visits separately, where success requires inferring a value from shared coefficients rather than recalling an observation.

\paragraph{Does a larger memory help?}
We then vary Mamba width while keeping the Transformer and its input width fixed. Widening Mamba requires a projection back to the predictor's width, so a direct comparison would change both capacity and the interface. We therefore use the three configurations in Table~\ref{tab:toy-models}. Comparing the two projected variants tests width within the same interface design; comparing the two width-64 variants tests the added projections. Each configuration is trained twice, with different initial weights and sampled training data. We evaluate the same runs after 36,000 and 60,000 optimizer updates to see whether additional training changes the comparison.

\subsection{Results and interpretation}
\paragraph{Memory recovers useful observations beyond the local window.}
Table~\ref{tab:synthetic-k} shows that adding Mamba improves revisit prediction under both policies. The larger absolute gains occur when fewer values can be inferred from nearby observations, making access to older observations more useful. The inside/outside-window comparison in Table~\ref{tab:toy-controls} localizes this benefit: memory substantially reduces error outside the window, with a small increase in error on values still directly available to the Transformer. Thus the gain reflects useful retention of earlier observations. A separate rollout control, which feeds predictions back after a real prefix, also retains the advantage over Local, although both models accumulate more error.

First-visit prediction gives a different result: gains from shared coefficients are not stable across the tested runs. The experiment therefore supports learned recall from a persistent world more directly than inference of its unobserved structure. This distinction matters for our motivation: information shared across observations creates an opportunity for memory, but the predictor must still learn how to exploit it.

\begin{table}[t]
\centering\small
\setlength{\tabcolsep}{4pt}
\begin{tabular}{rcccc}
\hline
 & \multicolumn{2}{c}{Exploration} & \multicolumn{2}{c}{Random walk}\\
$K$ & Local & +Mamba & Local & +Mamba\\
\hline
4  & $3.85\times10^{-4}$ & $2.42\times10^{-4}$ & $5.58\times10^{-4}$ & $2.78\times10^{-4}$\\
8  & $1.75\times10^{-3}$ & $1.64\times10^{-3}$ & $1.42\times10^{-3}$ & $1.21\times10^{-3}$\\
16 & 0.0141 & 0.0133 & $8.69\times10^{-3}$ & $7.82\times10^{-3}$\\
32 & 0.133 & 0.0933 & 0.0763 & 0.0458\\
64 & 0.520 & 0.357 & 0.287 & 0.156\\
\hline
\end{tabular}
\caption{Revisit MSE across worlds with different numbers of hidden coefficients.}
\label{tab:synthetic-k}
\end{table}

\begin{table}[t]
\renewcommand{\thetable}{7a}
\renewcommand{\theHtable}{appendix.toy-models}
\centering\small
\setlength{\tabcolsep}{4pt}
\begin{tabular}{lccr}
\hline
Memory configuration & Width & Extra projections & Params (k)\\
\hline
64, direct & 64 & None & 105\\
64, projected & 64 & $64\to64\to64$ & 113\\
128, projected & 128 & $64\to128\to64$ & 205\\
\hline
\end{tabular}
\caption{Memory configurations with the same width-64 Transformer. Projections act before and after Mamba; parameters count the full predictor.}
\label{tab:toy-models}
\end{table}
\addtocounter{table}{-1}

\begin{figure*}[t]
\centering
\includegraphics[width=.96\textwidth]{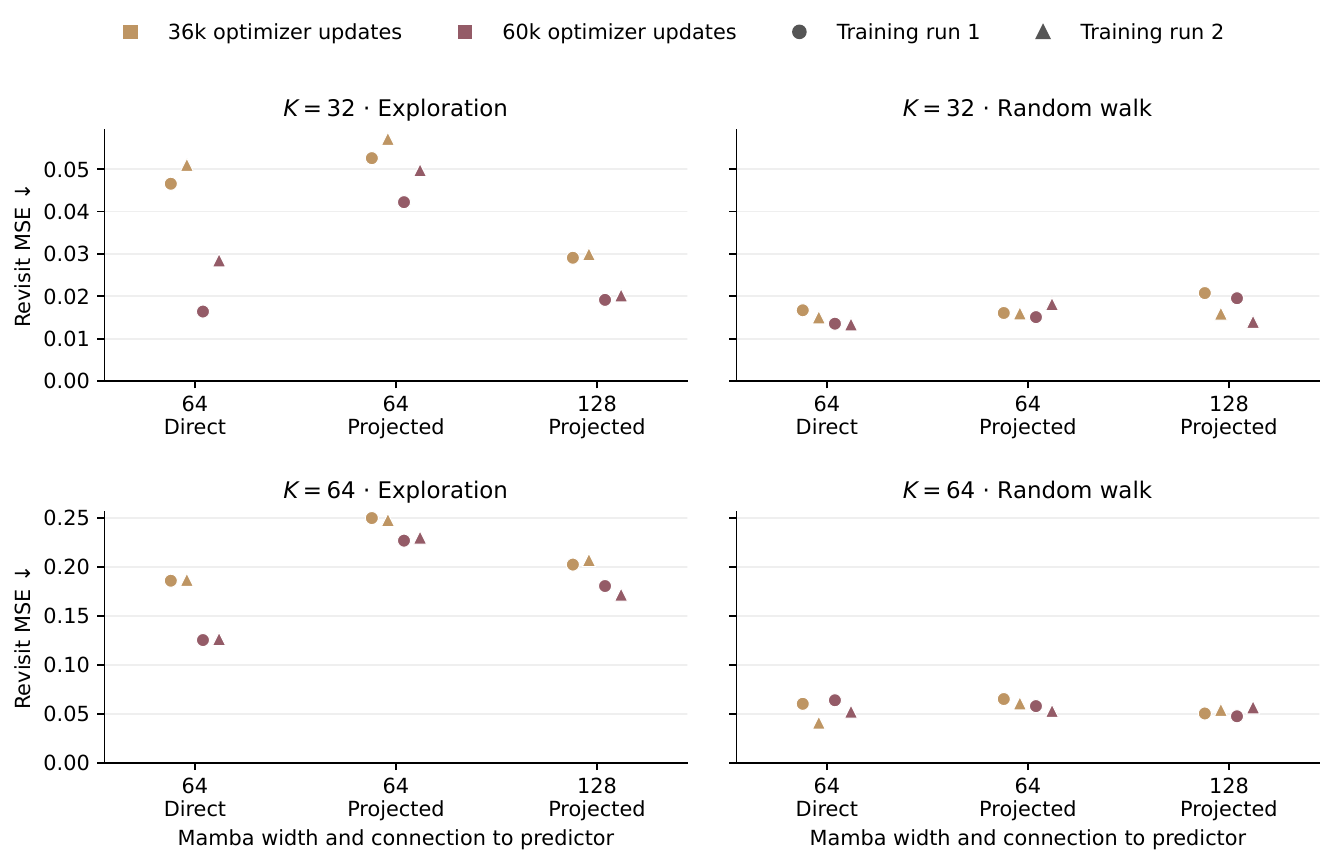}
\caption{Revisit MSE for the memory configurations in Table~\ref{tab:toy-models}. Colors distinguish training duration; markers distinguish two independent training runs. Rows vary the number of hidden coefficients, and columns vary the evaluation policy.}
\label{fig:toy-capacity}
\end{figure*}

\paragraph{Capacity gains depend on the interface and training.}
Figure~\ref{fig:toy-capacity} shows why width alone gives an incomplete picture. Under the exploration policy, widening the projected memory improves prediction across both worlds and training durations. Yet the wider model does not consistently outperform the smaller, directly connected memory. In the independent-value world, the direct model performs better after longer training; in the shared-coefficient world, their ordering varies between runs. The interface control therefore changes the interpretation: extra capacity can help within one design, while a simpler connection can make a smaller memory more effective.

Continuing training also improves performance on exploration trajectories while sometimes worsening it on random walks. Some validation curves are still improving at the final endpoint. These comparisons show how capacity gains depend on training duration and the trajectories on which memory is used. They are qualitatively consistent with our explanatory view that a memory's useful capacity depends on the downstream prediction problem, rather than its width alone.

\paragraph{Making history easier to decode need not help prediction.}
Finally, we add an auxiliary objective that asks memory to reconstruct past values, and compare against continuation with the original prediction objective. The auxiliary decoder learns, but next-value prediction becomes worse under both evaluation policies (Table~\ref{tab:toy-controls}). Improving access to history through a separate decoder can therefore conflict with the representation used by the predictor. This connects to our video results: memory quality should be assessed through its contribution to generation as well as through what a probe can recover.

\begin{table}[t]
\renewcommand{\thetable}{7b}
\renewcommand{\theHtable}{appendix.toy-controls}
\centering\small
\setlength{\tabcolsep}{4pt}
\begin{tabular}{lrr}
\hline
\multicolumn{3}{l}{Context availability ($K=64$, exploration)}\\
Target position & Local & +Mamba\\
\hline
Inside the local window & $1.41\times10^{-3}$ & $4.27\times10^{-3}$\\
Outside the local window & 0.999 & 0.683\\
\hline
\multicolumn{3}{l}{Auxiliary historical prediction ($K=32$)}\\
Policy & Prediction only & +History loss\\
\hline
Exploration & 0.0392 & 0.0702\\
Random walk & 0.0170 & 0.0343\\
\hline
\end{tabular}
\caption{Controls for the source of the memory benefit and the effect of auxiliary supervision.}
\label{tab:toy-controls}
\end{table}
\addtocounter{table}{-1}

\subsection{Implementation and evaluation details}
\paragraph{World generation and trajectories.}
Each world samples $K\in\{4,8,16,32,64\}$ coefficients $c_j\sim\mathrm{Uniform}\{0,\ldots,15\}$. With $N=64$, $m=N/K$, and $q=jm+r$, the observed value is
\begin{equation}
 y(q)=\frac{(m-r)\xi_j+r\xi_{(j+1)\bmod K}}
 {\sqrt{(m-r)^2+r^2}},\qquad \xi_j=\frac{2c_j-15}{\sqrt{85}}.
 \label{eq:toy-world}
\end{equation}
Each position has zero mean and unit variance across worlds. Actions $a_t\in\{-1,+1\}$ move to $q_{t+1}=(q_t+a_t)\bmod N$. Episodes contain 128 transitions. During exploration, the agent moves toward a nearest unvisited position with probability $0.8$ and otherwise chooses a random direction; after coverage, it persists in its previous direction with probability $0.8$. Random-walk evaluation chooses either direction with equal probability. The main comparisons use ground-truth observation histories, with memory reset between episodes.

\paragraph{Models and the coefficient sweep.}
Local has two Transformer layers, width 64, four heads, and 71.7k parameters. Local+Mamba adds one Mamba-1 layer with width 64, state size 16, expansion 2, and convolution width 4; its recurrent cache contains 2,560 float32 values. Paired models share initial reader weights, minibatches, and next-observation MSE supervision. The five-$K$ study uses one initialization per $K$, 6,000 AdamW updates, learning rate $3\times10^{-4}$, batch size 16, and gradient clipping at 1. We select checkpoints by all-transition MSE on 256 exploration validation episodes, evaluated every 250 updates.

Each test policy uses 4,096 held-out episodes. Evaluation paths are shared across $K$, while coefficients and training data are sampled separately. A target is visited if $q_{t+1}\in\{q_0,\ldots,q_t\}$; the target observation at $t+1$ is excluded from the input history. Exploration and random-walk tests contain 266,240 and 454,339 visited targets, respectively, including 138,305 and 130,227 outside the local window. Full-history oracle MSE is below $10^{-14}$.

\paragraph{Capacity and supervision controls.}
The capacity comparison uses $K=32,64$ and two independent training runs, with seeds 900 and 901 controlling initialization and training-data sampling. These are repetitions of the same protocol. Each uses a fixed pool of 6,000 minibatches; the checkpoints at 36,000 and 60,000 updates reflect repeated training on that pool, rather than additional unique data. We keep learning rate $3\times10^{-4}$ and evaluate the endpoints directly. The two budgets correspond to 73.7M and 122.9M transition presentations from a 12.3M-presentation pool. The width-128 cache contains 5,120 values. A separate continuation at learning rate $10^{-4}$ yields higher exploration error than the original rate for the direct width-64 model in both worlds and repetitions.

The auxiliary-supervision control continues the direct width-64 model at $K=32$ from 36,000 to 42,000 updates, using one training run. Historical-query supervision is added only to the auxiliary condition; the comparison continues with the original objective. Table~\ref{tab:toy-controls} reports endpoint errors. Both inside- and outside-window predictions worsen with the auxiliary objective, and its best validation checkpoint remains the starting checkpoint.

\section{Two-stage prediction on speech and music}
\label{sec:audio-study}
Our video experiments are motivated by a shared, relatively low-dimensional world underlying many high-dimensional observations. Different views reveal the same environment, giving memory a persistent structure to accumulate. We turn to speech and music to explore how far this motivation extends beyond spatial worlds. Both are sequential prediction tasks, but their temporal regularities differ from revisiting a scene. We examine whether the same two-stage approach---prediction pretraining followed by joint adaptation---provides useful memory in these domains.

\subsection{Experimental setting and comparison}
\paragraph{Predicting beyond a local audio context.}
We use speech from LibriSpeech and music from MusicNet. Each example contains seven seconds of history followed by a one-second prediction target. A frozen audio codec maps the waveform to latent vectors. The local Transformer predicts the next second from only the final second of history; the memory-augmented model additionally receives a Mamba summary of the full history. We evaluate prediction error in latent space, using deterministic regression with clean inputs.

\paragraph{Separating prediction learning from downstream benefit.}
We first train Mamba to predict the next latent within the history. We then remove its prediction head and jointly adapt memory with the local Transformer for the longer prediction horizon. The memory summary enters through residual adapters. To isolate its contribution, the baseline and memory model start from the same pretrained Transformer and continue training on the same examples. This comparison distinguishes learning predictable features during pretraining from supplying information that improves prediction beyond the available local context.

\subsection{Results and interpretation}
\paragraph{Memory learns predictive features, but adds little downstream benefit.}
Table~\ref{tab:audio-two-stage} shows that pretraining improves adjacent-latent prediction over a constant training-mean reference in both domains. After joint training, however, the memory model and local baseline have nearly identical test errors. The small difference favors memory for speech and the baseline for music. These results show that successful prediction pretraining alone is insufficient to produce a useful downstream memory in this setting.

\begin{table}[t]
\centering\small
\setlength{\tabcolsep}{3.5pt}
\begin{tabular}{lrr}
\hline
Development-selected result & Speech & Music\\
\hline
Stage 1 development MSE & 0.9018 & 0.8964\\
Stage 1 training-mean reference & 0.9980 & 1.0112\\
\hline
Stage 2 test training-mean reference & 1.0010 & 1.0015\\
Continued local backbone & 0.9816 & 0.9600\\
+Pretrained state-space memory & 0.9798 & 0.9604\\
Relative error reduction & $+0.179\%$ & $-0.036\%$\\
\hline
\multicolumn{3}{l}{Stage 2 final endpoint: training / development MSE}\\
Local, speech & \multicolumn{2}{c}{0.9764 / 0.9861}\\
+Memory, speech & \multicolumn{2}{c}{0.9717 / 0.9852}\\
Local, music & \multicolumn{2}{c}{0.9564 / 0.9677}\\
+Memory, music & \multicolumn{2}{c}{0.9540 / 0.9682}\\
\hline
\end{tabular}
\caption{\textbf{Prediction learning and downstream generalization.} MSE $\downarrow$ in normalized latent space. Stage 1 predicts adjacent history latents; Stage 2 predicts the next second, so their errors describe different tasks. The lower block evaluates the same fixed 1,000 training excerpts and all 1,000 development excerpts at update 3,130.}
\label{tab:audio-two-stage}
\end{table}

The training and development errors help explain this gap. Memory improves the training fit in both domains, but this translates into little development improvement for speech and a deterioration for music. Stage~1 rewards prediction of the immediately adjacent latent, whereas Stage~2 requires information about a longer future segment beyond what the local context already supplies. A representation can serve the first objective without exposing the information needed for the second.

\paragraph{What does this tell us about shared structure?}
The contrast with video suggests that the benefit of state-space memory depends on the structure available across observations and how the prediction task uses it. In navigation, earlier views provide evidence about an environment that persists as the camera moves. In the tested audio tasks, the longer history contributes little through the learned summary, even though Mamba learns to predict adjacent observations. Testing this explanation directly calls for varying shared structure while holding the prediction task and memory interface fixed.

Together with the toy study, these results sharpen our motivation. The toy shows that a persistent world can support useful recall, while its interface and auxiliary-loss controls show that access to history must be aligned with prediction. The audio results likewise separate learning a predictive representation from obtaining downstream gains. For video world models, this motivates designing memory around the information the generator needs from the shared environment, and evaluating how it complements the visual context.

\subsection{Implementation and evaluation details}
\paragraph{Data and latent representation.}
We use LibriSpeech \texttt{train-clean-100} and MusicNet, with 10,000/1,000/1,000 train/development/test excerpts per domain. Source groups are disjoint across splits: 200/25/26 speech speakers and 231/33/65 music recordings. Each eight-second excerpt is resampled to 16\,kHz. A frozen DAC codec produces 1,024-dimensional latents at 50\,Hz, normalized per channel using the training history and target frames of each domain. We encode the seven-second history, its final one-second local context, and the next one-second target independently from their waveform segments, preventing the noncausal codec from crossing the prediction boundary. The downstream task predicts 50 future latent vectors from 50 local vectors, optionally conditioned on 350 history vectors. MSE is averaged over channels, prediction positions, and excerpts.

\paragraph{Architecture and training.}
Stage~1 uses two width-64 Mamba layers (state size 8) and a linear decoder, trained on 349 adjacent latent pairs within each history with SmoothL1 ($\beta=0.1$). Stage~2 retains the development-selected memory and removes that decoder. The pretrained local Transformer has two layers, width 64, two heads, feed-forward width 128, and 50 learned future queries. The memory model broadcasts its final width-64 output through a two-layer residual adapter after each Transformer block. Zero-initialized adapter outputs preserve the initial backbone prediction; the backbone, memory, and adapters then update jointly. The baseline and memory model have approximately 202k and 315k parameters, respectively.

Stage~1 uses 12,520 updates per domain; both Stage~2 models receive 3,130 updates with the same sample order and global batch size 32. AdamW uses initial learning rate $3\times10^{-4}$, 313-step warmup, cosine decay, and gradient clipping at 1. The memory model additionally incurs the Stage~1 pretraining cost. Each stage stops jointly after all its runs show five epochs without a $0.1\%$ development improvement, following at least ten epochs.

\paragraph{Checkpoint selection and evaluation.}
Checkpoints minimize Stage~1 development SmoothL1 or Stage~2 development MSE, with the common Stage~2 starting point also eligible. Development selection chooses baseline/memory updates 936/2,340 for speech and 1,560/156 for music. Table~\ref{tab:audio-two-stage} reports these selected models and the training/development errors at the common final endpoint. Final-endpoint test errors follow the same ordering as the selected models, favoring memory for speech and the baseline for music. We use one training seed per domain. These test data were also used in earlier exploratory analyses; checkpoint selection and stopping for this comparison use only development data.

\FloatBarrier
\section{Implementation details}
\label{sec:implementation}
\paragraph{Spatial encoder and predictor.}
The convolutional encoder's grid is flattened in row-major order and projected to tokens of width $d_m$. An action embedding is broadcast across the grid, concatenated with each token, and projected back to $d_m$:
\begin{equation}
 u_t^j=P\big([P_z\,\mathrm{Conv}(z_t)^j;P_a a_t]\big).
 \label{eq:tokens}
\end{equation}
Residual, pre-normalized Mamba layers share weights across spatial positions, followed by output normalization. The pretraining decoder uses a linear projection, restores the spatial grid, and applies transposed convolution and resizing to the latent resolution. SmoothL1 is averaged over latent coordinates, valid transitions per sample, and then the batch. Padding, burn-in targets where configured, and the final output without a successor are excluded. The action paired with $z_t$ is the outgoing $a_t$. Targets remain clean even when history is corrupted. See Sec.~\ref{sec:exp-protocols} for the training settings.

\paragraph{Block structure and memory reader.}
The native OASIS block applies spatial self-attention and its MLP, followed by causal temporal self-attention and its MLP. Each of these four branches uses pre-normalization, adaptive scale/shift, and a condition-dependent channelwise residual gate; noise and incoming action embeddings supply the modulation. The Mamba reader then adds a separate residual, with affine layer normalization on queries and memory, independent query and key/value projections, output projection, and a learned scalar gate initialized to $10^{-3}$ in LoopNav. It uses no adaptive modulation or post-addition normalization. In WorldMem, native reference attention and its MLP additionally follow the temporal MLP, before the Mamba reader; only local slots receive the added Mamba residual. Figure~\ref{fig:stage2-architecture} depicts the OASIS order.

\paragraph{Diffusion reader and optimization.}
Each DiT block has its own cross-attention projections and learned scalar gate. The reader attends across spatial memory tokens at the corresponding frame, without pooling memory outputs across time. Our experiments use both LoRA~\cite{hu2022lora} and full tuning of the generator during Stage 2, jointly with the memory producer and its cross-attention adapters. In the LoRA recipe, attention QKV LoRA parameters and action/pose conditioning modules where present are optimized, while other pretrained backbone weights remain frozen. The full-tuning recipe also updates the pretrained generator weights. The Stage 1 prediction decoder is excluded from the generation path and is not optimized in Stage 2. The diffusion loss uses the backbone's causal fused-SNR weights and averages valid local targets:
\begin{equation}
 \mathcal L_{\rm diff}=\mathbb E\left[
 \frac{\sum_t \iota_t w_t\|\widehat v_t-v_t\|^2_{\rm mean}}
      {\sum_t \iota_t}\right],
\end{equation}
where $\iota_t$ selects valid targets. See Sec.~\ref{sec:exp-protocols} for optimization settings.

\paragraph{Causal cache and noise descriptors.}
Real prefix frames are scanned before local-window training targets; the one-frame output shift gives the first local target a nonzero condition when a prefix exists. At rollout, observed frames and outgoing actions prefill the cache in order, with padding skipped. Stored conditions stay with their corresponding frames as the window slides. Intermediate denoising iterates never update memory.

Mamba-DF supplies corrupted in-window latents together with $(k,\alpha_k,\sigma_k)$. A projection of the timestep-embedding difference from step zero and a separate projection of $(\alpha_k-1,\sigma_k)$ are added to action-fused tokens at all spatial positions. Outside-window prefixes stay clean with descriptor $(0,1,0)$. Ordinary online memory reads finalized latents with clean descriptors. Section~\ref{sec:memory-interface-controls} describes the alternative noise-descriptor replay protocol.

\FloatBarrier
\section{Experimental protocols and additional ablations}
\label{sec:extras}

Section~\ref{sec:exp-protocols} describes the data splits and metric aggregation, the LoopNav backbones and reference policies, and the recipes for Stage~1 memory pretraining and Stage~2 joint training. It also gives the LoopNav rollout settings and the Memory Maze training and sampling settings. For the OASIS memory-width sweep in Sec.~\ref{sec:ablations}, it reports rollout quality, model size, and training and inference speed (Table~\ref{tab:exp-oasis-width-efficiency}). Section~\ref{sec:exp-retrieval-control} compares reference selection with and without Mamba using a fixed WorldMem generator. It examines how Mamba complements pose-guided selection and how retrieval accuracy relates to rollout quality when pose is withheld. Section~\ref{sec:memory-interface-controls} describes inference-time noise conditioning for Mamba-DF on OASIS. It compares the in-window $k=14$ setting used in the main text with $k=0$ throughout the history, using the same clean history latents in both settings.

\subsection{Main experiment protocols}
\label{sec:exp-protocols}

\paragraph{Data and aggregation.}
LoopNav contains 28,800 trajectories, split into 23,040 training, 2,880 validation, and 2,880 test trajectories. We train OASIS on TURN and WorldMem on TURN, ABA (the \texttt{ABA\_FIXED} split), and ABCA. We score 240 held-out TURN trajectories for OASIS and 720 held-out trajectories for WorldMem, with 240 of each task. The OASIS evaluation covers 6,111 generated frames. Mean PSNR, SSIM, LPIPS, and DreamSim where available give each trajectory equal weight after averaging over its aligned return frames. Per-frame curves average only trajectories that reach the given frame. For the OASIS main plot, we score decoded return videos with the pretrained DreamSim ensemble on synchronized ground-truth frames and compare with the released OASIS checkpoint on the same panel. For Memory Maze, we evaluate the first 50 indexed rollout clips from the held-out episode split. These overlapping clips come from three episodes. We average PSNR and LPIPS over the 50 clips and all 15 generated chunks, using rollout sampling seed 42.

\paragraph{LoopNav backbones and training.}
We initialize the backbones from \textbf{OASIS-500M} and \textbf{WorldMem Minecraft}. The main joint models use a Mamba width of 2,048. We train Stage~1 for 10,000 optimizer steps with a global batch size of 32. The main Stage~2 comparisons use rank-8 LoRA, 20,000 optimizer steps, a global batch size of 16, and a learning rate of $2\times10^{-5}$. OASIS-500M generates at 20 FPS with a 32-frame window and 10 DDIM steps per frame.

Both WorldMem variants follow LoopNav's training recipe to select eight references from earlier frames. With probability 0.1, the references are sampled uniformly. Otherwise, candidates are ranked by the minimum camera-pose distance to any frame in the local window. At evaluation, both variants use upstream WorldMem's greedy retrieval~\cite{xiao2025worldmem}, which favors views that cover previously uncovered parts of the target field of view and penalizes temporal distance. WorldMem generates at 10 FPS with seven recent frames, one target slot, eight retrieved references, and 20 DDIM steps per frame.

\textbf{LoopNav Stage~1: Memory pretraining.} We use frozen ViT-L/20 VAE posterior means, scaled once by $0.07843137255$. The four-layer Mamba uses $d_{\mathrm{state}}=16$, a temporal convolution of width four, and an expansion factor of two. Its spatial tokens are concatenated with a broadcast embedding of the 25-dimensional action and projected back to the memory width. OASIS draws uniform windows of up to 68 frames at 20 FPS, while WorldMem uses windows of up to 256 frames at 10 FPS. The loss predicts the next clean VAE latent with SmoothL1 ($\beta=0.1$) at each valid transition without loss burn-in. During pretraining, half of the histories are clean and the other half are eligible for diffusion corruption. We use AdamW with learning rate $10^{-4}$, betas $(0.9,0.999)$, weight decay $0.01$, 500 warmup steps, cosine decay, and BF16.

\textbf{LoopNav Stage~2: Joint diffusion training.} LoRA uses rank 8 and scaling parameter $\alpha=8$. AdamW uses betas $(0.9,0.99)$, weight decay $0.002$, and a constant learning rate after 1,000 warmup updates. The standard generator runs use FP16 mixed precision, a 1,000-step sigmoid training noise schedule, $v$-prediction, and causal fused-SNR weighting. WorldMem uses eight local slots, plus retrieved reference slots, and samples windows from all training tasks. The WorldMem baseline retains the same generator training recipe. The official evaluation reference policy is shared by the two WorldMem variants.

\paragraph{LoopNav memory and rollout.}
The LoopNav VAE latent has shape $16\times18\times32$. The memory encoder emits a $3\times4$ grid of tokens with channel width $d_m$. The OASIS DiT hidden size is 1024; per-block key and value projections each map from $d_m$ to 1024. Standard OASIS joint training uses a clean Mamba input and up to 256 history frames before the local window. During evaluation the DiT starts from the most recent real frames, left-padding with the first frame when the prompt is shorter than the context. WorldMem prefills memory from the entire real outbound trajectory for the jointly trained model. Both evaluation pipelines roll out the remaining return under recorded actions. The OASIS width sweep uses the same split and rollout protocol.\footnote{For $d_m=256$, seven mixed-precision steps were skipped, giving 19,993 optimizer updates over 20,000 training steps.}

\textbf{WorldMem Mamba-DF.} During Stage~2, Mamba reads the full clean prefix before the local window and the noise-corrupted history within it (Sec.~\ref{sec:diffusion-memory}). At inference, WorldMem's upstream DDIM sampler stabilizes completed frames by assigning them diffusion timestep $k=14$ (the stabilization level of 15 minus one) and passing $\alpha_{14}z$ to the DiT without adding random noise~\cite{xiao2025worldmem}. We apply the same stabilization to Mamba's inputs for the up to seven completed frames inside the local window, using $\alpha_{14}z$ and the descriptor $(14,\alpha_{14},\sigma_{14})$ from Eq.~\eqref{eq:df-prelim}. Earlier frames enter Mamba as clean latents with descriptor $(0,1,0)$. We recompute the memory from the completed history once per target frame and reuse it throughout denoising.

\paragraph{Memory Maze backbone and training.} Both models in the main comparison fine-tune the full \textbf{DynamiCrafter-512} U-Net with a global batch size of 64 and a learning rate of $10^{-5}$. We report the joint Mamba model at 10,000 Stage~2 updates and the U-Net baseline at 20,000 updates. Training uses four-frame windows sampled from 16-frame, $256\times256$ clips, with the first image as an anchor and six-dimensional actions as input. The memory models jointly train a four-layer Mamba of width 128 initialized from the same Stage~1 checkpoint. During training, the memory models use image-anchor latent dropout of 0.3. The U-Net baseline uses a dropout rate of zero for this condition. At evaluation, all models start from four ground-truth frames and generate 15 chunks of 12 new frames using 50 DDIM steps and classifier-free guidance of 2.5.

\textbf{Memory conditioning in DynamiCrafter.} We reuse the U-Net's image-conditioning branch to give it access to memory. For frame $t$, $M_t$ is the $4{\times}4$ grid of spatial Mamba tokens produced from frames through $t-1$ and their outgoing actions. The U-Net uses the same frame-aligned tokens throughout denoising. A two-layer projection $P$ maps each memory token to the width of the anchor-image tokens $I$, which come from encoding and projecting the anchor image. The last layer of $P$ is initialized to zero.

In each spatial transformer, the U-Net applies spatial self-attention, conditioning cross-attention, and a feed-forward network in that order. The visual part of the cross-attention reads
\begin{equation}
 \begin{aligned}
 C_t &= [I;\,P(M_t)], & Q_t &= W_Q\operatorname{LN}(X_t), \\
 K_t &= W_K^{\mathrm{img}} C_t, & V_t &= W_V^{\mathrm{img}} C_t,
 \end{aligned}
\end{equation}
where $X_t$ is the spatial feature sequence after self-attention, $\operatorname{LN}$ denotes layer normalization, and $[\cdot\,;\,\cdot]$ concatenates tokens along the sequence dimension. The image and memory tokens share the existing image key and value projections and enter the same attention softmax. The resulting visual readout is combined with the existing text-conditioning readout in the cross-attention residual. The U-Net's temporal self-attention then operates on the updated features wherever a temporal transformer follows.

\paragraph{OASIS rollout quality and speed by memory width.}
Table~\ref{tab:exp-oasis-width-efficiency} complements the memory-width sweep in Sec.~\ref{sec:ablations} and Fig.~\ref{fig:exp-width} with rollout scores, model sizes, and measured speeds. Adding Mamba improves all four rollout metrics at every width shown, while retaining about 90\% of baseline inference throughput. At the width used in our main OASIS experiments ($d=2048$), training takes about 40\% longer per step. The training overhead is smaller at narrower widths and grows at $d=4096$. Quality scores weight all 240 trajectories equally. Training uses eight A800 GPUs, FP16, global batch size 16, and P2P/IPC. Times are medians over steps 50--100 sampled every ten steps. We measure autoregressive generation throughput on the same 240 trajectories with four A800 GPUs and DDIM10, timing only the generation loop.

\begin{table}[H]
  \centering
  \caption{OASIS TURN quality and efficiency w/o Mamba-DF.}
  \label{tab:exp-oasis-width-efficiency}
  \footnotesize
  \setlength{\tabcolsep}{2pt}
  \resizebox{\columnwidth}{!}{\begin{tabular}{@{}lrrrrrrr@{}}
    \toprule
    Width & PSNR $\uparrow$ & SSIM $\uparrow$ & LPIPS $\downarrow$ & DreamSim $\downarrow$ &
      \shortstack{Total\\params (M)} & \shortstack{Train\\(s/step) $\downarrow$} &
      \shortstack{Inference\\(fps/GPU) $\uparrow$} \\
    \midrule
    Baseline & 16.619 & 0.5022 & 0.3859 & 0.2020 & 608.99 & 0.3012 & 1.4257 \\
    128  & 17.467 & 0.5339 & 0.3227 & 0.1448 &   647.60 & 0.3778 & 1.2985 \\
    256  & 17.648 & 0.5407 & 0.3094 & 0.1331 &   653.22 & 0.3793 & 1.2981 \\
    512  & 17.866 & 0.5469 & 0.2959 & 0.1273 &   667.11 & 0.3803 & 1.2985 \\
    1024 & 18.029 & 0.5533 & 0.2788 & 0.1168 &   705.52 & 0.3979 & 1.2951 \\
    2048 & 19.251 & 0.5911 & 0.2178 & 0.0926 &   824.79 & 0.4228 & 1.2848 \\
    4096 & \textbf{19.434} & \textbf{0.5978} & \textbf{0.2053} & \textbf{0.0860} &
      1,233.21 & 0.5027 & 1.2772 \\
    \bottomrule
  \end{tabular}}
\end{table}

\subsection{Reference selection with a frozen WorldMem receiver}
\label{sec:exp-retrieval-control}
Our main WorldMem experiment supplies state-space memory directly to the generator. Here we examine another use of the same idea: can memory help decide which historical images the generator should see? We keep WorldMem frozen and change only its selected reference frames, so any generation benefit must come through reference selection.

\paragraph{Comparison.}
We compare two capacity-matched reference scorers, with and without access to Mamba states $H$, using the same candidate pool and reference budget. Each uses an MLP to greedily select references from candidate and local-context visual features, together with summaries of the references already selected. We test both pose-conditioned and pose-free selection. Generation is evaluated on 72 trajectories over a 16-frame horizon, with one fixed generator and sampling seed; this panel was also used during exploration. We additionally measure Strict TURN Hit@8, which records whether the designated matching view appears among the eight selected references.

\paragraph{Memory complements pose-guided selection.}
With pose available, adding memory improves PSNR, LPIPS, and DreamSim. The paired LPIPS interval supports the improvement.\footnote{The paired 95\% interval for the LPIPS change with pose is $[-0.0160,-0.0010]$; the interval without pose spans zero.} Because the generator is fixed, this result shows that memory can help it through the choice of visual evidence, in addition to the direct conditioning interface used in our main experiments. The benefit alongside pose is consistent with memory providing useful context beyond geometric matching alone.

\begin{center}
\small
\begin{tabular}{llr}
  \toprule
  Retrieval inputs & Metric & Effect of $H$ \\
  \midrule
  w/ pose & PSNR & $+0.213$ \\
  w/ pose & LPIPS & $-0.0086$ \\
  w/o pose & Strict TURN Hit@8 & $24.12\%\rightarrow28.69\%$ \\
  w/o pose & LPIPS & $+0.0003$ \\
  \bottomrule
\end{tabular}
\end{center}

\paragraph{A retrieval hit does not fully describe generation utility.}
Without pose, memory increases matching-view retrieval accuracy, but LPIPS is essentially unchanged and DreamSim worsens. Hit@8 rewards inclusion of one designated view, whereas the generator uses the entire reference set together with its local context. A plausible explanation is that finding the matching view alone does not ensure that the remaining references supply useful, complementary evidence. This contrast makes downstream generation quality essential when designing a memory-based selector: improving retrieval accuracy by itself is insufficient.

\begin{center}
\small
\begin{tabular}{lrrr}
    \toprule
    DreamSim $\downarrow$ & w/ $H$ & w/o $H$ & Difference \\
    \midrule
    w/ pose & 0.1780 & 0.1818 & -0.0038 \\
    w/o pose & 0.1838 & 0.1802 & 0.0037 \\
    \bottomrule
\end{tabular}
\end{center}

\subsection{Inference-time noise conditioning for Mamba-DF}
\label{sec:memory-interface-controls}

\paragraph{Noise-descriptor replay with clean latents.}
Mamba-DF is trained with noise descriptors, while rollout history consists of observed or finalized frames. We test whether the descriptor supplied with this clean history affects generation, using the same checkpoint, initial observations, actions, and sampling settings.
The comparison uses the same single-branch Mamba-DF checkpoint and the TURN protocol above. Both conditions feed Mamba clean observed or finalized generated latents. Clean replay uses $(0,1,0)$ for all completed history. The alternative assigns $(14,\alpha_{14},\sigma_{14})$ to completed history inside the current DiT window, at most 31 frames; outside-window history stays clean. The $k=14$ descriptor matches the timestep assigned to history by LoopNav's OASIS sampler: \texttt{stabilization\_level}$-1$, with \texttt{stabilization\_level}$=15$. No noise is added to these latents, padding is skipped, and the current target is excluded. Each condition recomputes the entire completed history once per generated frame and reuses the output during that frame's denoising steps. This lets a history frame return to clean descriptors when it leaves the window.
\begin{center}
\begin{tabular}{lc}
\hline
Replay condition & PSNR $\uparrow$\\
\hline
Clean replay & 12.803\\
Clean latents, in-window $k=14$ & 19.607\\
\hline
\end{tabular}
\end{center}
Matching the in-window descriptor to the DiT history timestep substantially improves generation in this replay setting. Neither condition adds noise to the history latents. Each rollout incorporates its own generated frames, so subsequent histories can diverge; the comparison measures the overall effect of the descriptor policy during autoregressive generation. This result motivates evaluating the inference-time descriptor together with Mamba-DF training; the mechanism behind the sensitivity remains an open question.

\FloatBarrier
\section{Memory representations and generalization}
\label{sec:related-extended}
\subsection{Complementary representations and readout}
\paragraph{Access to historical evidence.}
Historical-frame methods differ in how they select and expose observations. WorldMem retrieves images with poses and timestamps and reads them through state-aware attention~\cite{xiao2025worldmem}; Context-as-Memory concatenates camera-retrieved frames with generation targets~\cite{yu2025contextmemory}. Packing trades individual-frame fidelity for broader coverage: FramePack assigns compression rates by temporal proximity, feature similarity, or both~\cite{zhang2025framepack}, while WorldPack uses camera overlap~\cite{oshima2025worldpack}. Our WorldMem combination retains its pose inputs and visual bank, allowing us to measure the added value of an online summary alongside retrieved evidence.

\paragraph{Spatial organization and learning signals.}
GEN3C conditions generation on renderings of its persistent 3D cache~\cite{ren2025gen3c}. The point-map design of Wu et al.\ separates stable structure, temporal continuity, and appearance detail through a static map, recent frames, and historical references~\cite{wu2025spatialmemory}. GIM-World aggregates camera-conditioned historical features into pose-free memory queries and supervises camera-queryable geometry readouts using a frozen teacher~\cite{wei2026gimworld}. SMART's recurrent-slot readout supplies a coarse latent estimate and confidence alongside finite visual context~\cite{cetin2026smart}. These designs illustrate how compact summaries and detailed observations can coexist. Our observation-prediction objective learns the summary, and joint diffusion training adapts its content and readout to the generator's available evidence.

\paragraph{Recurrence, attention, and generation utility.}
Po et al.\ place block-wise state-space scans inside the diffusion backbone and evaluate spatial retrieval and reasoning~\cite{po2025longcontext}. LOCI combines camera-conditioned linear recurrence with historical attention: recurrent readouts shape queries that subsequent layers use to access retained observations~\cite{xia2026loci}. StateSpaceDiffuser freezes its prediction-trained state-space branch when conditioning diffusion alongside recent frames~\cite{savov2025statespacediffuser}. Echo-Memory compares context, compression, spatial summaries, and recurrence under a common interface, relating storage and readout to replay and revisit quality~\cite{king2026echomemory}. Our probes examine both what prediction-trained memory retains and what the jointly adapted generator uses, including its effect on attention to corresponding historical views.

\paragraph{Information and learning tradeoffs.}
In time-series forecasting, look-back horizon interacts with dataset size and model complexity~\cite{shi2024timeseriesscaling}. In language modeling, intrinsic entropy links context information to Bayes risk, and training-data size shapes the optimal context length~\cite{shi2026intrinsicentropy}. We examine a different capacity axis, Mamba latent width, using the compression--estimation model in Appendix~\ref{sec:proof} to interpret its empirical trends.

\subsection{Environment knowledge and online memory}
\label{sec:memory-generalization}
\paragraph{Two sources of remembered information.}
Learned parameters can retain familiar environment properties, whereas online state accumulates the current episode. Within a finite set of familiar maps, a small historical cue could identify a map or location whose details are already encoded in parameters.

\paragraph{Trajectories and maps define different splits.}
Independent trajectories may revisit training maps; independent maps additionally test unfamiliar environments. Generalization across trajectories, sequence lengths, and maps therefore tests different capabilities.

LoopNav uses village locations as the spatial split unit. The loader enforces village IDs 1--16 for training, 17--18 for validation, and 19--20 for testing within each of six biomes. The manifests contain 96/12/12 distinct village locations and 23,040/2,880/2,880 trajectories in train/validation/test, respectively, with all tasks at a location assigned to the same split. Each task contributes 7,680/960/960 trajectories. The main OASIS evaluation selects 240 TURN trajectories from the 960-trajectory TURN test split: five fixed trajectories per location and angle range, covering 12 locations and four ranges. WorldMem uses the corresponding 720-trajectory cohort, with 240 trajectories per task on the same 12 test locations.

We randomly split 300 procedurally generated Memory Maze episodes of 500 frames each into 270 training episodes and 30 held-out episodes. For the main comparison, we initialized Stage~2 from the Stage~1 checkpoint at 10,000 updates. Learned visual priors still contribute; we study online memory's additional value alongside visual context through its capacity, content, and use.

\FloatBarrier
\section{Additional LoopNav rollouts and visual context}
\label{sec:exp-qualitative}

\begin{figure}[t]
  \centering
  \includegraphics[width=\columnwidth]{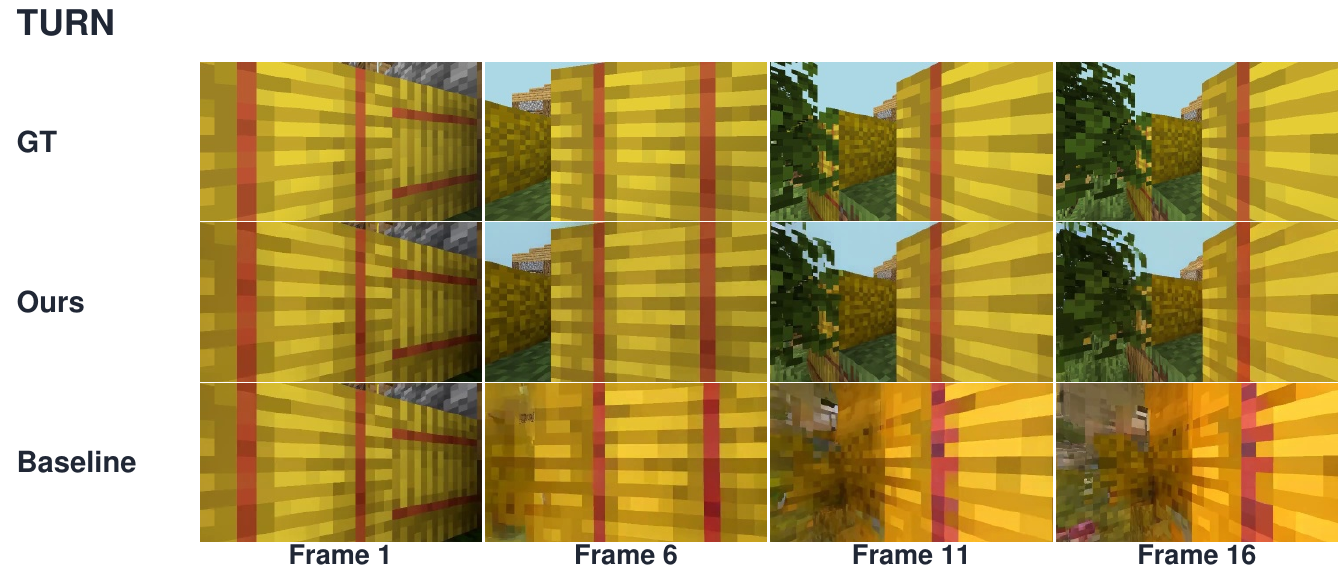}
  \caption{A short OASIS TURN rollout with Mamba-DF, shown alongside the baseline and ground truth.}
  \label{fig:exp-oasis-samples}
\end{figure}

\begin{figure*}[!tp]
  \centering
  \begin{minipage}{\textwidth}\small\textbf{TURN: additional return rollouts.} These examples compare the same return frames across ground truth and model outputs. TURN revisits views by reversing the camera rotation.\end{minipage}\par\medskip
  \includegraphics[width=.69\textwidth,height=.72\textheight,keepaspectratio]{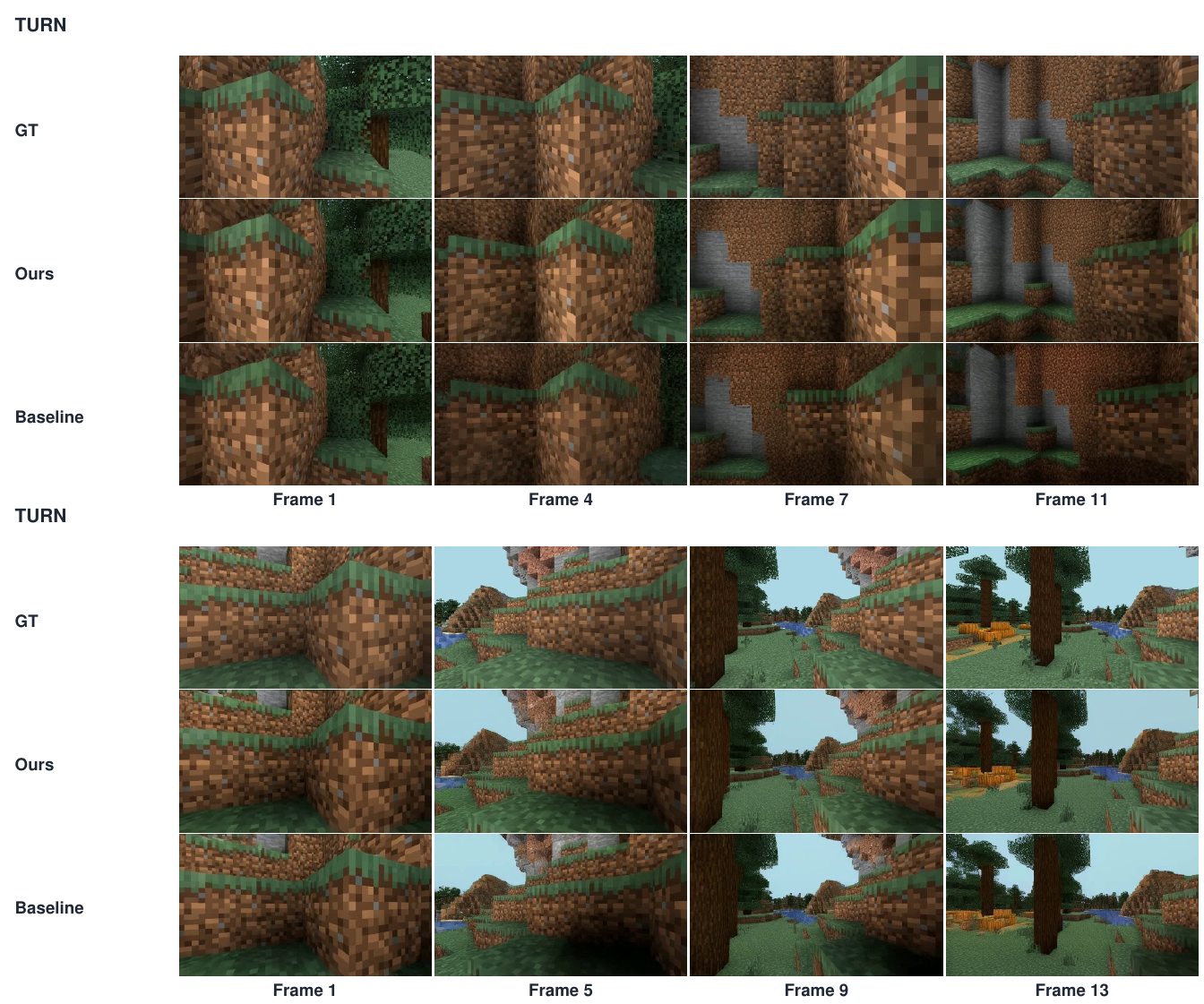}
  \caption{Additional WorldMem TURN rollouts. Labels show the displayed return frames.}
  \label{fig:exp-worldmem-extra-turn}
\end{figure*}

\begin{figure*}[!tp]
  \centering
  \begin{minipage}{\textwidth}\small\textbf{ABA: additional return rollouts.} ABA includes translation between locations before revisiting the earlier area. Increasing display gaps retain more detail near the start of the return.\end{minipage}\par\medskip
  \includegraphics[width=.69\textwidth,height=.72\textheight,keepaspectratio]{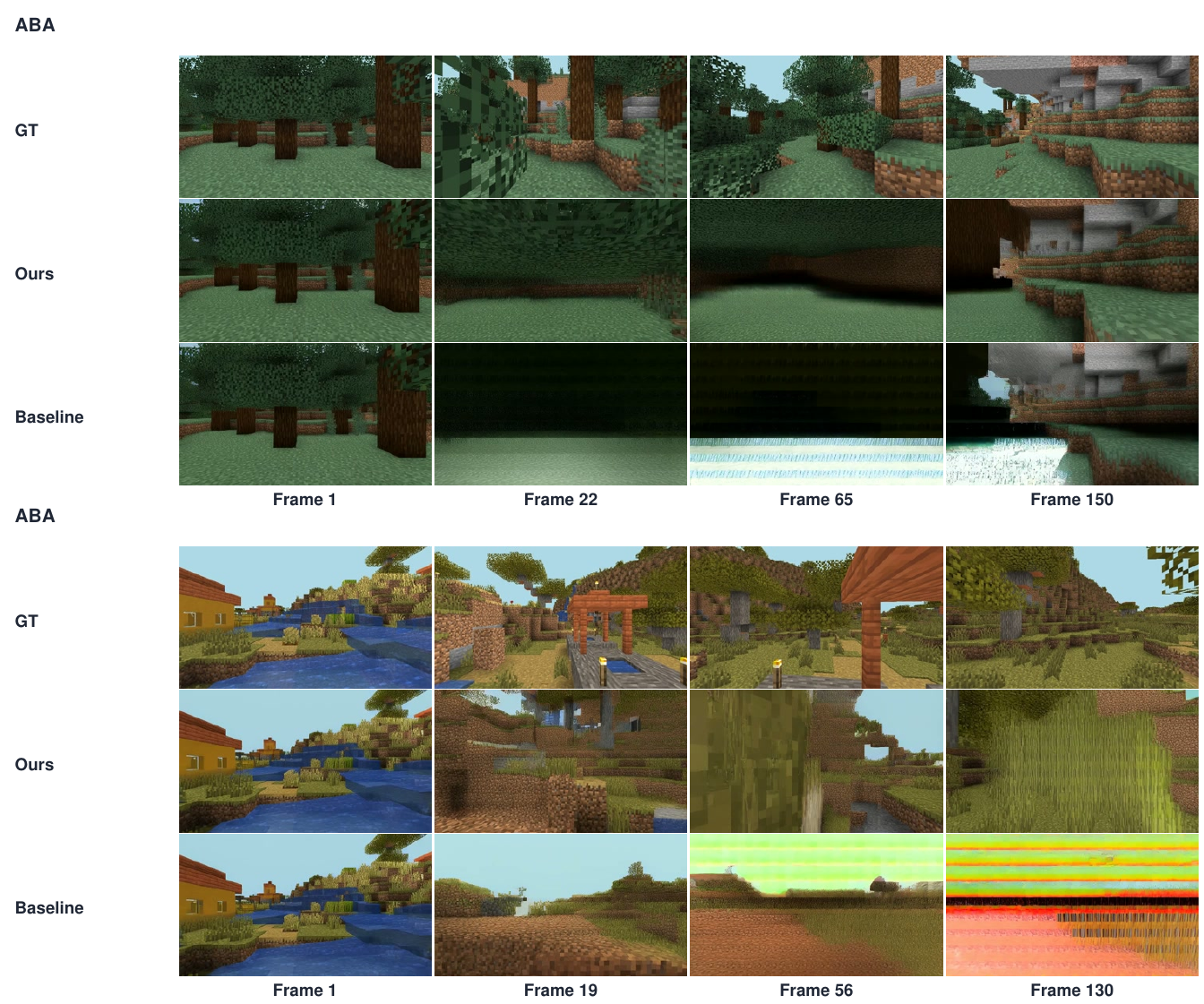}
  \caption{Additional WorldMem ABA rollouts. Labels show the displayed return frames.}
  \label{fig:exp-worldmem-extra-aba}
\end{figure*}

\begin{figure*}[!tp]
  \centering
  \begin{minipage}{\textwidth}\small\textbf{ABCA: additional return rollouts.} ABCA revisits an earlier area after a longer multi-location route. The displayed frames align ground truth and predictions along the same return trajectory.\end{minipage}\par\medskip
  \includegraphics[width=.69\textwidth,height=.72\textheight,keepaspectratio]{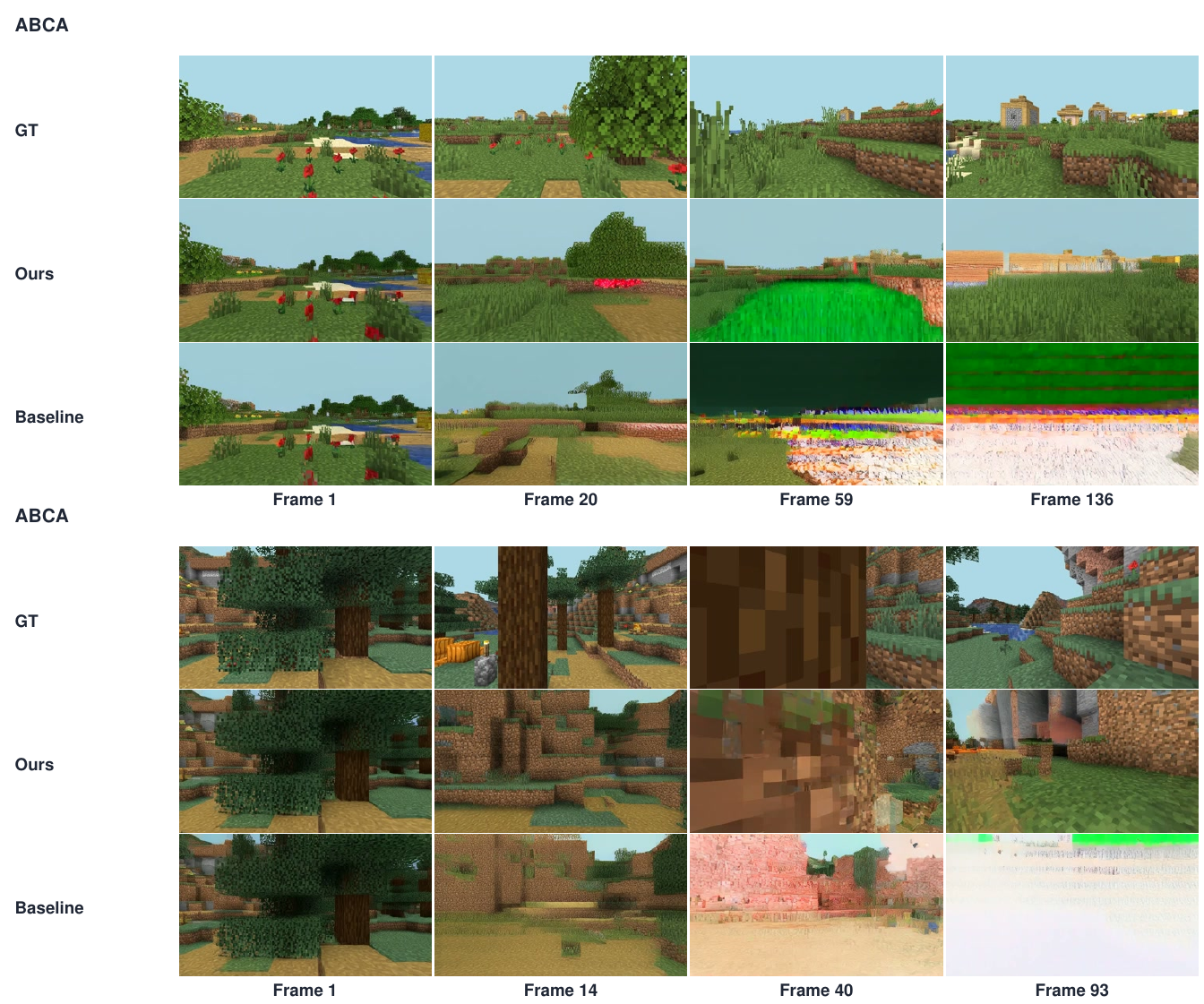}
  \caption{Additional WorldMem ABCA rollouts. Labels show the displayed return frames.}
  \label{fig:exp-worldmem-extra-abca}
\end{figure*}

\begin{figure*}[!tp]
  \centering
  \begin{minipage}{\textwidth}\small\textbf{TURN: what the generator sees.} Each query is shown with its actual local DiT window and eight retrieved references. GT and AR distinguish recorded exploration frames from generated return frames; the target image is withheld.\end{minipage}\par\medskip
  \includegraphics[width=\textwidth,height=.72\textheight,keepaspectratio]{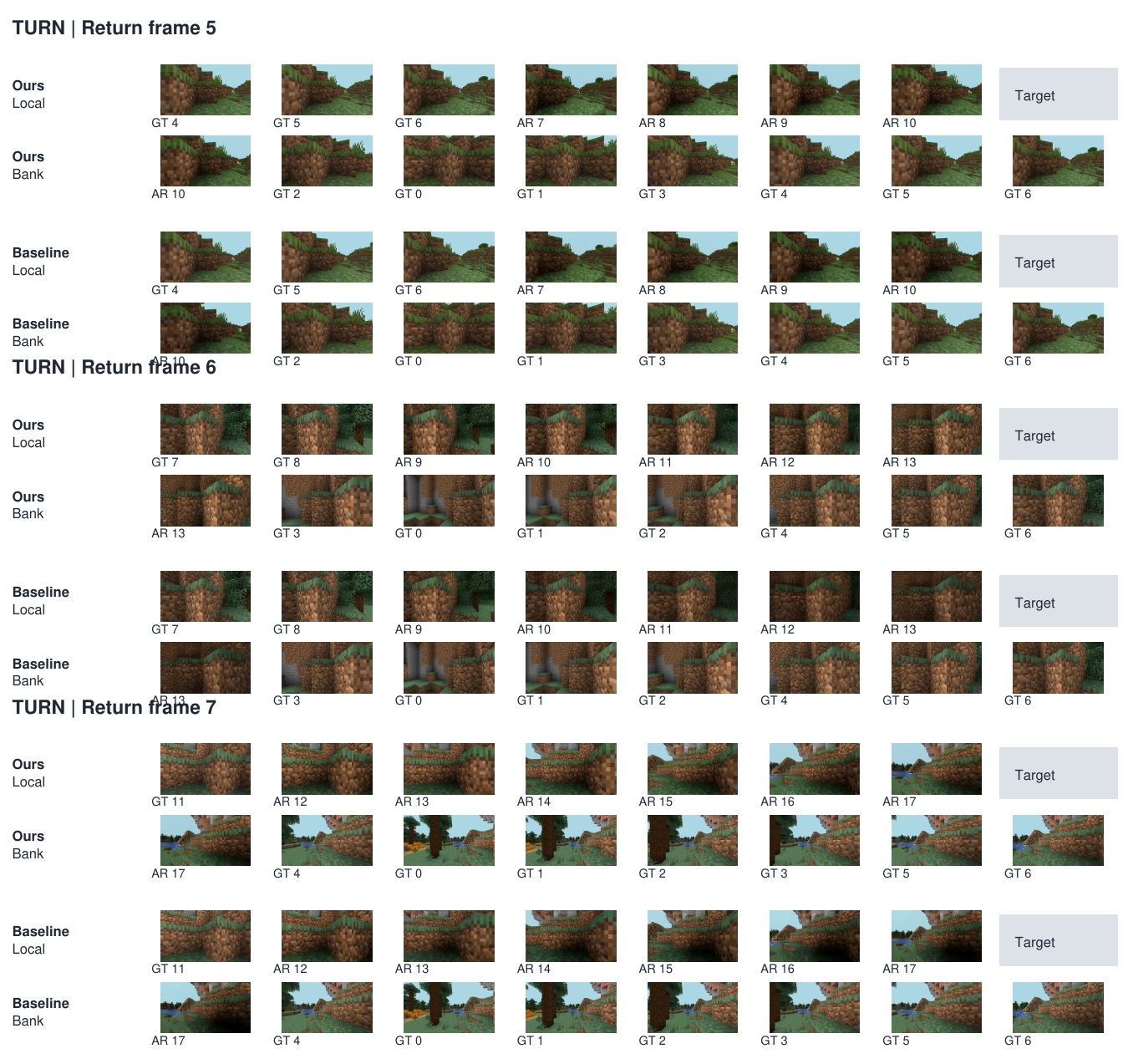}
  \caption{WorldMem TURN. Actual DiT context and retrieved references.}
  \label{fig:exp-worldmem-context-turn}
\end{figure*}

\begin{figure*}[!tp]
  \centering
  \begin{minipage}{\textwidth}\small\textbf{ABA: what the generator sees.} The midpoint queries show which recorded and generated frames are available after translation. Retrieved reference images supplement the local temporal-attention window.\end{minipage}\par\medskip
  \includegraphics[width=\textwidth,height=.72\textheight,keepaspectratio]{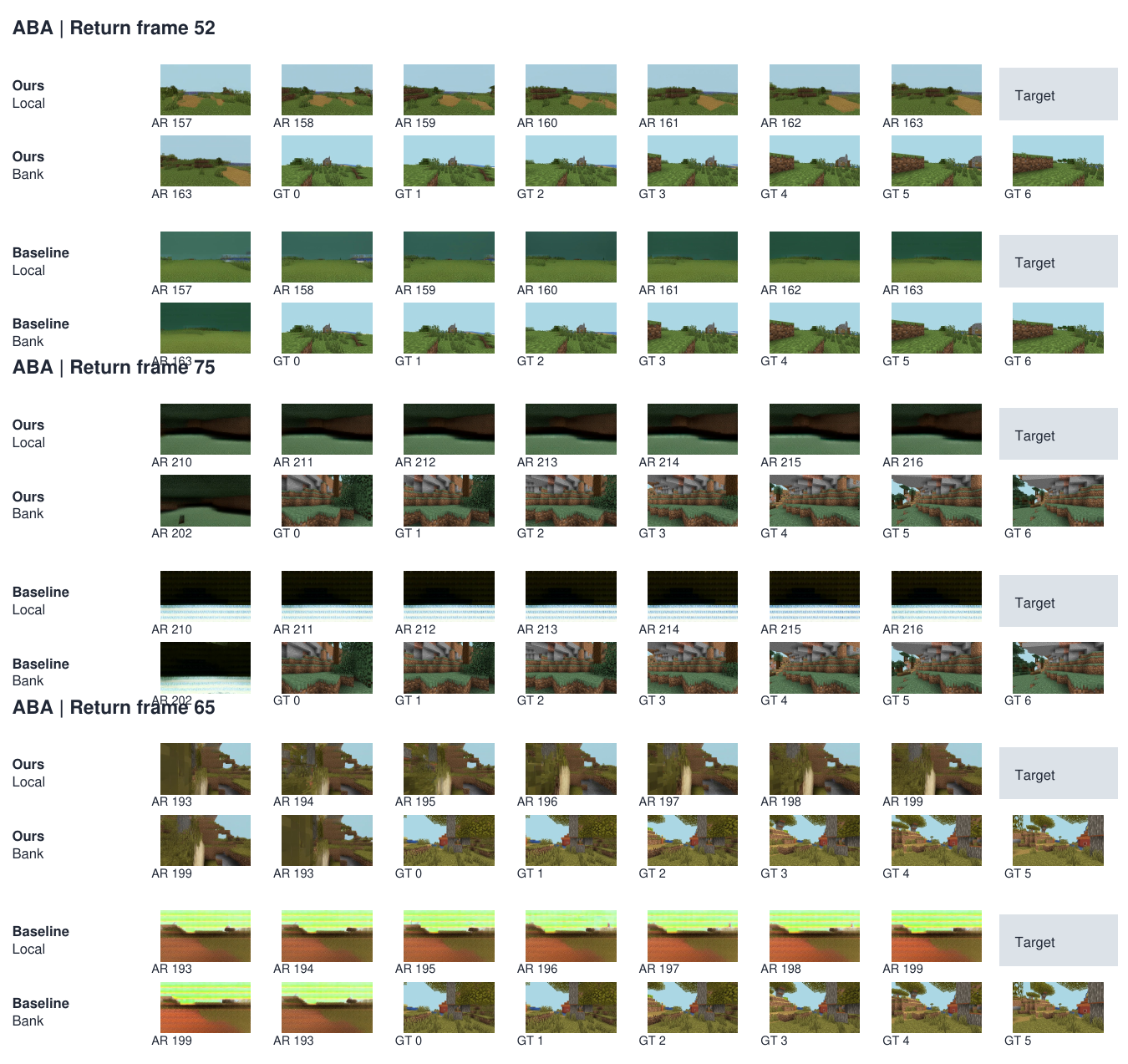}
  \caption{WorldMem ABA. Actual DiT context and retrieved references.}
  \label{fig:exp-worldmem-context-aba}
\end{figure*}

\begin{figure*}[!tp]
  \centering
  \begin{minipage}{\textwidth}\small\textbf{ABCA: what the generator sees.} These longer-route queries expose the local-window and retrieved-reference inputs together. Frame indices are zero-based at 10 Hz; the target slot does not reveal its ground-truth image.\end{minipage}\par\medskip
  \includegraphics[width=\textwidth,height=.72\textheight,keepaspectratio]{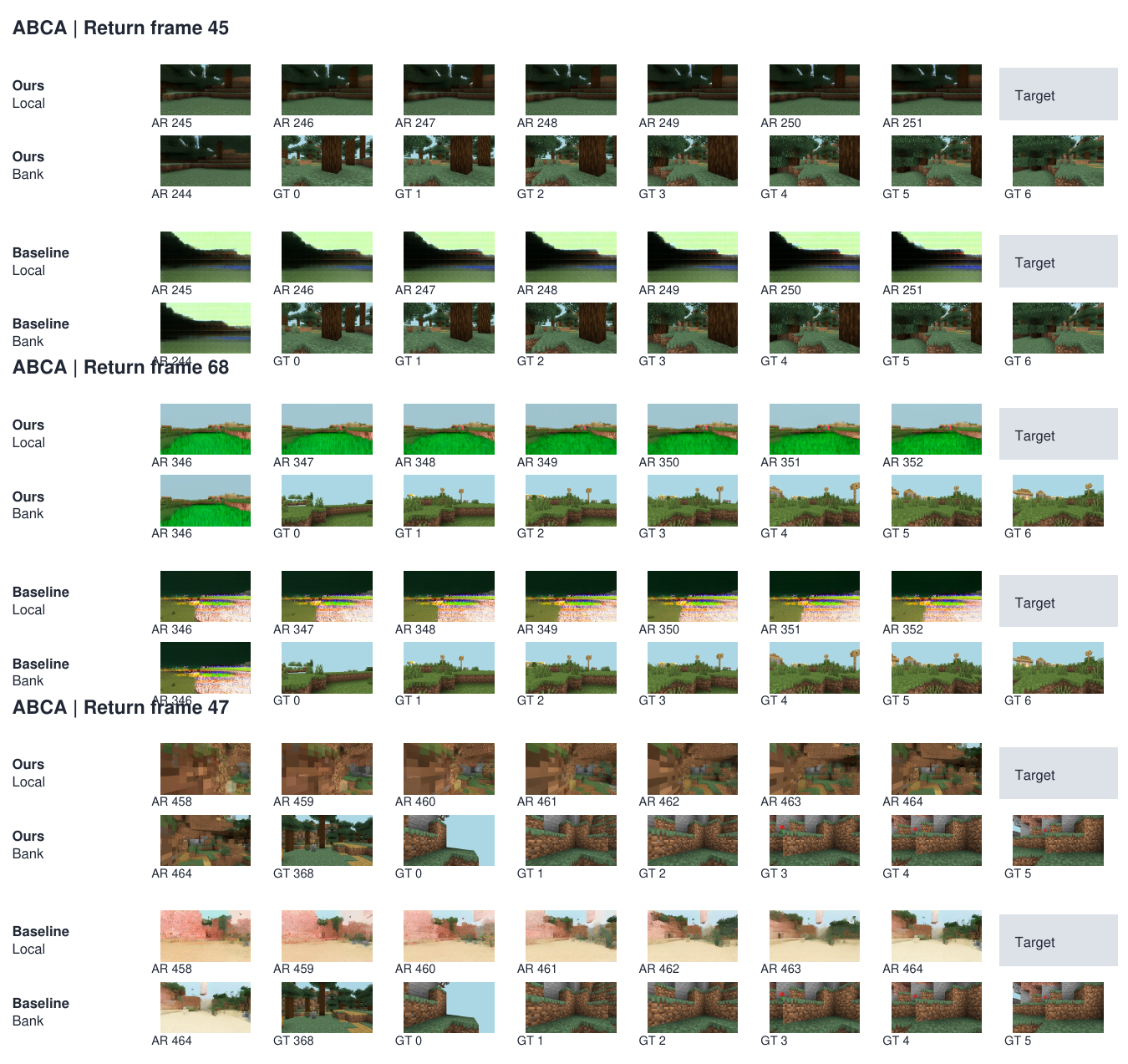}
  \caption{WorldMem ABCA. Actual DiT context and retrieved references.}
  \label{fig:exp-worldmem-context-abca}
\end{figure*}

\paragraph{WorldMem reference frames and DiT context.}
Figures~\ref{fig:exp-worldmem-extra-turn}--\ref{fig:exp-worldmem-extra-abca} show two additional rollouts per task. Figures~\ref{fig:exp-worldmem-context-turn}--\ref{fig:exp-worldmem-context-abca} show the exact local window and the eight retrieved references at the midpoint query of all three selected rollouts per task. Frame indices are zero-based at the model's 10 Hz sampling rate. GT indicates a real exploration frame and AR indicates a previously generated return frame from the corresponding model. The target slot is shown without its ground-truth image.


\begin{figure*}[t]
  \centering
  \includegraphics[width=.9\textwidth]{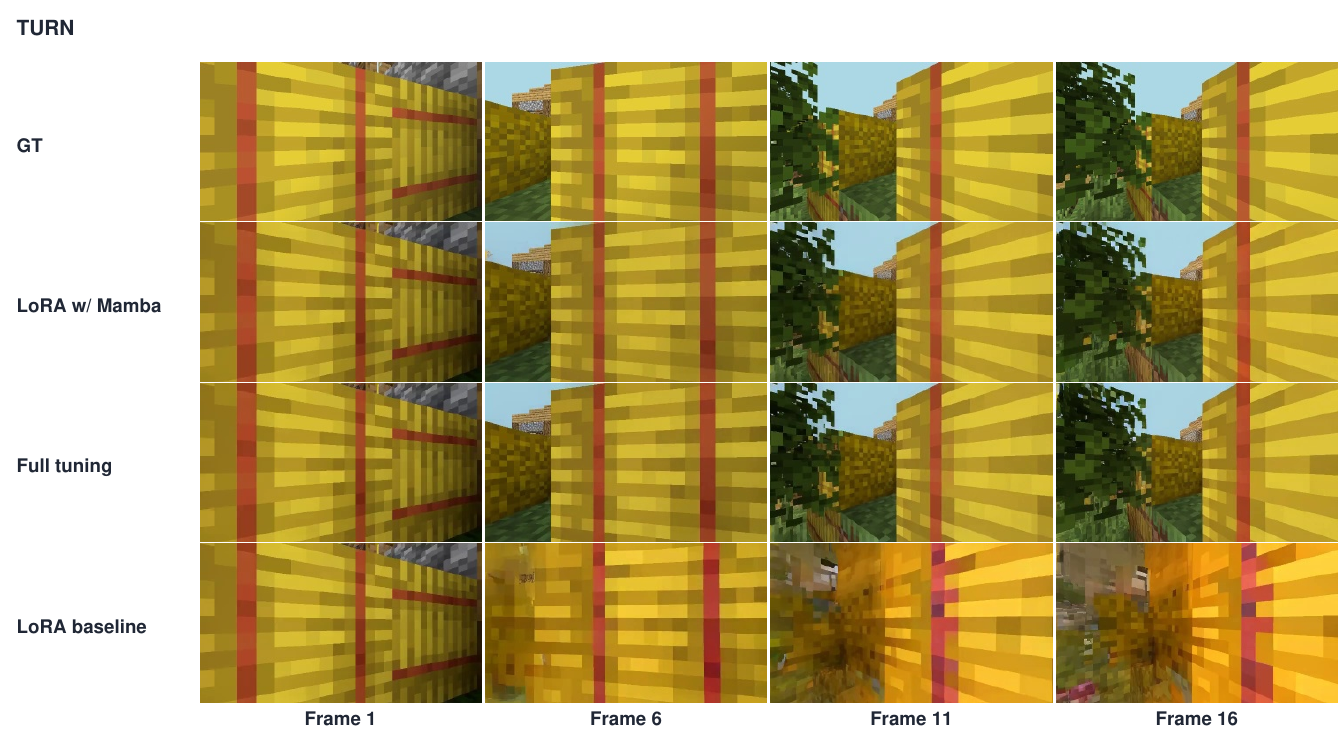}
  \caption{Full-parameter and LoRA adaptation on the same TURN trajectory.}
  \label{fig:exp-fullft-example}
\end{figure*}

\paragraph{Full-parameter OASIS examples.}
Figure~\ref{fig:exp-fullft-example} uses the OASIS example in Fig.~\ref{fig:exp-oasis-samples}. Full fine-tuning with Mamba improves over the LoRA baseline on this rollout. On this example, the standard joint LoRA model also retains an advantage over the full-tuning memory model. Figure~\ref{fig:exp-fullft-curves} shows the per-frame results across the evaluation set.

\subsection{Stage~1 recall objective on OASIS}
\label{sec:exp-krecall}
\begin{figure}[!htbp]
  \centering
  \textbf{(a) w/o Mamba-DF}\par\smallskip
  \includegraphics[width=.72\linewidth]{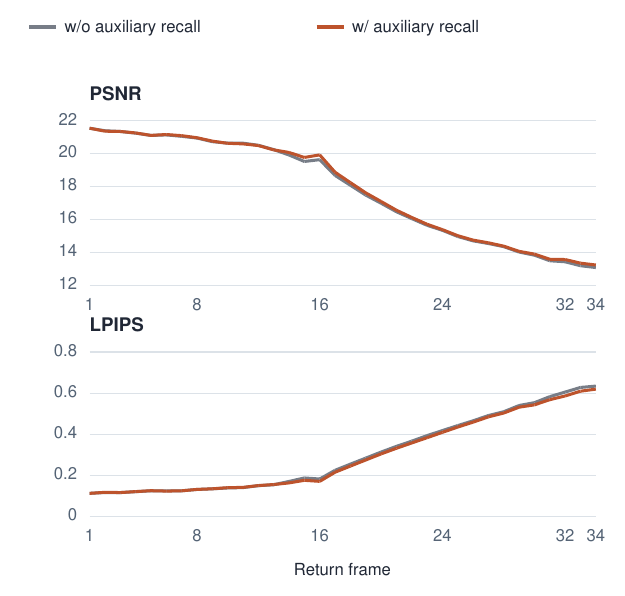}\par\smallskip
  \textbf{(b) w/ Mamba-DF}\par\smallskip
  \includegraphics[width=\linewidth]{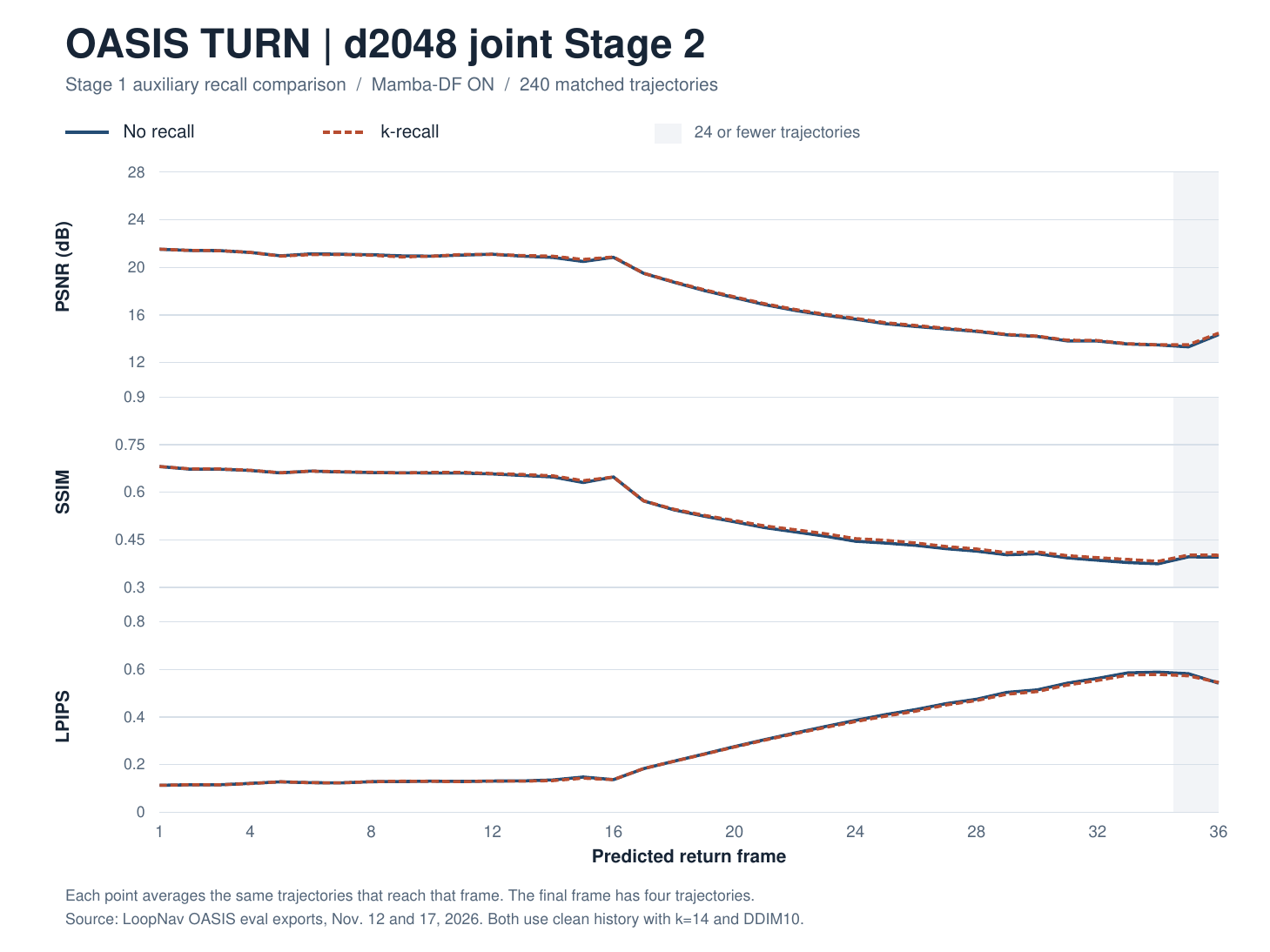}
  \caption{Effect of recall supervision on OASIS TURN rollouts, with and without Mamba-DF.}
  \label{fig:exp-krecall-curves}
\end{figure}

We compare next-latent pretraining with a variant that adds an auxiliary past-latent prediction objective. Each training window includes up to eight recall queries. The loss is $\mathcal{L}_{\mathrm{next}}+0.25\mathcal{L}_{\mathrm{recall}}$, with both terms using Smooth L1 loss on clean latent targets. All $d=2048$ variants load the pretrained Mamba backbone and jointly train Stage~2. Table~\ref{tab:exp-krecall-full} and Fig.~\ref{fig:exp-krecall-curves} compare the two Stage~1 objectives, with and without Mamba-DF, on the same 240 TURN trajectories (6,111 return frames). The Mamba-DF runs both use DDIM10 and the $k=14$ condition on clean local history. The two Mamba-DF variants also use different history adapters, so their small quality differences reflect both changes. Across these comparisons, recall supervision brings only a small additional generation gain. Together with the historical readouts in Sec.~\ref{sec:probe-history}, this suggests that improving access to past latents and improving their use by the generator are distinct design objectives.

\begin{table}[!htbp]
  \centering
  \caption{Recall-supervision ablation on OASIS TURN.}
  \label{tab:exp-krecall-full}
  \small
  \begin{tabular}{@{}llrrr@{}}
    \toprule
    Mamba-DF & Stage~1 recall & PSNR $\uparrow$ & SSIM $\uparrow$ & LPIPS $\downarrow$ \\
    \midrule
    Off & w/o recall & 19.251 & 0.5911 & 0.2178 \\
    Off & w/ recall  & 19.313 & 0.5932 & 0.2139 \\
    On & w/o recall & 19.607 & 0.6009 & 0.1977 \\
    On & w/ recall  & 19.633 & 0.6035 & 0.1962 \\
    \bottomrule
  \end{tabular}
\end{table}

\FloatBarrier
\section{Additional OASIS ablations}
\label{sec:exp-other-ablations}

\subsection*{Spatial position and Stage~1 pretraining}
We test spatial RoPE in the standard per-frame memory reader. It rotates queries and keys using the centers of DiT patches and Mamba encoder receptive fields in shared VAE coordinates. It gives scores close to those of the standard reader. The frozen-memory control loads the same Stage~1 checkpoint and updates the reader and LoRA weights. The skip-pretraining control initializes Mamba randomly. Both controls reduce quality compared with joint fine-tuning (Table~\ref{tab:exp-oasis-ablations}). Prediction pretraining and adaptation to the generator therefore both contribute to useful conditioning, whereas the additional positional encoding offers little benefit in this comparison.

\begin{table}[!htbp]
  \centering
  \caption{Stage~1 and spatial-position ablations on OASIS TURN.}
  \label{tab:exp-oasis-ablations}
  \small
  \setlength{\tabcolsep}{2pt}
  \begin{tabular}{@{}p{.34\columnwidth}rrrr@{}}
    \toprule
    Variant & \shortstack{PSNR\\$\uparrow$} & \shortstack{SSIM\\$\uparrow$} & \shortstack{LPIPS\\$\downarrow$} & \shortstack{DreamSim\\$\downarrow$} \\
    \midrule
    $d=2048$ & 19.251 & 0.5911 & 0.2178 & 0.0926 \\
            + spatial RoPE & 19.154 & 0.5894 & 0.2223 & 0.0941 \\
    Frozen Stage~1 Mamba & 17.790 & 0.5376 & 0.3090 & 0.1374 \\
    Skip Stage~1 & 18.451 & 0.5677 & 0.2578 & 0.1090 \\
    \bottomrule
  \end{tabular}
\end{table}

\subsection*{Fixed and dynamic memory}
For a return segment starting at $r$, the fixed branch reads $M_r$, computed from clean outbound frames through $r-1$, throughout the return. The dynamic branch instead reads $M_t$ at each target $t$. In the dual-branch implementation, separate cross-attention adapters read the two token sets and add their residuals to the same block features. In the detached control, only the dynamic branch updates the shared memory producer. In the other clean dual-branch control, gradients flow through both readers to the same producer. The fixed-only variant freezes that producer. In Table~\ref{tab:exp-oasis-fixed}, both clean dual-branch configurations stay close to the dynamic-only model, while using only the fixed state reduces quality. The evolving state is therefore more useful to this reader than the outbound snapshot, while retaining both offers little additional gain. The Mamba-DF variant with a clean descriptor performs much worse; this condition also changes the descriptor protocol and should be read alongside the sensitivity comparison in Sec.~\ref{sec:memory-interface-controls}. Appendix~\ref{sec:exp-oasis-history-length} compares two-frame and full-history dynamic memory.

\begin{table}[!htbp]
  \centering
  \caption{Fixed outbound memory on OASIS TURN.}
  \label{tab:exp-oasis-fixed}
  \small
  \setlength{\tabcolsep}{2pt}
  \begin{tabular}{@{}p{.34\columnwidth}rrrr@{}}
    \toprule
    Variant & \shortstack{PSNR\\$\uparrow$} & \shortstack{SSIM\\$\uparrow$} & \shortstack{LPIPS\\$\downarrow$} & \shortstack{DreamSim\\$\downarrow$} \\
    \midrule
    Dynamic memory only & 19.251 & 0.5911 & 0.2178 & 0.0926 \\
    Clean dynamic + fixed, detached & 19.293 & 0.5926 & 0.2174 & 0.0935 \\
    Clean dynamic + fixed, w/ gradient & 19.278 & 0.5918 & 0.2160 & 0.0910 \\
    Fixed only & 17.174 & 0.5232 & 0.3449 & 0.1614 \\
    Mamba-DF + fixed, clean descriptor & 12.670 & 0.3795 & 0.6341 & 0.2713 \\
    \bottomrule
  \end{tabular}
\end{table}

\subsection*{Temporal influence of memory}
The temporal reader lets each DiT patch attend to causal memory states at its mapped spatial position within the local window. It uses the backbone's temporal RoPE in all 16 DiT blocks. The pre-temporal variant places the same gated per-frame memory readout and residual between the spatial MLP and temporal self-attention. This placement lets memory affect how the same block compares historical frames. Table~\ref{tab:exp-oasis-temporal} shows that the temporal reader underperforms the standard Mamba-DF model, whereas the pre-temporal variant gives a small improvement across the reported metrics. Disabling the trained temporal reader at test time further reduces quality, showing that the generator uses this pathway even though it performs worse than the standard interface. The comparison favors changing where memory enters temporal processing over adding access to more memory states in this setting.

\begin{table}[!htbp]
  \centering
  \caption{Temporal memory integration with Mamba-DF on OASIS TURN.}
  \label{tab:exp-oasis-temporal}
  \small
  \setlength{\tabcolsep}{2pt}
  \begin{tabular}{@{}p{.34\columnwidth}rrrr@{}}
    \toprule
    Variant & \shortstack{PSNR\\$\uparrow$} & \shortstack{SSIM\\$\uparrow$} & \shortstack{LPIPS\\$\downarrow$} & \shortstack{DreamSim\\$\downarrow$} \\
    \midrule
    Ours w/ Mamba-DF & 19.607 & 0.6009 & 0.1977 & 0.0824 \\
    + spatial RoPE + temporal reader & 18.827 & 0.5770 & 0.2348 & 0.0943 \\
    \quad temporal reader disabled at test & 13.231 & 0.3802 & 0.6175 & 0.2667 \\
    Memory reader before temporal attention & \textbf{19.641} & \textbf{0.6036} & \textbf{0.1957} & 0.0811 \\
    \bottomrule
  \end{tabular}
\end{table}

\subsection{Outbound prefix mismatch}
\label{sec:exp-prefix-examples}
We use five TURN trajectories with 30--32 observed outbound frames. For each trajectory, we replace the outbound observations supplied to Mamba with an equally long prefix from another village and keep the DiT prompt and target actions fixed. The matched control uses the original outbound observations.

\begin{figure*}[t]
  \centering
  \includegraphics[width=.93\textwidth]{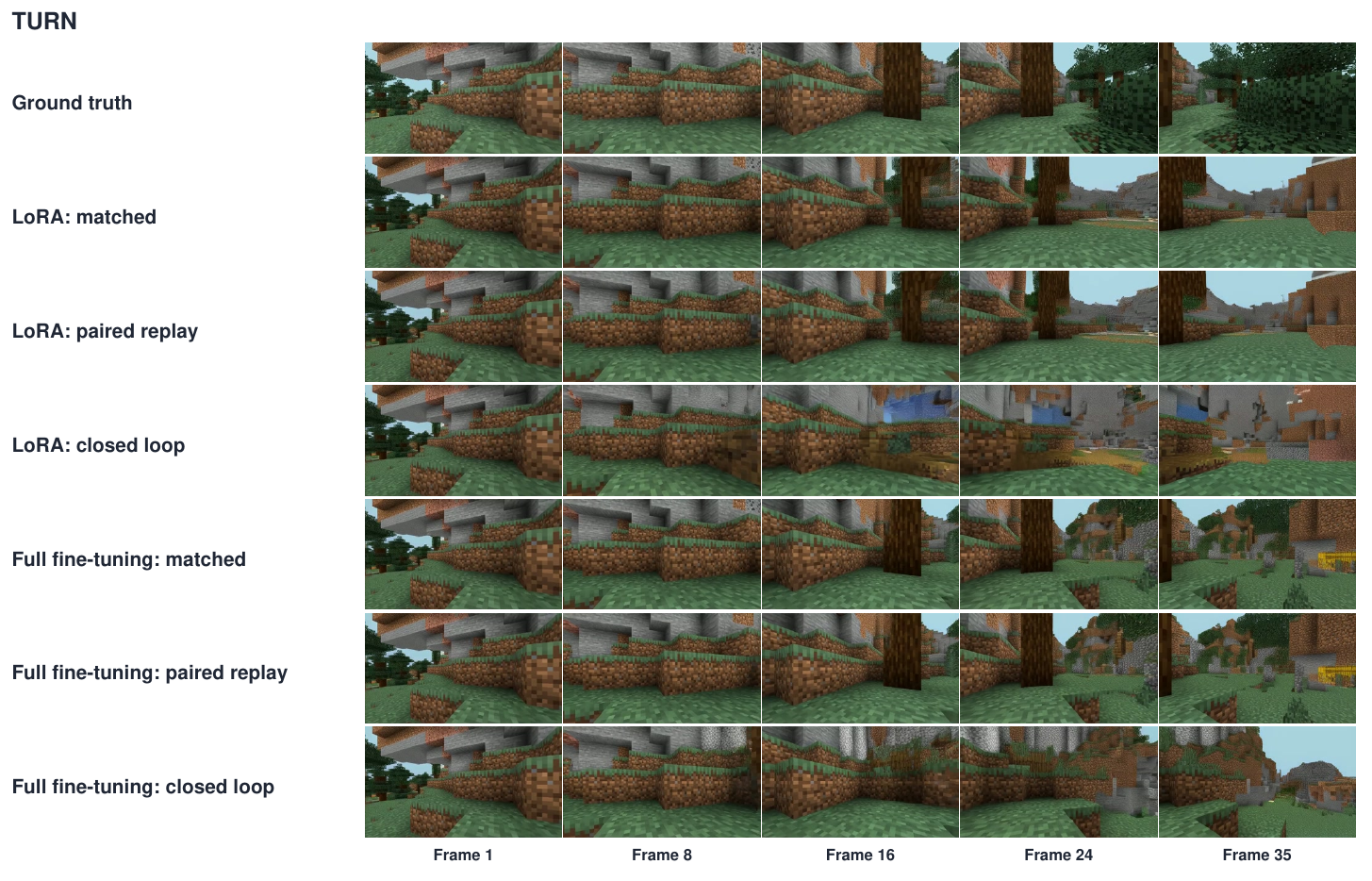}
  \caption{Outbound history mismatch on the TURN case with the median LoRA closed-loop PSNR drop. The two models share the same target trajectory. The matched rows use the correct history, while paired replay changes the memory history and reuses prior frames from the matched rollout. Closed loop also feeds back the changed outputs.}
  \label{fig:exp-prefix-swap}
\end{figure*}

Figure~\ref{fig:exp-prefix-swap} illustrates how changing only the memory history affects the same target trajectory. Paired replay holds the generator's previous frames fixed, isolating the effect of the mismatched memory; closed-loop generation also propagates the changed predictions into later inputs. Comparing these conditions distinguishes immediate conditioning errors from their subsequent accumulation.

\clearpage
\raggedbottom
\section{Additional Memory Maze results}
\label{sec:exp-mm-extra}

Table~\ref{tab:exp-memmaze-chunks} shows how the Memory Maze benefit evolves during rollout. Memory improves the average reconstruction quality, with a clear advantage in the middle of the sequence. Toward the end, its LPIPS advantage persists while the PSNR gap narrows, indicating that the benefit depends on both rollout length and the aspect of visual quality being measured.

We include both baseline checkpoints for comparison. The later checkpoint has higher mean PSNR, while the earlier one has lower mean LPIPS; each column pair evaluates one checkpoint on both metrics. Each chunk contains 12 generated frames, and all models are evaluated on the same 50 clips.

\begin{table}[H]
  \centering
  \caption{Memory Maze per-chunk results. Ours uses Mamba without Mamba-DF.}
  \label{tab:exp-memmaze-chunks}
  \small
  \setlength{\tabcolsep}{2.7pt}
  \begin{tabular}{@{}lrrrrrr@{}}
    \toprule
    & \multicolumn{2}{c}{\shortstack{U-Net baseline\\(10k)}} & \multicolumn{2}{c}{\shortstack{U-Net baseline\\(20k)}} & \multicolumn{2}{c}{Ours 10k} \\
    Chunk & PSNR $\uparrow$ & LPIPS $\downarrow$ & PSNR $\uparrow$ & LPIPS $\downarrow$ & PSNR $\uparrow$ & LPIPS $\downarrow$ \\
    \midrule
    C1 & 24.30 & 0.2716 & 25.35 & 0.2531 & 25.11 & 0.2560 \\
    C2 & 20.07 & 0.3699 & 21.52 & 0.3474 & 21.92 & 0.3203 \\
    C3 & 19.50 & 0.3928 & 20.41 & 0.4004 & 20.83 & 0.3568 \\
    C4 & 18.14 & 0.4320 & 18.48 & 0.4512 & 19.41 & 0.3965 \\
    C5 & 16.92 & 0.4735 & 17.29 & 0.4808 & 18.47 & 0.4243 \\
    C6 & 16.85 & 0.4920 & 16.79 & 0.5108 & 18.20 & 0.4379 \\
    C7 & 16.42 & 0.4989 & 16.52 & 0.5193 & 17.85 & 0.4231 \\
    C8 & 16.05 & 0.5096 & 16.39 & 0.5207 & 17.60 & 0.4480 \\
    C9 & 15.92 & 0.5299 & 15.66 & 0.5621 & 17.09 & 0.4788 \\
    C10 & 15.31 & 0.5579 & 15.35 & 0.5833 & 16.01 & 0.5125 \\
    C11 & 15.30 & 0.5682 & 15.54 & 0.5697 & 16.30 & 0.5162 \\
    C12 & 15.46 & 0.5746 & 15.24 & 0.5690 & 16.27 & 0.5183 \\
    C13 & 14.91 & 0.5822 & 14.56 & 0.5890 & 15.61 & 0.5345 \\
    C14 & 15.09 & 0.5981 & 14.56 & 0.5959 & 15.16 & 0.5442 \\
    C15 & 15.25 & 0.5852 & 14.24 & 0.6154 & 15.03 & 0.5433 \\
    \midrule
    Mean & 17.033 & 0.4958 & 17.192 & 0.5045 & 18.057 & 0.4474 \\
    \bottomrule
  \end{tabular}
\end{table}

\begin{figure}[H]
  \centering
  \includegraphics[width=\columnwidth]{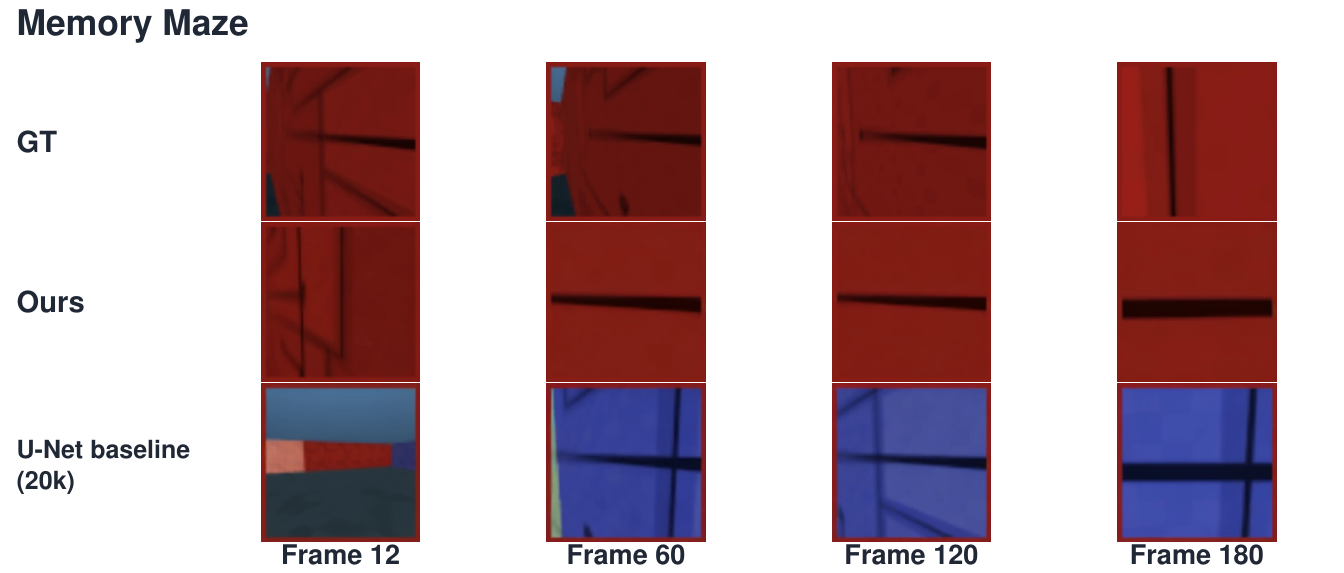}
  \caption{Memory Maze rollout with our model at 10k Stage~2 updates and the U-Net baseline (20k). Our model uses Mamba without Mamba-DF.}
  \label{fig:exp-memmaze-sample}
\end{figure}

\newpage
\subsection{Memory width on Memory Maze}
\label{sec:exp-mm-width}

\begin{figure}[H]
  \centering
  \includegraphics[width=\columnwidth]{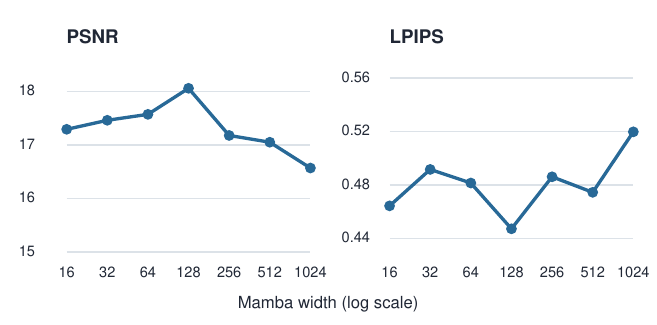}
  \caption{Mean Memory Maze rollout quality versus Mamba width (log scale) after 10k Stage~2 updates. Scores average all 15 generated chunks.}
  \label{fig:exp-mm-width}
\end{figure}

\begin{figure}[H]
  \centering
  \makebox[\columnwidth][l]{\includegraphics[width=.7714\columnwidth,trim=0 0 350bp 0,clip]{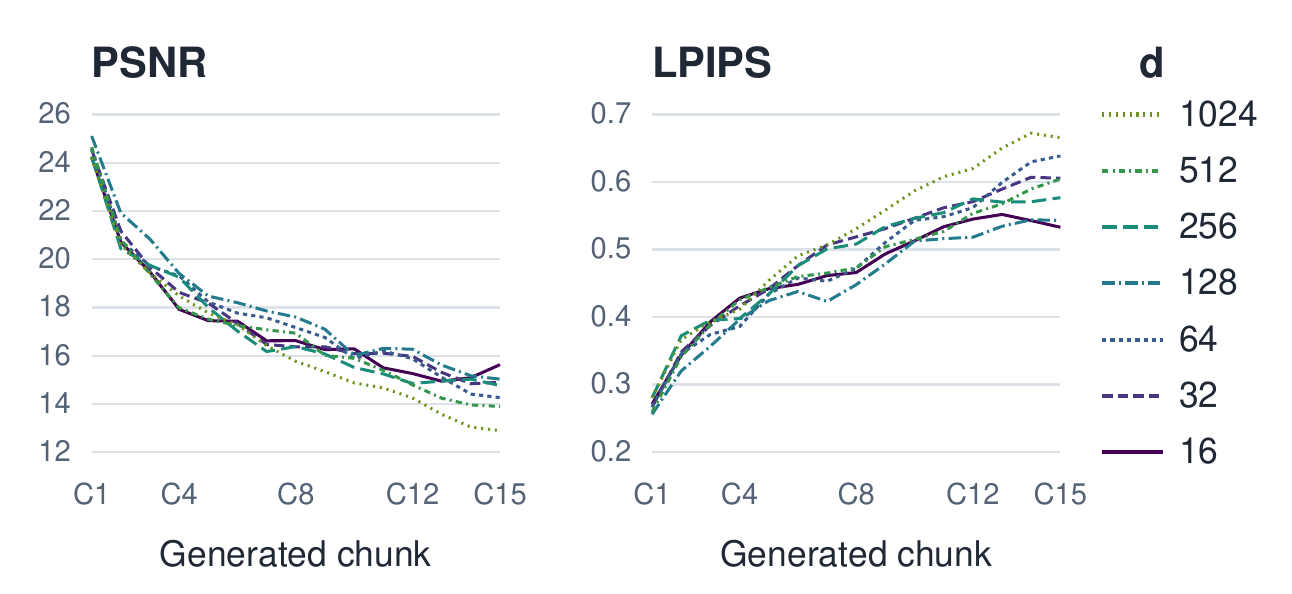}}\par\smallskip
  \makebox[\columnwidth][l]{\includegraphics[width=\columnwidth,trim=270bp 0 0 0,clip]{figures/exp_memmaze_width_10k_by_chunk.pdf}}
  \caption{Per-chunk Memory Maze PSNR and LPIPS across seven Mamba widths after 10k Stage~2 updates. Each chunk contains 12 generated frames.}
  \label{fig:exp-mm-width-chunks-10k}
\end{figure}

We evaluate seven Mamba widths from 16 to 1024 after 10k Stage~2 updates, using the same rollout settings on 50 clips. Figure~\ref{fig:exp-mm-width} shows mean PSNR and LPIPS across all 15 generated chunks. Width 128 yields the highest mean PSNR and lowest mean LPIPS among the evaluated widths. Figure~\ref{fig:exp-mm-width-chunks-10k} shows how the scores change across the rollout. This non-monotonic trend is consistent with the explanatory model in Appendix~\ref{sec:proof}: additional capacity can bring diminishing or negative returns, with the best width depending on the generator and task.

\clearpage
\flushbottom
\clearpage
\section{Probing Experiments and Details}
\label{sec:memory-probing}
\subsection{Window boundaries and first-frame advantage}
\label{sec:probe-window}
Several OASIS TURN models briefly gain PSNR from return frame 15 to 16 despite an overall decline (Figs.~\ref{fig:exp-oasis-curves} and~\ref{fig:exp-fullft-curves}). To see whether temporal attention changes at the same point, we measure how it is distributed across the context window for each return target. We compare our model and the DiT LoRA baseline on the same ten TURN trajectories, using recorded context frames and the same noisy targets.

\begin{figure}[H]\centering
\resizebox{\linewidth}{!}{
\begin{tikzpicture}[x=.214cm,y=1cm,font=\small,
  match/.style={draw=red!75!black,fill=red!75!black},
  first/.style={draw=blue!65!black,line width=.85pt},
  target/.style={draw=black!75,fill=black!75}]
\draw[gray!50,densely dashed] (18.5,.34) -- (18.5,4.08);
\begin{scope}[yshift=.64cm]
\node[font=\bfseries\small] at (8,3.19) {Outbound};
\node[font=\bfseries\small] at (28.5,3.19) {Return};
\node[font=\scriptsize,above=1pt] at (18.5,3.44) {Turn reverses};
\node[anchor=east,align=right,font=\scriptsize] at (-1,2.35) {Camera\\yaw};
\draw[gray!65,-{Stealth[length=2mm]}] (-.65,2.05) -- (-.65,2.78);
\draw[gray!65,-{Stealth[length=2mm]}] (-.65,2.05) -- (35.2,2.05);
\node[anchor=west,font=\scriptsize] at (35.25,2.05) {Time};
\draw[black!70,thick] (0,2.188) -- (18.5,2.96) -- (34,2.313);
\draw[gray!55,densely dashed] (-.5,2.438) -- (31.5,2.438);
\draw[red!75!black,densely dashed] (6,2.438) -- (31,2.438)
  node[pos=.5,above=1pt,fill=white,inner sep=1pt,font=\scriptsize] {Same view};
\fill[red!75!black] (6,2.438) circle (1.4pt);
\fill[black!75] (31,2.438) circle (1.4pt);
\end{scope}

\foreach \r/\leftidx/\matchidx/\rightidx/\ord/\y in
  {13/0/6/31/7th/2.22,14/1/5/32/5th/1.66,15/2/4/33/3rd/1.10,16/3/3/34/1st/.54} {
  \node[anchor=east] at (-1,\y) {Return \r};
  \foreach \i in {\leftidx,...,\rightidx} {
    \draw[white,fill=gray!22,line width=.35pt]
      (\i-.5,\y-.115) rectangle (\i+.5,\y+.115);
  }
  \path[match] (\matchidx-.5,\y-.115) rectangle (\matchidx+.5,\y+.115);
  \path[target] (\rightidx-.5,\y-.115) rectangle (\rightidx+.5,\y+.115);
  \draw[first] (\leftidx-.5,\y-.115) rectangle (\leftidx+.5,\y+.115);
  \node[above=0pt,text=red!75!black,font=\bfseries\scriptsize] at (\matchidx,\y+.13) {\ord};
}
\begin{scope}[font=\scriptsize]
  \foreach \i in {0,1,2} {
    \draw[white,fill=gray!22,line width=.35pt] (\i-.5,-.075) rectangle (\i+.5,.105);
  }
  \node[anchor=west] at (2.7,.015) {Context window};
  \path[match] (17.5,-.075) rectangle (18.5,.105);
  \node[anchor=west] at (18.7,.015) {Matched outbound frame};
  \draw[first] (-.5,-.375) rectangle (.5,-.195);
  \node[anchor=west] at (.7,-.285) {1st window frame};
  \path[target] (17.5,-.375) rectangle (18.5,-.195);
  \node[anchor=west] at (18.7,-.285) {Target frame};
\end{scope}
\end{tikzpicture}}
\caption{TURN with a 32-frame window including the target. Return frames 13--16 match the 7th, 5th, 3rd, and 1st slots, respectively.}
\label{fig:turn-window-schematic}
\end{figure}
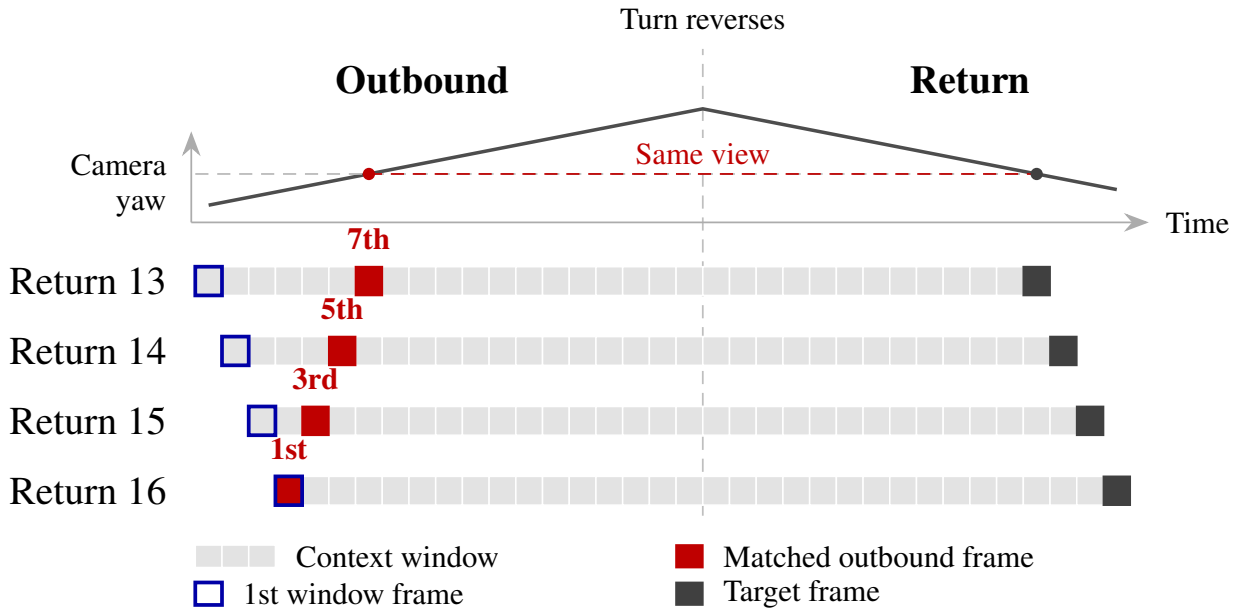

\paragraph{The matching view moves toward the start of the window.}
The DiT uses a 32-frame sliding window including the target. For each return target, we match the outbound frame closest in yaw. As the camera turns back, the matched outbound frame moves one step earlier while the window start moves one step later. The match therefore moves from the 7th slot at return frame 13 through the 5th and 3rd slots to the 1st slot at frame 16 (Fig.~\ref{fig:turn-window-schematic}).

\begin{figure}[H]\centering\probeimage{1}{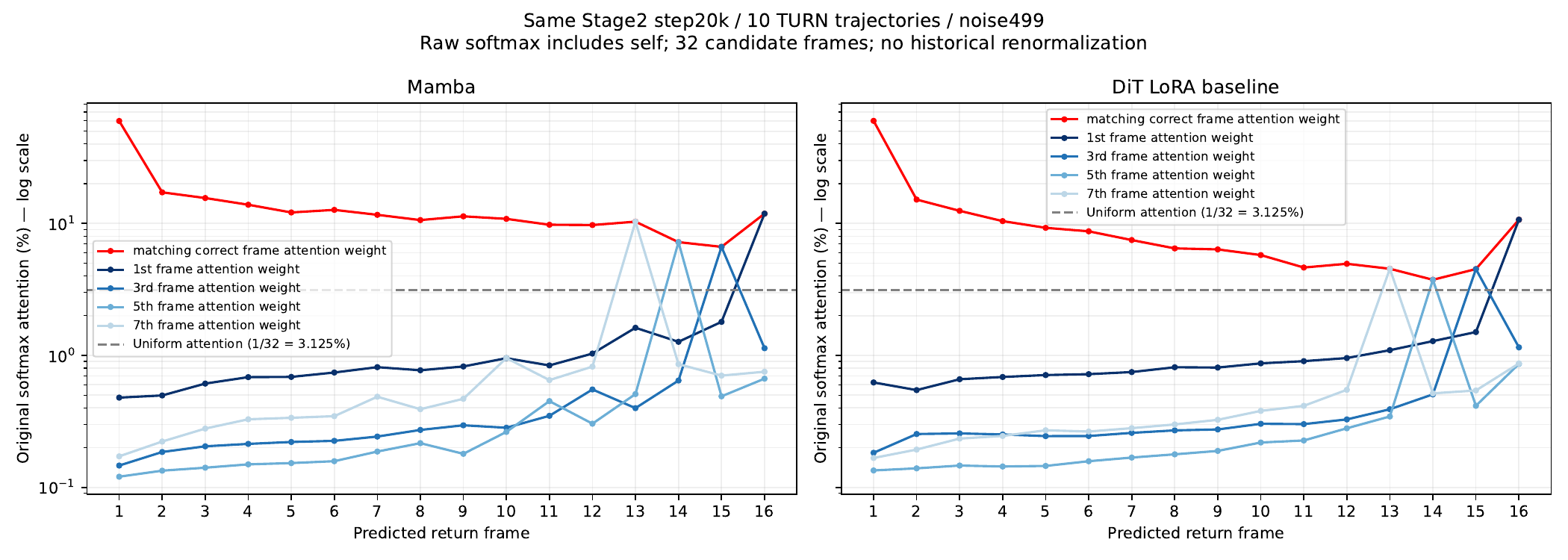}
\caption{Temporal attention to the matching view (red) and the 1st, 3rd, 5th, and 7th window frames (blue). Gray: uniform attention.}\label{probe-sink}
\end{figure}

\paragraph{Matched-view attention rebounds at return frame 16.}
Figure~\ref{probe-sink} shows the attention to the matched outbound frame (red) and to fixed window slots (blue). Matched-view attention generally declines through frame 15. At frame 16, when the match reaches the first slot, it receives more weight than the matches at frames 13--15 in both models. This resembles an attention sink, but before frame 16 the first slot stays below the uniform weight ($1/32$), even when it outweighs other plotted slots. This is a first-slot attention advantage that could potentially explain the PSNR lift from frame 15 to frame 16.

\subsection{Probe overview, architectures and training}
\label{sec:probe-overview}
This appendix extends PQ2 and PQ3 from Sec.~\ref{sec:understanding}:
\begin{itemize}
\setlength{\itemsep}{0pt}
\item \textbf{Temporal attention (PQ2):} Query and key contributions to matched-view attention. (Sec.~\ref{sec:probe-qk-decomposition})
\item \textbf{Historical readouts (PQ3):} Decoding earlier views and motion. (Sec.~\ref{sec:probe-history})
\item \textbf{Layer and projection probes (PQ3):} Current-frame reconstruction and sensitivity to layer updates. (Sec.~\ref{sec:probe-layers})
\end{itemize}

\paragraph{LoopNav readout training.}
We freeze Stage~1 Mamba and train separate heads on disjoint trajectory splits. For historical images on TURN, a shared decoder takes the $D=2048$ state and a lag embedding, then predicts the earlier frame's VAE latent. Each head trains for 6,400 updates at lags 0--64, on splits of 768/192/960 trajectories. The illustrated comparison uses a matched subset of the test split. For relative pose on ABA and ABCA, an MLP takes the $D=1024$ state and lag, and predicts horizontal displacement and the sine and cosine of relative yaw. Per task, we use 7,680/48/96 train/validation/test trajectories and train for 25,600 updates with batch size 128. The MIXED pose-conditioned image decoder takes the $D=2048$ state and relative translation and yaw. It is trained to predict the queried VAE latent for 24,000 updates with batch size 32 on splits of 23,040/2,880/2,880 trajectories, and selected by validation loss. The per-layer TURN heads fit current-frame latent MSE with AdamW for 5,000 updates (batch size 32), using 7,680/48/96 trajectories and selecting by validation MSE.

\paragraph{Memory Maze readout training.}
For the history probes, we compare frozen Mamba states computed from either the full observation--action history or the last four frames. A linear visual readout predicts pooled VAE latents at lags 8, 16, and 32, scored by latent MSE. At widths 512 and 2,048, linear motion readouts classify turn direction and near-versus-far displacement over the interval from $t-20$ to $t-5$, scored by balanced accuracy. Separately, the current-frame ridge probes use frozen Stage~2 layer states or features before and after projection. We select the ridge penalty by validation latent MSE and evaluate on 30 held-out trajectories.

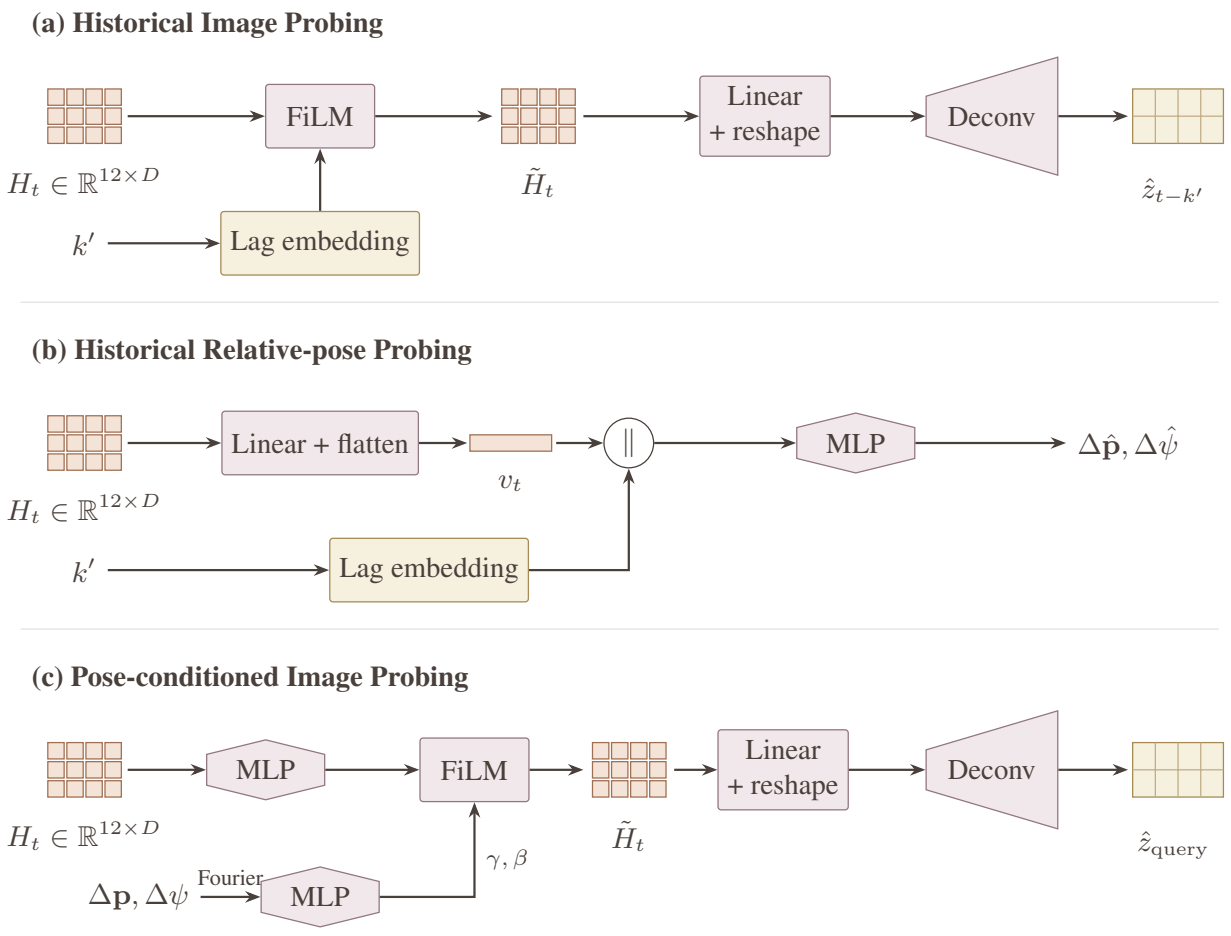
\begin{figure}[H]\centering
\resizebox{\linewidth}{!}{
\newcommand{\probetokens}[3]{%
 \begin{scope}[shift={(#2,#3)}]
 \foreach \i in {0,1,2,3}{\foreach \j in {0,1,2}{\path[draw=probemem,fill=probememfill] (-.40+\i*.21,-.30+\j*.21) rectangle +(.18,.18);}}
 \node[below=4pt,text=probeink,align=center] at (0,-.30) {$#1$};
 \end{scope}}
\newcommand{\probedeconv}[3]{%
 \node[minimum width=1.45cm,minimum height=1.1cm,inner sep=0pt] (#1) at (#2,#3) {};
 \path[draw=probegen,fill=probegenfill] (#2-.725,#3-.22)--(#2+.725,#3-.65)--(#2+.725,#3+.65)--(#2-.725,#3+.22)--cycle;
 \node at (#2,#3) {Deconv};}
\newcommand{\probemlp}[4]{%
 \node[minimum width=1.30cm,minimum height=.66cm,inner sep=0pt] (#1) at (#2,#3) {};
 \path[draw=probegen,fill=probegenfill] (#2-.65,#3-.17)--(#2,#3-.33)--(#2+.65,#3-.17)--(#2+.65,#3+.17)--(#2,#3+.33)--(#2-.65,#3+.17)--cycle;
 \node[align=center] at (#2,#3) {#4};}
\begin{tikzpicture}[font=\small,text=probeink,>={Stealth[length=1.7mm]},
 op/.style={draw=probegen,fill=probegenfill,rounded corners=1pt,align=center,minimum height=.7cm,minimum width=1.2cm,inner sep=3pt},
 emb/.style={op,draw=probewarm,fill=probewarmfill},
 dec/.style={trapezium,trapezium angle=75,shape border rotate=270,draw=probegen,fill=probegenfill,minimum height=1.15cm,minimum width=1cm,align=center,inner sep=2pt},
 arrow/.style={->,draw=probeink,line width=.7pt},
 title/.style={anchor=west,font=\small\bfseries}]
\begin{scope}[yshift=3.6cm]
\node[title] at (-.7,-2.6) {(a) Historical Image Probing};
\probetokens{H_t\in\mathbb{R}^{12\times D}}{0}{-3.6}
\node[op] (b1) at (2.6,-3.6) {FiLM};
\probetokens{\tilde H_t}{5}{-3.6}
\node[op,align=center] (b2) at (7.5,-3.6) {Linear\\+ reshape};
\probedeconv{b3}{10}{-3.6}
\path[draw=probewarm,fill=probewarmfill] (11.55,-3.90) rectangle (12.55,-3.30);
\draw[probewarm!70] (11.8,-3.90)--(11.8,-3.30) (12.05,-3.90)--(12.05,-3.30) (12.3,-3.90)--(12.3,-3.30) (11.55,-3.6)--(12.55,-3.6);
\node[below=5pt] at (12,-3.98) {$\hat z_{t-k'}$};
\draw[arrow] (.48,-3.6)--(b1);\draw[arrow] (b1)--(4.5,-3.6);\draw[arrow] (5.5,-3.6)--(b2);\draw[arrow] (b2)--(b3);\draw[arrow] (b3)--(11.5,-3.6);
\node (lag) at (0,-5) {$k'$};\node[emb] (le) at (2.6,-5) {Lag embedding};
\draw[arrow] (lag)--(le);\draw[arrow] (le)--(b1);
\end{scope}
\begin{scope}[yshift=3.6cm]
\node[title] at (-.7,-6.2) {(b) Historical Relative-pose Probing};
\probetokens{H_t\in\mathbb{R}^{12\times D}}{0}{-7.2}
\node[op] (c1) at (2.6,-7.2) {Linear + flatten};
\node[circle,draw=probeink,fill=white,inner sep=2pt] (c2) at (6,-7.2) {$\Vert$};
\probemlp{c3}{8.5}{-7.2}{MLP}
\draw[arrow] (.48,-7.2)--(c1);\draw[arrow] (c1)--(4.22,-7.2);
\path[draw=probemem,fill=probememfill] (4.25,-7.29) rectangle (5.15,-7.11);
\node[below=4pt] at (4.7,-7.29) {$v_t$};
\draw[arrow] (5.2,-7.2)--(c2);\draw[arrow] (c2)--(c3);
\node (out) at (11.5,-7.2) {$\Delta\hat{\mathbf p},\Delta\hat\psi$};\draw[arrow] (c3)--(out);
\node (lag2) at (0,-8.6) {$k'$};\node[emb] (le2) at (3.8,-8.6) {Lag embedding};
\draw[arrow] (lag2)--(le2);\draw[arrow] (le2.east)-|(c2.south);
\end{scope}
\begin{scope}[yshift=-7.2cm]
\node[title] at (-.7,1) {(c) Pose-conditioned Image Probing};
\probetokens{H_t\in\mathbb{R}^{12\times D}}{0}{0}
\probemlp{a1}{2}{0}{MLP}
\node[op] (a2) at (4.3,0) {FiLM};
\probetokens{\tilde H_t}{6}{0}
\node[op,align=center] (a3) at (7.7,0) {Linear\\+ reshape};
\probedeconv{a4}{10}{0}
\path[draw=probewarm,fill=probewarmfill] (11.55,-.30) rectangle (12.55,.30);
\draw[probewarm!70] (11.8,-.30)--(11.8,.30) (12.05,-.30)--(12.05,.30) (12.3,-.30)--(12.3,.30) (11.55,0)--(12.55,0);
\node[below=5pt] at (12,-.38) {$\hat z_{\mathrm{query}}$};
\draw[arrow] (.48,0)--(a1);\draw[arrow] (a1)--(a2);\draw[arrow] (a2)--(5.5,0);
\draw[arrow] (6.5,0)--(a3);\draw[arrow] (a3)--(a4);\draw[arrow] (a4)--(11.5,0);
\node (pose) at (.6,-1.4) {$\Delta\mathbf p,\Delta\psi$};
\probemlp{pe}{2.6}{-1.4}{MLP}
\draw[arrow] (pose)--node[above,font=\scriptsize]{Fourier}(pe);\draw[arrow] (pe.east)-|node[pos=.7,right,font=\scriptsize] {$\gamma,\beta$} (a2.south);
\end{scope}
\draw[probeink!15] (-.7,-2.05)--(12.5,-2.05);
\draw[probeink!15] (-.7,-5.65)--(12.5,-5.65);
\end{tikzpicture}}
\caption{LoopNav readouts: (a) historical image and (b) relative pose (Sec.~\ref{sec:probe-history}); (c) pose-conditioned image (Sec.~\ref{sec:understanding}).}\label{probe-fig:probe-models}
\end{figure}
\begin{figure}[H]\centering
\resizebox{\linewidth}{!}{\begin{tikzpicture}[>=stealth,font=\small]
\node[draw=probemem,fill=probememfill,minimum width=.85cm,minimum height=.2cm] (f) at (0,0) {};
\node[below] at (0,-.2) {Frozen features};
\node[draw=probegen,fill=probegenfill,rounded corners=1pt] (l) at (4,0) {Task-specific readout};
\node (o) at (8,0) {Latent / motion class};
\draw[->] (f)--(l);\draw[->] (l)--(o);
\end{tikzpicture}}
\caption{Memory Maze readout (Secs.~\ref{sec:probe-history} and~\ref{sec:probe-layers}).}
\label{probe-fig:linear-probe}
\end{figure}
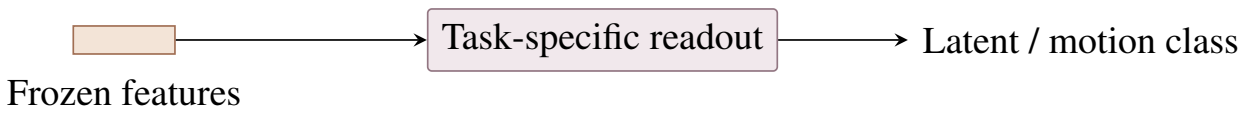
\subsection{Query--key decomposition of temporal attention}
\label{sec:probe-qk-decomposition}
\paragraph{Queries account for most of the increase in matched-view attention.}
Across the tested return frames, enabling memory raises attention to the yaw-matched outbound frame, with query changes accounting for most of the mean increase (Table~\ref{tab:probe-qk-decomposition}). The query contribution is largest in later blocks. At return frame~16, the key contribution is larger.

Both passes use the same $D=2048$ OASIS checkpoint after 20,000 Stage~2 updates on TURN, with the standard memory reader. The memory-off pass zeros its cross-attention gates. We hold the recorded context, actions, and noisy target fixed (diffusion index 499) for return frames 12, 15, and 16 on ten trajectories. Let $w_{ab}$ be the yaw-matched frame's softmax weight using post-RoPE queries from pass $a$ and keys from pass $b$, where $0$ is memory off and $1$ is memory on. The softmax includes the target frame itself. We swap these tensors locally, without rerunning subsequent layers, and average each contribution over both settings of the other tensor:
\begin{align}
\Delta_Q&=\tfrac12[(w_{10}-w_{00})+(w_{11}-w_{01})],\\
\Delta_K&=\tfrac12[(w_{01}-w_{00})+(w_{11}-w_{10})].
\end{align}
The two terms sum to $w_{11}-w_{00}$ and attribute the local attention change; they measure the readout mechanism rather than its downstream image-quality effect. The first block's temporal attention is unchanged (Fig.~\ref{fig:probe-qk-decomposition}): the memory residual is added after its temporal attention, so it can affect subsequent blocks.

\begin{figure}[H]\centering
\resizebox{.98\linewidth}{!}{\begingroup
\definecolor{ink}{HTML}{49403B}\definecolor{qcolor}{HTML}{A6664E}\definecolor{kcolor}{HTML}{687C99}
\begin{tikzpicture}[x=.70cm,y=.105cm,font=\small,>=stealth]
\draw[gray!20] (0,-5)--(15,-5);\node[left] at (0,-5) {-5};
\draw[gray!20] (0,0)--(15,0);\node[left] at (0,0) {0};
\draw[gray!20] (0,10)--(15,10);\node[left] at (0,10) {10};
\draw[gray!20] (0,20)--(15,20);\node[left] at (0,20) {20};
\draw[gray!20] (0,30)--(15,30);\node[left] at (0,30) {30};
\draw[->] (0,-6)--(15.5,-6);
\draw[->] (0,-6)--(0,35);
\node[below] at (0,-6) {0};
\node[below] at (1,-6) {1};
\node[below] at (2,-6) {2};
\node[below] at (3,-6) {3};
\node[below] at (4,-6) {4};
\node[below] at (5,-6) {5};
\node[below] at (6,-6) {6};
\node[below] at (7,-6) {7};
\node[below] at (8,-6) {8};
\node[below] at (9,-6) {9};
\node[below] at (10,-6) {10};
\node[below] at (11,-6) {11};
\node[below] at (12,-6) {12};
\node[below] at (13,-6) {13};
\node[below] at (14,-6) {14};
\node[below] at (15,-6) {15};
\draw[ink,very thick] plot coordinates {(0,0.00000) (1,-0.88888) (2,-0.01227) (3,0.09949) (4,0.17416) (5,-0.18258) (6,-0.17030) (7,-0.08834) (8,-0.05524) (9,0.13021) (10,-0.35681) (11,-0.16766) (12,-3.77106) (13,14.20151) (14,30.82521) (15,14.54405)};
\draw[qcolor,very thick] plot coordinates {(0,0.00000) (1,-0.02778) (2,0.20394) (3,0.15969) (4,0.76322) (5,0.21385) (6,-0.01367) (7,-0.04481) (8,0.01216) (9,0.43359) (10,0.23396) (11,0.08850) (12,-2.46725) (13,8.39590) (14,25.23674) (15,9.97695)};
\draw[kcolor,very thick] plot coordinates {(0,0.00000) (1,-0.86111) (2,-0.21621) (3,-0.06019) (4,-0.58906) (5,-0.39643) (6,-0.15663) (7,-0.04353) (8,-0.06740) (9,-0.30338) (10,-0.59077) (11,-0.25616) (12,-1.30380) (13,5.80561) (14,5.58847) (15,4.56710)};
\node at (7.5,-12) {Temporal layer (zero-based)};
\node[rotate=90] at (-1.25,14) {Matched-frame attention change (pp)};
\draw[ink,very thick] (2,35)--(2.6,35);\node[right] at (2.7,35) {Total};
\draw[qcolor,very thick] (6,35)--(6.6,35);\node[right] at (6.7,35) {Q contribution};
\draw[kcolor,very thick] (11,35)--(11.6,35);\node[right] at (11.7,35) {K contribution};
\end{tikzpicture}
\endgroup}
\caption{Effect of query and key changes on matched-frame attention by temporal layer.}
\label{fig:probe-qk-decomposition}
\end{figure}
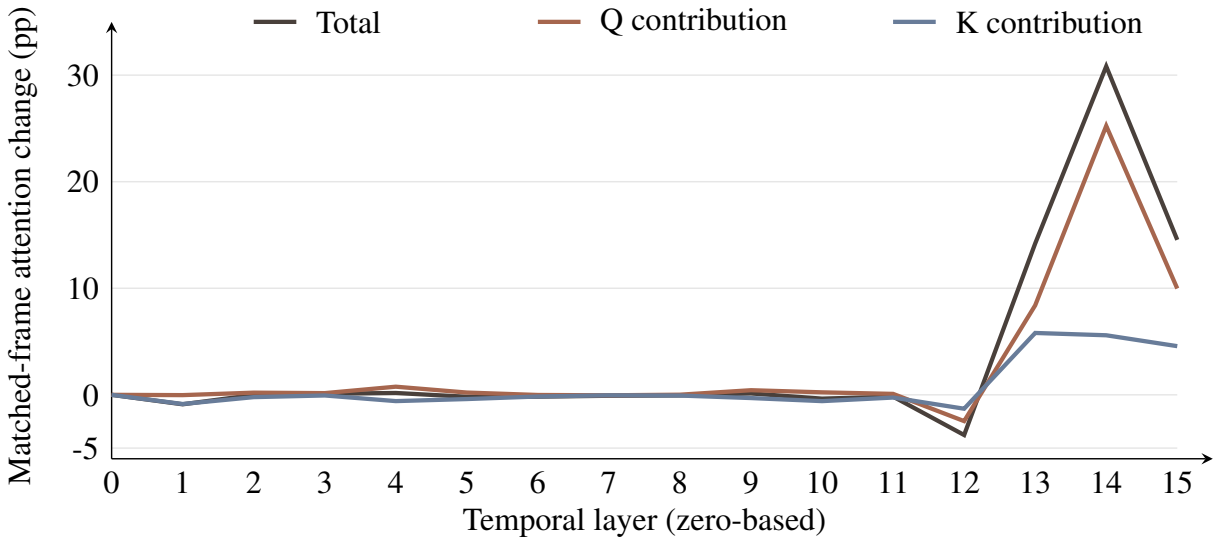
\begin{table}[H]\centering\small
\caption{Matched-frame attention change (percentage points), averaged over trajectories, layers, heads, and spatial queries.}
\label{tab:probe-qk-decomposition}
\begin{tabular}{lrrr}\toprule
Return frame & Total & Q & K\\\midrule
12 & 5.325 & 4.784 & .542\\
15 & 2.318 & 2.455 & -.137\\
16 & 2.535 & .855 & 1.680\\\midrule
Mean & 3.393 & 2.698 & .695\\\bottomrule
\end{tabular}
\end{table}

\subsection{Visual and motion history}
\label{sec:probe-history}
\begin{figure}[H]\centering
\resizebox{\linewidth}{!}{\begin{tabular}{cccc}
$t-16$&$t-8$&$t-4$&$t$: current\\
\probeimage{.21}{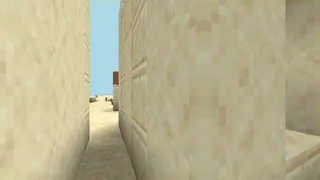}&\probeimage{.21}{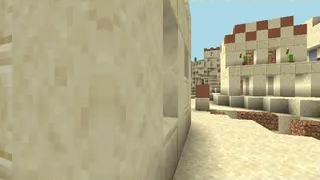}&\probeimage{.21}{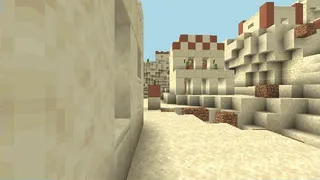}&\probeimage{.21}{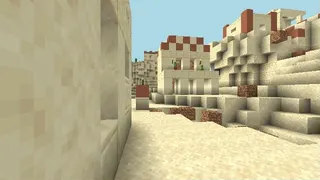}\\
\multicolumn{4}{c}{$\longrightarrow$ observed video trajectory $\longrightarrow$}\\[5pt]
&$k'=1$&$k'=8$&$k'=16$\\
Target&\probeimage{.23}{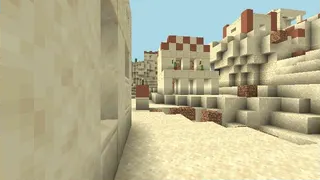}&\probeimage{.23}{lag-case0-k8-gt.png}&\probeimage{.23}{lag-case0-k16-gt.png}\\
With recall&\probeimage{.23}{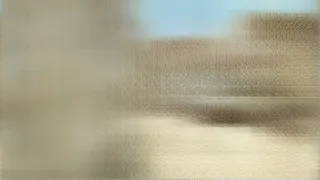}&\probeimage{.23}{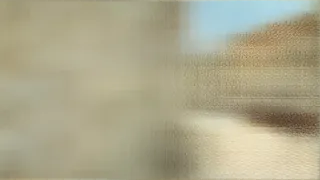}&\probeimage{.23}{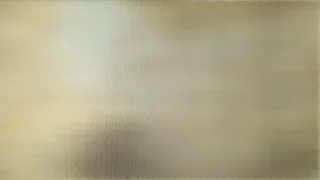}\\
w/o k-recall&\probeimage{.23}{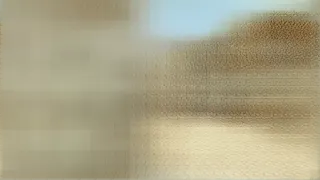}&\probeimage{.23}{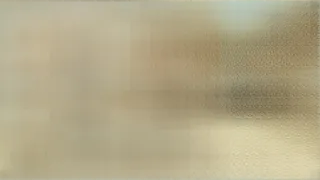}&\probeimage{.23}{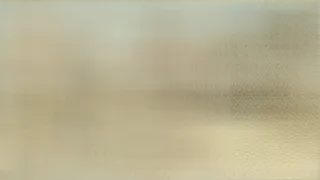}
\end{tabular}}
\caption{TURN views decoded at lags 1, 8, and 16 from one fixed memory state. Decoder: Fig.~\ref{probe-fig:probe-models}(a).}\label{probe-lag}
\end{figure}

\paragraph{A single state retains coarse visual structure from several earlier views.}
Holding the Stage~1 TURN state $H_t$ fixed and changing only $k'$ produces different past views at lags 1, 8, and 16 (Fig.~\ref{probe-lag}). Both versions recover coarse structure in these examples, with or without the auxiliary past-latent prediction objective (k-recall).

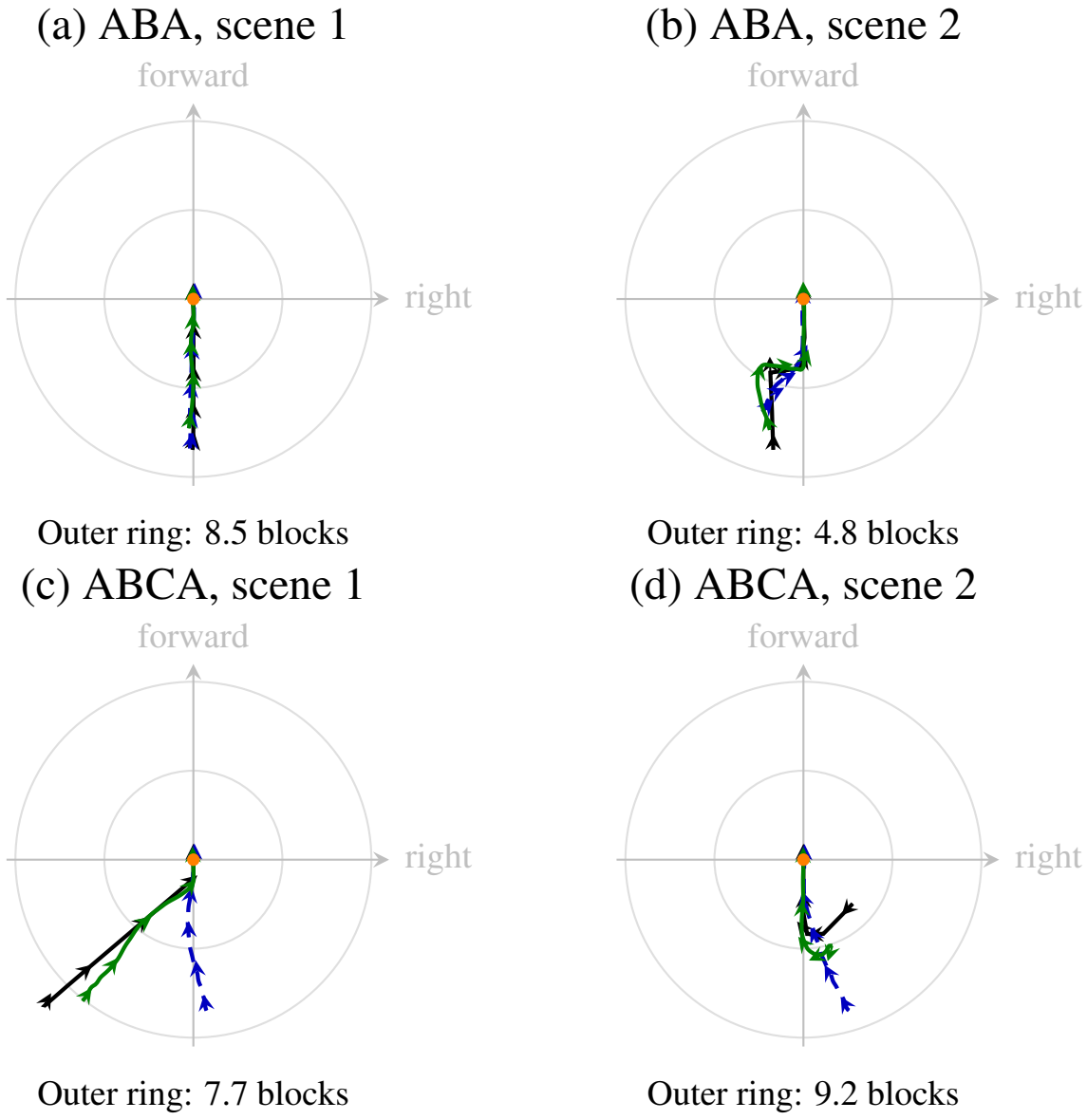
\begin{figure}[H]\centering
\begin{minipage}[t]{.49\linewidth}\centering
\small (a) ABA, scene 1\par
\begin{tikzpicture}[scale=.62,font=\scriptsize,>=stealth]
\path[use as bounding box] (-3.15,-2.80) rectangle (3.15,2.78);
\draw[gray!25] (0,0) circle (1cm);
\draw[gray!25] (0,0) circle (2cm);
\draw[->,gray!50] (-2.1,0)--(2.2,0) node[right]{right};\draw[->,gray!50] (0,-2.1)--(0,2.2) node[above]{forward};
\draw[black,thick] plot coordinates {(-0.0110,-1.6949) (-0.0031,-1.6473) (-0.0031,-1.6473) (-0.0031,-1.6473) (-0.0031,-1.6473) (-0.0025,-1.6243) (-0.0019,-1.5889) (-0.0015,-1.5465) (-0.0010,-1.5003) (-0.0002,-1.4523) (0.0009,-1.4030) (0.0009,-1.4030) (0.0009,-1.4030) (0.0009,-1.4030) (0.0010,-1.3801) (0.0010,-1.3629) (0.0009,-1.3428) (0.0011,-1.3198) (0.0010,-1.2943) (0.0010,-1.2666) (0.0011,-1.2366) (0.0010,-1.2047) (0.0012,-1.1712) (0.0012,-1.1712) (0.0012,-1.1712) (0.0011,-1.1482) (0.0012,-1.1128) (0.0014,-1.0704) (0.0015,-1.0244) (0.0016,-0.9761) (0.0019,-0.9269) (0.0019,-0.9269) (0.0019,-0.9269) (0.0018,-0.9039) (0.0018,-0.8868) (0.0017,-0.8667) (0.0017,-0.8437) (0.0016,-0.8181) (0.0015,-0.7905) (0.0014,-0.7605) (0.0013,-0.7286) (0.0015,-0.6951) (0.0015,-0.6951) (0.0014,-0.6721) (0.0013,-0.6367) (0.0012,-0.5943) (0.0013,-0.5483) (0.0012,-0.5000) (0.0010,-0.4508) (0.0010,-0.4508) (0.0010,-0.4508) (0.0010,-0.4278) (0.0009,-0.4107) (0.0009,-0.3905) (0.0008,-0.3676) (0.0007,-0.3420) (0.0006,-0.3141) (0.0006,-0.2844) (0.0005,-0.2525) (0.0003,-0.1950) (0.0002,-0.1721) (0.0001,-0.1364) (0.0000,-0.0942) (-0.0001,-0.0481) (0.0000,-0.0000)};
\draw[->,black] (-0.0110,-1.6949)--(0.0181,-1.5173);
\draw[->,black] (0.0009,-1.3428)--(0.0027,-1.1628);
\draw[->,black] (0.0019,-0.9269)--(0.0042,-0.7469);
\draw[->,black] (0.0010,-0.4508)--(0.0010,-0.2708);
\draw[->,black] (0.0000,-0.0000)--(0.0000,0.1800);
\draw[blue!75!black,densely dashed,thick] plot coordinates {(-0.0360,-1.6778) (-0.0387,-1.6658) (-0.0395,-1.6517) (-0.0380,-1.6404) (-0.0356,-1.6304) (-0.0338,-1.6178) (-0.0335,-1.6011) (-0.0343,-1.5841) (-0.0350,-1.5715) (-0.0348,-1.5602) (-0.0342,-1.5441) (-0.0336,-1.5259) (-0.0332,-1.5112) (-0.0333,-1.4984) (-0.0342,-1.4822) (-0.0353,-1.4608) (-0.0359,-1.4367) (-0.0358,-1.4150) (-0.0351,-1.3991) (-0.0347,-1.3850) (-0.0350,-1.3674) (-0.0356,-1.3473) (-0.0362,-1.3267) (-0.0370,-1.3045) (-0.0376,-1.2817) (-0.0377,-1.2612) (-0.0373,-1.2425) (-0.0366,-1.2235) (-0.0355,-1.2023) (-0.0345,-1.1778) (-0.0341,-1.1514) (-0.0342,-1.1258) (-0.0342,-1.1028) (-0.0335,-1.0813) (-0.0320,-1.0576) (-0.0302,-1.0319) (-0.0286,-1.0086) (-0.0275,-0.9879) (-0.0270,-0.9650) (-0.0266,-0.9374) (-0.0258,-0.9094) (-0.0247,-0.8842) (-0.0235,-0.8607) (-0.0226,-0.8366) (-0.0218,-0.8095) (-0.0211,-0.7775) (-0.0201,-0.7427) (-0.0187,-0.7092) (-0.0172,-0.6775) (-0.0157,-0.6447) (-0.0142,-0.6080) (-0.0127,-0.5672) (-0.0109,-0.5246) (-0.0087,-0.4828) (-0.0062,-0.4408) (-0.0033,-0.3952) (-0.0003,-0.3458) (0.0024,-0.2975) (0.0042,-0.2548) (0.0053,-0.2156) (0.0059,-0.1732) (0.0066,-0.1235) (0.0078,-0.0706) (0.0099,-0.0252) (0.0121,0.0022)};
\draw[->,blue!75!black] (-0.0360,-1.6778)--(-0.0034,-1.5008);
\draw[->,blue!75!black] (-0.0359,-1.4367)--(0.0055,-1.2615);
\draw[->,blue!75!black] (-0.0342,-1.1028)--(-0.0051,-0.9252);
\draw[->,blue!75!black] (-0.0172,-0.6775)--(-0.0071,-0.4978);
\draw[->,blue!75!black] (0.0121,0.0022)--(0.0146,0.1822);
\draw[green!50!black,thick] plot coordinates {(-0.0502,-1.4535) (-0.0473,-1.4235) (-0.0427,-1.3818) (-0.0379,-1.3465) (-0.0334,-1.3218) (-0.0289,-1.3007) (-0.0242,-1.2745) (-0.0200,-1.2437) (-0.0168,-1.2139) (-0.0140,-1.1834) (-0.0113,-1.1516) (-0.0089,-1.1235) (-0.0072,-1.1022) (-0.0060,-1.0842) (-0.0051,-1.0625) (-0.0041,-1.0341) (-0.0030,-1.0024) (-0.0022,-0.9729) (-0.0021,-0.9486) (-0.0025,-0.9271) (-0.0034,-0.9026) (-0.0049,-0.8751) (-0.0069,-0.8485) (-0.0090,-0.8226) (-0.0112,-0.7976) (-0.0135,-0.7739) (-0.0159,-0.7496) (-0.0183,-0.7247) (-0.0207,-0.7021) (-0.0229,-0.6846) (-0.0247,-0.6704) (-0.0261,-0.6546) (-0.0275,-0.6355) (-0.0289,-0.6152) (-0.0298,-0.5942) (-0.0301,-0.5741) (-0.0298,-0.5574) (-0.0292,-0.5432) (-0.0286,-0.5270) (-0.0280,-0.5059) (-0.0274,-0.4836) (-0.0265,-0.4635) (-0.0253,-0.4450) (-0.0238,-0.4275) (-0.0221,-0.4096) (-0.0199,-0.3904) (-0.0171,-0.3713) (-0.0139,-0.3551) (-0.0107,-0.3421) (-0.0079,-0.3311) (-0.0053,-0.3193) (-0.0027,-0.3045) (-0.0003,-0.2869) (0.0014,-0.2684) (0.0026,-0.2495) (0.0036,-0.2291) (0.0043,-0.2072) (0.0046,-0.1852) (0.0042,-0.1642) (0.0031,-0.1435) (0.0012,-0.1199) (-0.0022,-0.0903) (-0.0059,-0.0587) (-0.0077,-0.0336) (-0.0075,-0.0206)};
\draw[->,green!50!black] (-0.0502,-1.4535)--(-0.0273,-1.2749);
\draw[->,green!50!black] (-0.0030,-1.0024)--(0.0093,-0.8228);
\draw[->,green!50!black] (-0.0275,-0.6355)--(-0.0224,-0.4556);
\draw[->,green!50!black] (-0.0107,-0.3421)--(-0.0091,-0.1621);
\draw[->,green!50!black] (-0.0075,-0.0206)--(-0.0033,0.1594);
\fill[orange] (0,0) circle (2pt);
\node[below] at (0,-2.3) {Outer ring: 8.5 blocks};
\end{tikzpicture}
\end{minipage}\hfill
\begin{minipage}[t]{.49\linewidth}\centering
\small (b) ABA, scene 2\par
\begin{tikzpicture}[scale=.62,font=\scriptsize,>=stealth]
\path[use as bounding box] (-3.15,-2.80) rectangle (3.15,2.78);
\draw[gray!25] (0,0) circle (1cm);
\draw[gray!25] (0,0) circle (2cm);
\draw[->,gray!50] (-2.1,0)--(2.2,0) node[right]{right};\draw[->,gray!50] (0,-2.1)--(0,2.2) node[above]{forward};
\draw[black,thick] plot coordinates {(-0.3393,-1.6949) (-0.3393,-1.6949) (-0.3400,-1.6541) (-0.3424,-1.5912) (-0.3449,-1.5159) (-0.3477,-1.4343) (-0.3507,-1.3486) (-0.3530,-1.2611) (-0.3530,-1.2611) (-0.3530,-1.2611) (-0.3547,-1.2203) (-0.3574,-1.1575) (-0.3607,-1.0822) (-0.3644,-1.0002) (-0.3683,-0.9149) (-0.3718,-0.8276) (-0.3718,-0.8276) (-0.3718,-0.8276) (-0.3718,-0.8276) (-0.3718,-0.8276) (-0.3718,-0.8276) (-0.3718,-0.8276) (-0.3718,-0.8276) (-0.3718,-0.8276) (-0.3718,-0.8276) (-0.3718,-0.8276) (-0.3718,-0.8276) (-0.3718,-0.8276) (-0.3718,-0.8276) (-0.3718,-0.8276) (-0.3718,-0.8276) (-0.3718,-0.8276) (-0.3312,-0.8218) (-0.2692,-0.8124) (-0.1946,-0.8016) (-0.1135,-0.7900) (-0.0286,-0.7779) (-0.0286,-0.7779) (-0.0286,-0.7779) (-0.0286,-0.7779) (-0.0286,-0.7779) (-0.0286,-0.7779) (-0.0286,-0.7779) (-0.0286,-0.7779) (-0.0286,-0.7779) (-0.0286,-0.7779) (-0.0286,-0.7779) (-0.0286,-0.7779) (-0.0286,-0.7779) (-0.0286,-0.7779) (-0.0286,-0.7779) (-0.0240,-0.7372) (-0.0163,-0.6747) (-0.0075,-0.6000) (0.0026,-0.5186) (0.0129,-0.4334) (0.0129,-0.4334) (0.0129,-0.4334) (0.0129,-0.4334) (0.0121,-0.3926) (0.0098,-0.3298) (0.0077,-0.2544) (0.0049,-0.1728) (0.0023,-0.0870) (0.0000,0.0000)};
\draw[->,black] (-0.3393,-1.6949)--(-0.3360,-1.5149);
\draw[->,black] (-0.3718,-0.8276)--(-0.3776,-0.6476);
\draw[->,black] (-0.3312,-0.8218)--(-0.1531,-0.7960);
\draw[->,black] (-0.0286,-0.7779)--(0.0300,-0.6077);
\draw[->,black] (0.0000,0.0000)--(0.0000,0.1800);
\draw[blue!75!black,densely dashed,thick] plot coordinates {(-0.4583,-1.2674) (-0.4506,-1.2517) (-0.4421,-1.2374) (-0.4337,-1.2312) (-0.4261,-1.2296) (-0.4187,-1.2255) (-0.4121,-1.2143) (-0.4090,-1.1977) (-0.4097,-1.1819) (-0.4106,-1.1687) (-0.4081,-1.1557) (-0.4025,-1.1435) (-0.3957,-1.1343) (-0.3890,-1.1260) (-0.3829,-1.1147) (-0.3777,-1.1002) (-0.3731,-1.0842) (-0.3684,-1.0692) (-0.3634,-1.0572) (-0.3579,-1.0468) (-0.3521,-1.0353) (-0.3467,-1.0229) (-0.3419,-1.0116) (-0.3361,-1.0013) (-0.3281,-0.9913) (-0.3188,-0.9814) (-0.3094,-0.9716) (-0.3001,-0.9617) (-0.2899,-0.9517) (-0.2785,-0.9418) (-0.2665,-0.9327) (-0.2550,-0.9237) (-0.2445,-0.9140) (-0.2332,-0.9034) (-0.2190,-0.8917) (-0.2025,-0.8802) (-0.1861,-0.8711) (-0.1715,-0.8641) (-0.1580,-0.8548) (-0.1443,-0.8404) (-0.1307,-0.8233) (-0.1174,-0.8070) (-0.1043,-0.7918) (-0.0915,-0.7770) (-0.0794,-0.7602) (-0.0674,-0.7394) (-0.0554,-0.7167) (-0.0443,-0.6955) (-0.0347,-0.6759) (-0.0270,-0.6553) (-0.0212,-0.6314) (-0.0168,-0.6034) (-0.0134,-0.5727) (-0.0107,-0.5409) (-0.0086,-0.5071) (-0.0073,-0.4679) (-0.0068,-0.4224) (-0.0071,-0.3740) (-0.0080,-0.3286) (-0.0094,-0.2868) (-0.0109,-0.2433) (-0.0117,-0.1924) (-0.0107,-0.1356) (-0.0078,-0.0843) (-0.0048,-0.0525)};
\draw[->,blue!75!black] (-0.4583,-1.2674)--(-0.3418,-1.1302);
\draw[->,blue!75!black] (-0.3731,-1.0842)--(-0.2152,-0.9977);
\draw[->,blue!75!black] (-0.2445,-0.9140)--(-0.0853,-0.8299);
\draw[->,blue!75!black] (-0.0347,-0.6759)--(0.0445,-0.5142);
\draw[->,blue!75!black] (-0.0048,-0.0525)--(-0.0032,0.1275);
\draw[green!50!black,thick] plot coordinates {(-0.3771,-1.4702) (-0.3879,-1.4367) (-0.3997,-1.3930) (-0.4082,-1.3564) (-0.4173,-1.3270) (-0.4305,-1.2959) (-0.4474,-1.2568) (-0.4632,-1.2125) (-0.4744,-1.1713) (-0.4821,-1.1342) (-0.4899,-1.0962) (-0.4988,-1.0569) (-0.5070,-1.0216) (-0.5126,-0.9919) (-0.5157,-0.9628) (-0.5167,-0.9314) (-0.5163,-0.8983) (-0.5150,-0.8648) (-0.5125,-0.8335) (-0.5085,-0.8093) (-0.5032,-0.7932) (-0.4969,-0.7828) (-0.4900,-0.7755) (-0.4826,-0.7680) (-0.4738,-0.7582) (-0.4617,-0.7474) (-0.4452,-0.7397) (-0.4249,-0.7374) (-0.4023,-0.7398) (-0.3793,-0.7441) (-0.3556,-0.7475) (-0.3280,-0.7497) (-0.2955,-0.7529) (-0.2612,-0.7591) (-0.2270,-0.7671) (-0.1940,-0.7744) (-0.1645,-0.7799) (-0.1384,-0.7832) (-0.1130,-0.7843) (-0.0866,-0.7848) (-0.0632,-0.7879) (-0.0456,-0.7930) (-0.0316,-0.7948) (-0.0203,-0.7910) (-0.0115,-0.7830) (-0.0046,-0.7728) (0.0003,-0.7627) (0.0031,-0.7526) (0.0043,-0.7398) (0.0048,-0.7216) (0.0051,-0.6965) (0.0052,-0.6642) (0.0043,-0.6271) (0.0027,-0.5887) (0.0013,-0.5482) (0.0008,-0.5026) (0.0015,-0.4524) (0.0028,-0.4016) (0.0043,-0.3539) (0.0058,-0.3070) (0.0075,-0.2520) (0.0088,-0.1780) (0.0080,-0.0903) (0.0053,-0.0184) (0.0027,0.0168)};
\draw[->,green!50!black] (-0.3771,-1.4702)--(-0.4270,-1.2972);
\draw[->,green!50!black] (-0.5163,-0.8983)--(-0.4659,-0.7255);
\draw[->,green!50!black] (-0.2955,-0.7529)--(-0.1163,-0.7358);
\draw[->,green!50!black] (0.0043,-0.7398)--(0.0544,-0.5669);
\draw[->,green!50!black] (0.0027,0.0168)--(-0.0028,0.1968);
\fill[orange] (0,0) circle (2pt);
\node[below] at (0,-2.3) {Outer ring: 4.8 blocks};
\end{tikzpicture}
\end{minipage}
\par\smallskip
\begin{minipage}[t]{.49\linewidth}\centering
\small (c) ABCA, scene 1\par
\begin{tikzpicture}[scale=.62,font=\scriptsize,>=stealth]
\path[use as bounding box] (-3.15,-2.80) rectangle (3.15,2.78);
\draw[gray!25] (0,0) circle (1cm);
\draw[gray!25] (0,0) circle (2cm);
\draw[->,gray!50] (-2.1,0)--(2.2,0) node[right]{right};\draw[->,gray!50] (0,-2.1)--(0,2.2) node[above]{forward};
\draw[black,thick] plot coordinates {(-1.6878,-1.6567) (-1.6877,-1.6557) (-1.6877,-1.6557) (-1.6877,-1.6557) (-1.6877,-1.6557) (-1.6685,-1.6389) (-1.6392,-1.6133) (-1.6041,-1.5827) (-1.5657,-1.5493) (-1.5258,-1.5145) (-1.4848,-1.4787) (-1.4436,-1.4427) (-1.4210,-1.4228) (-1.3893,-1.3959) (-1.3529,-1.3647) (-1.3136,-1.3311) (-1.2730,-1.2966) (-1.2316,-1.2614) (-1.1896,-1.2257) (-1.1473,-1.1898) (-1.1050,-1.1538) (-1.0628,-1.1179) (-1.0202,-1.0818) (-0.9779,-1.0458) (-0.9354,-1.0097) (-0.8931,-0.9737) (-0.8506,-0.9376) (-0.8236,-0.9147) (-0.7952,-0.8906) (-0.7655,-0.8653) (-0.7343,-0.8388) (-0.6870,-0.7986) (-0.6420,-0.7603) (-0.5980,-0.7230) (-0.5738,-0.7024) (-0.5608,-0.6913) (-0.5449,-0.6781) (-0.5268,-0.6625) (-0.5065,-0.6452) (-0.4685,-0.6131) (-0.4287,-0.5791) (-0.3875,-0.5441) (-0.3458,-0.5087) (-0.3038,-0.4730) (-0.2615,-0.4370) (-0.2193,-0.4011) (-0.1770,-0.3652) (-0.1344,-0.3290) (-0.0919,-0.2931) (-0.0496,-0.2570) (-0.0265,-0.2373) (-0.0137,-0.2265) (-0.0068,-0.2208) (-0.0032,-0.2175) (-0.0010,-0.2159) (0.0002,-0.2149) (0.0002,-0.2149) (0.0002,-0.2149) (0.0001,-0.1895) (0.0002,-0.1504) (0.0001,-0.1038) (0.0001,-0.0531) (0.0000,0.0000) (0.0000,0.0000) (0.0000,0.0000)};
\draw[->,black] (-1.6878,-1.6567)--(-1.5993,-1.5000);
\draw[->,black] (-1.2730,-1.2966)--(-1.1359,-1.1800);
\draw[->,black] (-0.6420,-0.7603)--(-0.5049,-0.6437);
\draw[->,black] (-0.0919,-0.2931)--(0.0452,-0.1765);
\draw[->,black] (0.0000,0.0000)--(0.0000,0.1800);
\draw[blue!75!black,densely dashed,thick] plot coordinates {(0.1478,-1.6949) (0.1415,-1.6827) (0.1349,-1.6581) (0.1314,-1.6310) (0.1284,-1.6054) (0.1227,-1.5773) (0.1145,-1.5455) (0.1070,-1.5169) (0.1026,-1.4967) (0.1007,-1.4808) (0.0973,-1.4624) (0.0889,-1.4391) (0.0770,-1.4128) (0.0653,-1.3865) (0.0569,-1.3601) (0.0522,-1.3343) (0.0499,-1.3104) (0.0465,-1.2871) (0.0395,-1.2620) (0.0298,-1.2346) (0.0199,-1.2065) (0.0113,-1.1809) (0.0042,-1.1583) (-0.0019,-1.1336) (-0.0087,-1.1037) (-0.0171,-1.0699) (-0.0259,-1.0365) (-0.0333,-1.0075) (-0.0383,-0.9835) (-0.0416,-0.9600) (-0.0442,-0.9322) (-0.0473,-0.9008) (-0.0508,-0.8701) (-0.0538,-0.8425) (-0.0560,-0.8173) (-0.0576,-0.7943) (-0.0593,-0.7730) (-0.0609,-0.7525) (-0.0623,-0.7306) (-0.0629,-0.7065) (-0.0623,-0.6838) (-0.0608,-0.6625) (-0.0594,-0.6390) (-0.0585,-0.6128) (-0.0578,-0.5843) (-0.0564,-0.5538) (-0.0536,-0.5247) (-0.0498,-0.5009) (-0.0456,-0.4806) (-0.0415,-0.4584) (-0.0375,-0.4309) (-0.0333,-0.3994) (-0.0286,-0.3684) (-0.0238,-0.3417) (-0.0194,-0.3175) (-0.0154,-0.2911) (-0.0118,-0.2606) (-0.0087,-0.2284) (-0.0059,-0.1981) (-0.0034,-0.1691) (-0.0007,-0.1363) (0.0024,-0.0954) (0.0059,-0.0513) (0.0090,-0.0163) (0.0113,0.0024)};
\draw[->,blue!75!black] (0.1478,-1.6949)--(0.1179,-1.5174);
\draw[->,blue!75!black] (0.0499,-1.3104)--(0.0270,-1.1319);
\draw[->,blue!75!black] (-0.0508,-0.8701)--(-0.0529,-0.6901);
\draw[->,blue!75!black] (-0.0456,-0.4806)--(-0.0163,-0.3030);
\draw[->,blue!75!black] (0.0113,0.0024)--(0.0108,0.1824);
\draw[green!50!black,thick] plot coordinates {(-1.2456,-1.5881) (-1.2312,-1.5699) (-1.2115,-1.5463) (-1.1946,-1.5270) (-1.1836,-1.5065) (-1.1745,-1.4807) (-1.1604,-1.4524) (-1.1418,-1.4296) (-1.1227,-1.4163) (-1.1027,-1.4040) (-1.0829,-1.3833) (-1.0655,-1.3562) (-1.0490,-1.3308) (-1.0299,-1.3099) (-1.0076,-1.2904) (-0.9835,-1.2696) (-0.9593,-1.2470) (-0.9364,-1.2240) (-0.9150,-1.2011) (-0.8935,-1.1755) (-0.8706,-1.1463) (-0.8494,-1.1169) (-0.8304,-1.0863) (-0.8119,-1.0530) (-0.7942,-1.0196) (-0.7764,-0.9868) (-0.7567,-0.9542) (-0.7352,-0.9230) (-0.7129,-0.8918) (-0.6902,-0.8575) (-0.6667,-0.8205) (-0.6413,-0.7839) (-0.6153,-0.7509) (-0.5900,-0.7224) (-0.5624,-0.6958) (-0.5312,-0.6676) (-0.4987,-0.6378) (-0.4652,-0.6080) (-0.4285,-0.5793) (-0.3898,-0.5520) (-0.3554,-0.5264) (-0.3232,-0.5020) (-0.2886,-0.4791) (-0.2525,-0.4584) (-0.2151,-0.4382) (-0.1774,-0.4173) (-0.1428,-0.3962) (-0.1135,-0.3760) (-0.0891,-0.3576) (-0.0688,-0.3417) (-0.0513,-0.3277) (-0.0365,-0.3143) (-0.0256,-0.3012) (-0.0183,-0.2884) (-0.0129,-0.2750) (-0.0083,-0.2597) (-0.0043,-0.2424) (-0.0013,-0.2242) (0.0006,-0.2067) (0.0013,-0.1888) (0.0013,-0.1651) (0.0012,-0.1285) (0.0005,-0.0840) (-0.0018,-0.0486) (-0.0041,-0.0319)};
\draw[->,green!50!black] (-1.2456,-1.5881)--(-1.1437,-1.4397);
\draw[->,green!50!black] (-0.9593,-1.2470)--(-0.8497,-1.1042);
\draw[->,green!50!black] (-0.6153,-0.7509)--(-0.4714,-0.6427);
\draw[->,green!50!black] (-0.0891,-0.3576)--(0.0291,-0.2218);
\draw[->,green!50!black] (-0.0041,-0.0319)--(-0.0074,0.1481);
\fill[orange] (0,0) circle (2pt);
\node[below] at (0,-2.3) {Outer ring: 7.7 blocks};
\end{tikzpicture}
\end{minipage}\hfill
\begin{minipage}[t]{.49\linewidth}\centering
\small (d) ABCA, scene 2\par
\begin{tikzpicture}[scale=.62,font=\scriptsize,>=stealth]
\path[use as bounding box] (-3.15,-2.80) rectangle (3.15,2.78);
\draw[gray!25] (0,0) circle (1cm);
\draw[gray!25] (0,0) circle (2cm);
\draw[->,gray!50] (-2.1,0)--(2.2,0) node[right]{right};\draw[->,gray!50] (0,-2.1)--(0,2.2) node[above]{forward};
\draw[black,thick] plot coordinates {(0.5533,-0.4951) (0.5230,-0.5269) (0.4917,-0.5597) (0.4598,-0.5931) (0.4424,-0.6113) (0.4179,-0.6365) (0.3894,-0.6654) (0.3590,-0.6965) (0.3273,-0.7288) (0.2950,-0.7617) (0.2624,-0.7948) (0.2446,-0.8127) (0.2348,-0.8226) (0.2294,-0.8281) (0.2266,-0.8309) (0.2250,-0.8327) (0.2242,-0.8336) (0.2242,-0.8336) (0.2028,-0.8339) (0.1910,-0.8339) (0.1633,-0.8341) (0.1269,-0.8345) (0.0854,-0.8347) (0.0415,-0.8349) (0.0415,-0.8349) (0.0415,-0.8349) (0.0415,-0.8349) (0.0415,-0.8349) (0.0415,-0.8349) (0.0415,-0.8349) (0.0415,-0.8349) (0.0415,-0.8349) (0.0415,-0.8349) (0.0415,-0.8349) (0.0415,-0.8349) (0.0415,-0.8349) (0.0415,-0.8349) (0.0415,-0.8349) (0.0415,-0.8349) (0.0377,-0.8139) (0.0321,-0.7812) (0.0252,-0.7424) (0.0178,-0.7001) (0.0099,-0.6561) (0.0056,-0.6319) (0.0032,-0.6188) (0.0017,-0.5902) (0.0008,-0.5748) (0.0009,-0.5449) (0.0007,-0.5071) (0.0006,-0.4864) (0.0009,-0.4539) (0.0009,-0.4146) (0.0008,-0.3932) (0.0009,-0.3603) (0.0007,-0.3208) (0.0007,-0.2778) (0.0005,-0.2330) (0.0005,-0.1872) (0.0002,-0.1407) (0.0002,-0.0940) (0.0000,-0.0471) (0.0000,-0.0000) (0.0000,-0.0000) (0.0000,-0.0000)};
\draw[->,black] (0.5533,-0.4951)--(0.4290,-0.6252);
\draw[->,black] (0.2242,-0.8336)--(0.0450,-0.8503);
\draw[->,black] (0.0415,-0.8349)--(-0.0714,-0.6947);
\draw[->,black] (0.0009,-0.5449)--(0.0009,-0.3649);
\draw[->,black] (0.0000,-0.0000)--(0.0000,0.1800);
\draw[blue!75!black,densely dashed,thick] plot coordinates {(0.5116,-1.6949) (0.4983,-1.6855) (0.4839,-1.6635) (0.4735,-1.6367) (0.4654,-1.6085) (0.4542,-1.5768) (0.4374,-1.5421) (0.4189,-1.5125) (0.4040,-1.4932) (0.3944,-1.4792) (0.3872,-1.4633) (0.3782,-1.4430) (0.3663,-1.4208) (0.3534,-1.4004) (0.3410,-1.3813) (0.3308,-1.3616) (0.3240,-1.3406) (0.3177,-1.3175) (0.3081,-1.2916) (0.2960,-1.2645) (0.2837,-1.2392) (0.2723,-1.2186) (0.2620,-1.2005) (0.2517,-1.1784) (0.2392,-1.1496) (0.2243,-1.1173) (0.2098,-1.0867) (0.1985,-1.0607) (0.1912,-1.0375) (0.1859,-1.0124) (0.1794,-0.9826) (0.1703,-0.9512) (0.1593,-0.9234) (0.1482,-0.9005) (0.1382,-0.8795) (0.1301,-0.8580) (0.1234,-0.8357) (0.1174,-0.8130) (0.1110,-0.7893) (0.1039,-0.7641) (0.0969,-0.7402) (0.0899,-0.7168) (0.0816,-0.6911) (0.0719,-0.6635) (0.0617,-0.6345) (0.0521,-0.6040) (0.0438,-0.5738) (0.0373,-0.5470) (0.0316,-0.5225) (0.0256,-0.4967) (0.0194,-0.4675) (0.0137,-0.4359) (0.0095,-0.4049) (0.0067,-0.3770) (0.0047,-0.3503) (0.0034,-0.3210) (0.0030,-0.2872) (0.0035,-0.2506) (0.0045,-0.2146) (0.0054,-0.1803) (0.0064,-0.1439) (0.0073,-0.1014) (0.0085,-0.0566) (0.0096,-0.0218) (0.0107,-0.0041)};
\draw[->,blue!75!black] (0.5116,-1.6949)--(0.4190,-1.5406);
\draw[->,blue!75!black] (0.3240,-1.3406)--(0.2382,-1.1824);
\draw[->,blue!75!black] (0.1593,-0.9234)--(0.0786,-0.7625);
\draw[->,blue!75!black] (0.0316,-0.5225)--(-0.0158,-0.3489);
\draw[->,blue!75!black] (0.0107,-0.0041)--(0.0122,0.1759);
\draw[green!50!black,thick] plot coordinates {(0.3253,-0.9686) (0.3152,-0.9674) (0.3036,-0.9670) (0.2935,-0.9678) (0.2878,-0.9696) (0.2855,-0.9720) (0.2832,-0.9753) (0.2804,-0.9821) (0.2771,-0.9927) (0.2712,-1.0023) (0.2647,-1.0104) (0.2596,-1.0192) (0.2546,-1.0277) (0.2481,-1.0351) (0.2404,-1.0423) (0.2323,-1.0494) (0.2244,-1.0565) (0.2168,-1.0638) (0.2087,-1.0694) (0.1991,-1.0703) (0.1872,-1.0685) (0.1745,-1.0689) (0.1615,-1.0706) (0.1483,-1.0699) (0.1365,-1.0667) (0.1260,-1.0619) (0.1156,-1.0557) (0.1045,-1.0491) (0.0930,-1.0421) (0.0816,-1.0346) (0.0709,-1.0265) (0.0608,-1.0175) (0.0519,-1.0082) (0.0448,-0.9988) (0.0384,-0.9877) (0.0322,-0.9751) (0.0263,-0.9623) (0.0201,-0.9483) (0.0128,-0.9304) (0.0050,-0.9087) (-0.0022,-0.8880) (-0.0085,-0.8680) (-0.0137,-0.8454) (-0.0172,-0.8190) (-0.0194,-0.7872) (-0.0206,-0.7499) (-0.0205,-0.7113) (-0.0193,-0.6744) (-0.0171,-0.6391) (-0.0143,-0.6041) (-0.0112,-0.5671) (-0.0079,-0.5274) (-0.0050,-0.4882) (-0.0030,-0.4516) (-0.0024,-0.4152) (-0.0028,-0.3758) (-0.0038,-0.3338) (-0.0046,-0.2931) (-0.0049,-0.2570) (-0.0048,-0.2239) (-0.0041,-0.1862) (-0.0024,-0.1376) (-0.0013,-0.0878) (-0.0027,-0.0529) (-0.0049,-0.0371)};
\draw[->,green!50!black] (0.3253,-0.9686)--(0.2725,-1.1407);
\draw[->,green!50!black] (0.2244,-1.0565)--(0.0618,-1.1336);
\draw[->,green!50!black] (0.0519,-1.0082)--(-0.0583,-0.8658);
\draw[->,green!50!black] (-0.0171,-0.6391)--(-0.0188,-0.4591);
\draw[->,green!50!black] (-0.0049,-0.0371)--(-0.0006,0.1428);
\fill[orange] (0,0) circle (2pt);
\node[below] at (0,-2.3) {Outer ring: 9.2 blocks};
\end{tikzpicture}
\end{minipage}
\caption{Historical camera paths on ABA (top) and ABCA (bottom). Black: ground truth; green: with recall supervision; blue: without recall supervision; orange dot: current pose. Decoder: Fig.~\ref{probe-fig:probe-models}(b).}
\label{probe-fig:historical-trajectory}
\end{figure}

\paragraph{A lag-conditioned probe recovers earlier camera poses.}
We query a fixed mixed-task Stage~1 memory state ($D=1024$) at successive lags and plot each predicted pose relative to the current camera (Fig.~\ref{probe-fig:historical-trajectory}). At lag 32, the model with recall supervision has position errors of 0.499 and 0.547 blocks and yaw errors of $8.626^\circ$ and $10.092^\circ$ on ABA and ABCA, respectively.

\begin{figure}[H]\centering\includegraphics[width=.96\linewidth,height=.40\textheight,keepaspectratio]{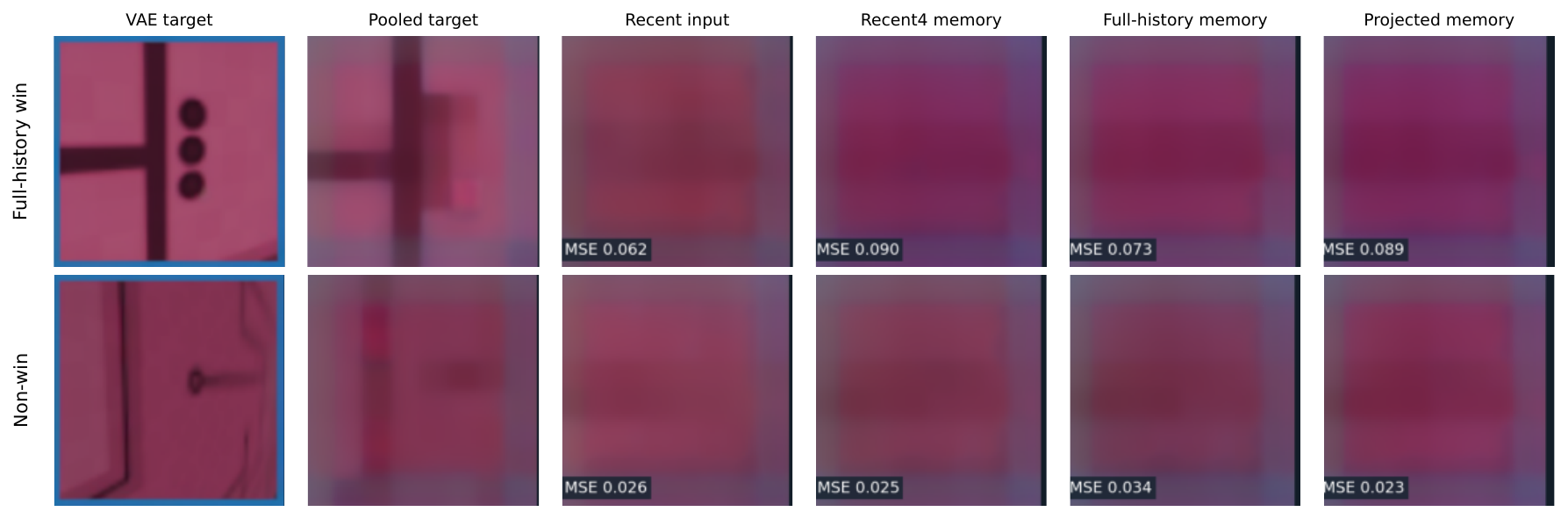}
\caption{Decoding a view from 16 frames earlier in Memory Maze. Full history helps in the top example; it does not help in the bottom example. Linear readout: Fig.~\ref{probe-fig:linear-probe}.}\label{probe-fig:mm-visual}\end{figure}

\begin{figure}[H]\centering\includegraphics[width=.96\linewidth,height=.40\textheight,keepaspectratio]{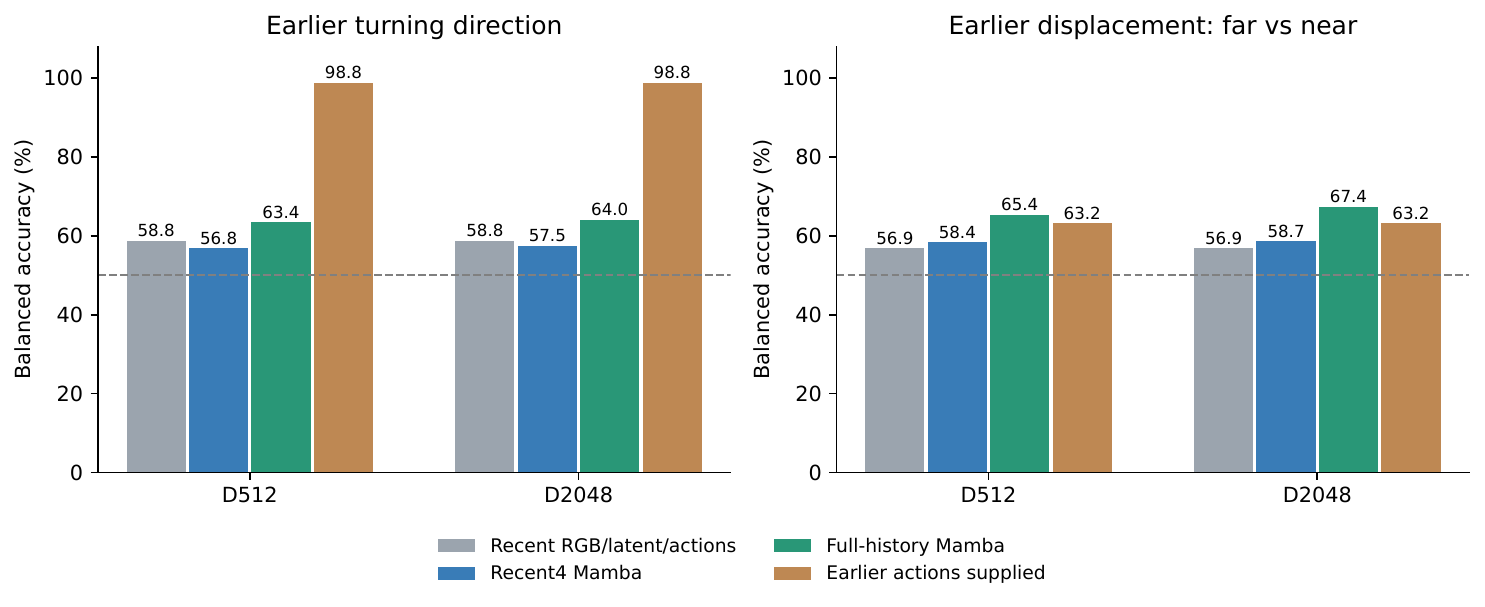}
\caption{Classification of earlier turn and displacement in Memory Maze. The full-history and recent-four-frame inputs share their last four frames. Readout: Fig.~\ref{probe-fig:linear-probe}.}\label{probe-fig:mm-motion}\end{figure}

\paragraph{Earlier history improves visual and motion readouts with identical recent observations.}
In Memory Maze, we compare states built from the full history or just the last four frames, holding those four frames fixed. On 30 trajectories, full history lowers pooled-latent MSE by 0.0101, 0.0133, and 0.0094 at lags 8, 16, and 32 (Fig.~\ref{probe-fig:mm-visual}). It also improves motion classification on 89 test mazes, comprising 2,907 turn-direction queries and 3,582 displacement-magnitude queries (Fig.~\ref{probe-fig:mm-motion}).

\subsection{Readability across layers and projection}
\label{sec:probe-layers}
To see how current-view information varies across Mamba layers, we freeze the memory backbone and train separate probes to reconstruct the current frame's VAE latent on Memory Maze and LoopNav.

\begin{figure}[H]\centering\includegraphics[width=.7\linewidth,height=.40\textheight,keepaspectratio]{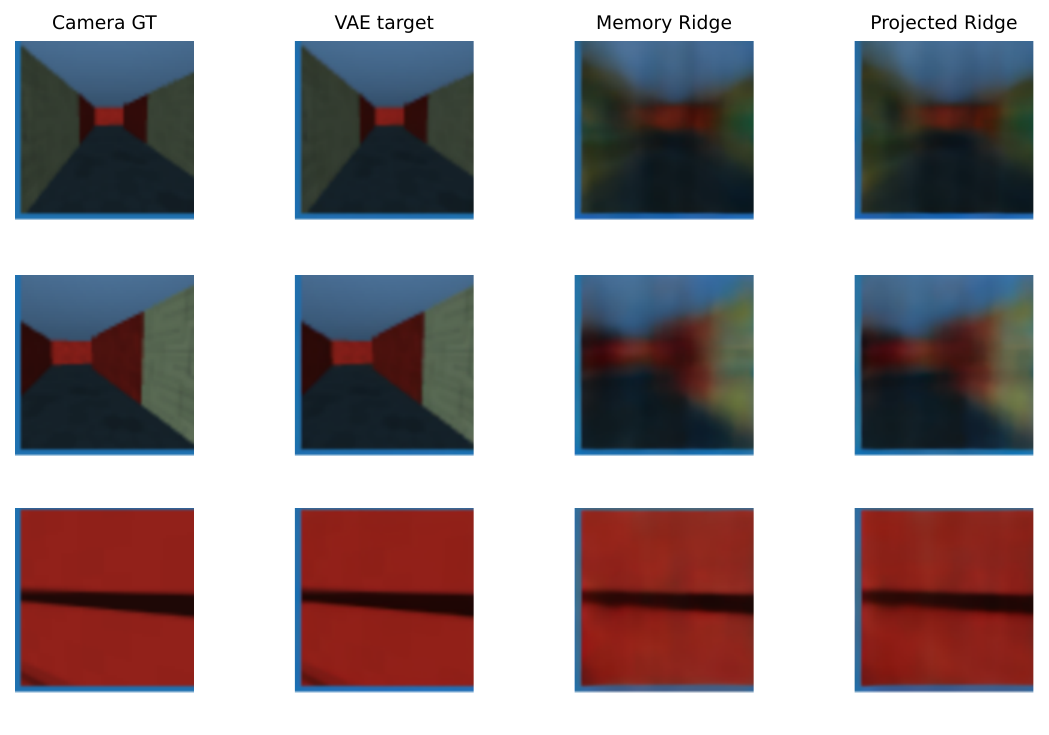}
\caption{Memory Maze ridge readout before and after projection. Readout: Fig.~\ref{probe-fig:linear-probe}.}\label{probe-fig:collab-projection}\end{figure}

\begin{figure}[H]\centering\includegraphics[width=.96\linewidth,height=.40\textheight,keepaspectratio]{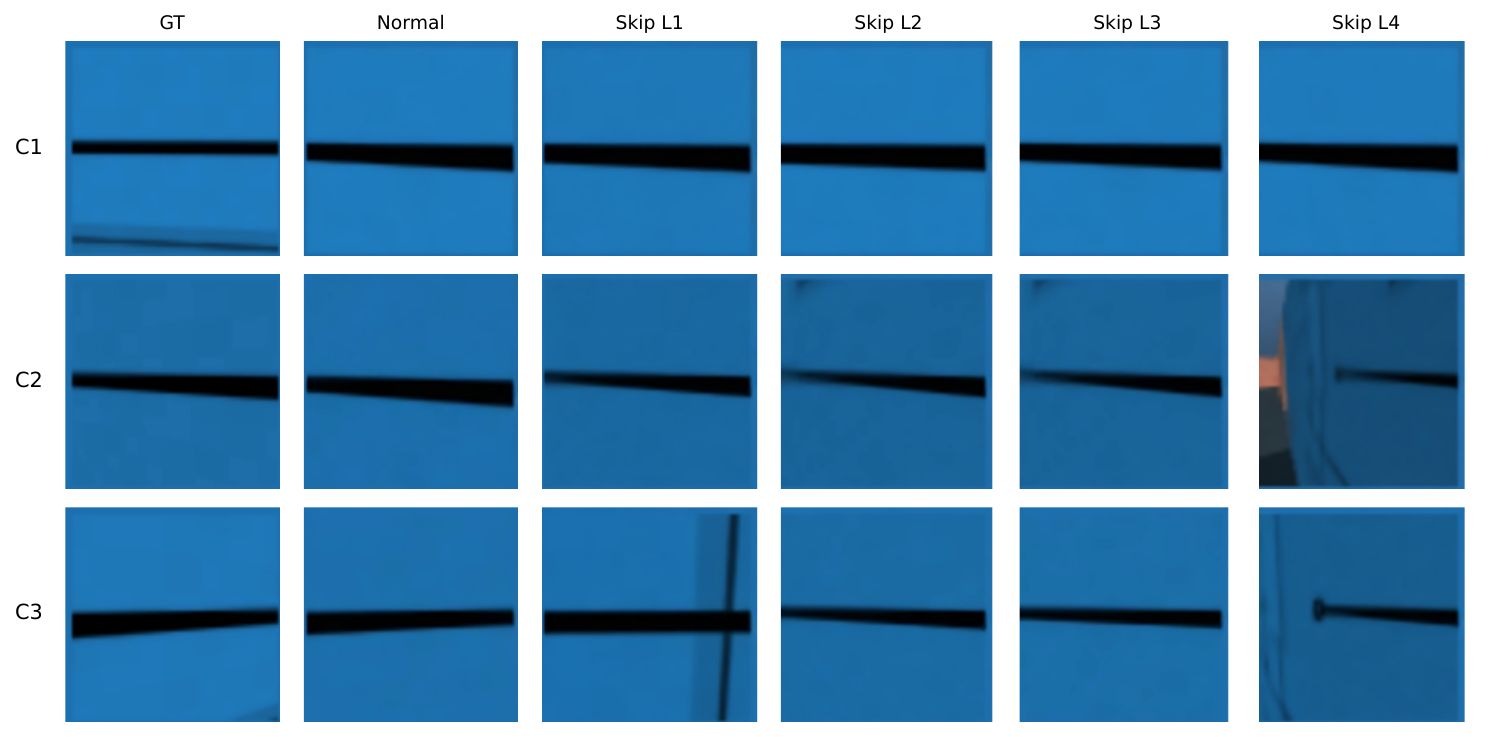}
\caption{Skipping layer 4 updates creates a spurious opening on the left in this Memory Maze clip.}\label{probe-fig:collab-layer}\end{figure}

\paragraph{Memory Maze: layer 1 is easier to decode; skipping layer 4 hurts generation most.}
On frozen Stage~2 features, ridge readouts reconstruct the current view better from layer~1 than layer~4, and better before the projection into the generator than after it, even at a matched PCA width (Table~\ref{probe-projection}, Fig.~\ref{probe-fig:collab-projection}). In a separate generation test on two clips, skipping layer~4 updates causes the largest degradation averaged over the three rollout chunks: PSNR drops by 2.41\,dB and LPIPS rises by 0.042 (Table~\ref{tab:probe-layer-skip}). Figure~\ref{probe-fig:collab-layer} shows one example.

\begin{table}[H]\centering
\caption{Memory Maze current-frame reconstruction error across layers and before or after projection.}\label{probe-projection}
\resizebox{\linewidth}{!}{\begin{tabular}{llrr}\toprule
Comparison & Feature condition & Latent MSE & Difference\\\midrule
Layer & L1 & .0774 & ---\\
      & L4 & .0903 & +.0129\\\midrule
Projection, native width & Before & .0911 & ---\\
                         & After & .0930 & +.0019\\\midrule
Projection, PCA128 & Before & .1081 & ---\\
                  & After & .1142 & +.0061\\\bottomrule
\end{tabular}}
\end{table}
\begin{table}[H]\centering\small
\caption{Memory Maze layer ablation on two clips. Scores average the reported C1--C3 rollout chunks.}
\label{tab:probe-layer-skip}
\setlength{\tabcolsep}{4pt}
\begin{tabular}{@{}lrrrr@{}}\toprule
Condition & PSNR $\uparrow$ & SSIM $\uparrow$ & LPIPS $\downarrow$ & DreamSim $\downarrow$\\\midrule
Normal & 26.70 & .9104 & .2125 & .1163\\
Skip L1 & 25.63 & .9026 & .2280 & .1401\\
Skip L2 & 25.32 & .8956 & .2339 & .1334\\
Skip L3 & 25.24 & .8988 & .2241 & .1210\\
Skip L4 & 24.29 & .8796 & .2545 & .1766\\\bottomrule
\end{tabular}
\end{table}

\begin{figure}[H]
\centering
{\small\makebox[\linewidth][s]{%
\makebox[.196\linewidth]{Ground truth}\hfill
\makebox[.196\linewidth]{Layer 1}\hfill
\makebox[.196\linewidth]{Layer 2}\hfill
\makebox[.196\linewidth]{Layer 3}\hfill
\makebox[.196\linewidth]{Layer 4}}}\par\smallskip
\includegraphics[width=\linewidth]{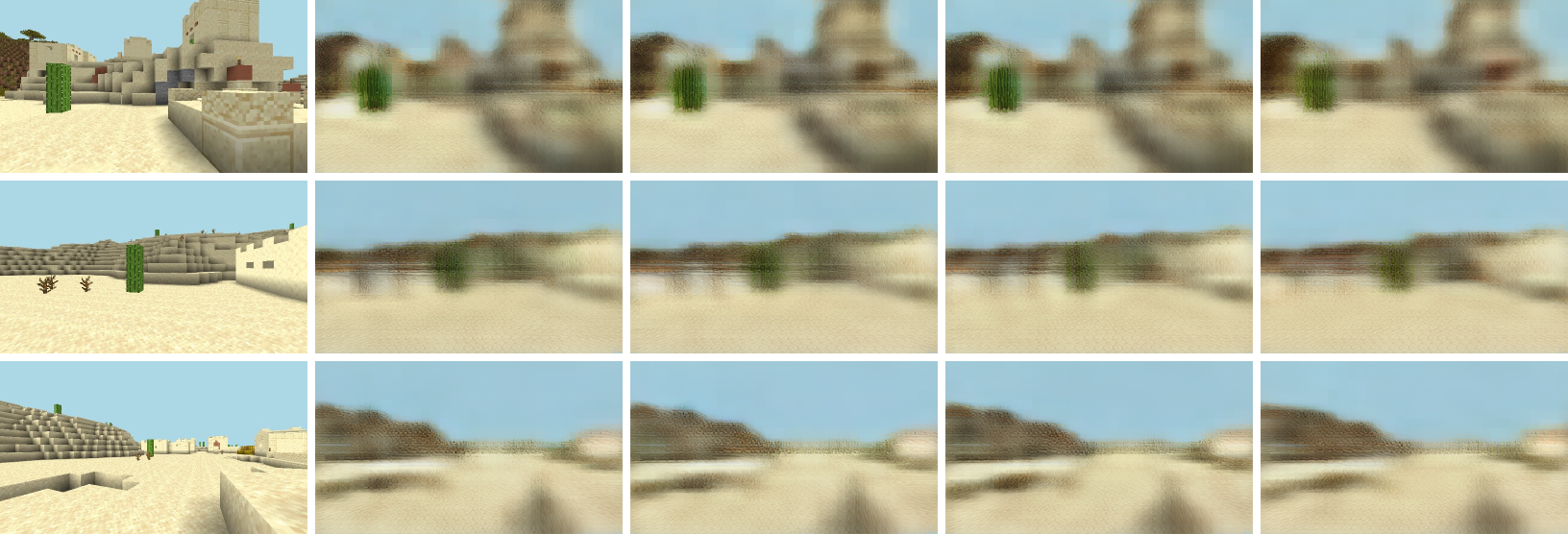}
\caption{Current-view reconstructions from four Mamba layers on held-out LoopNav TURN scenes.}
\label{probe-fig:loopnav-layer}
\end{figure}

\paragraph{LoopNav: all four layers recover similar coarse scene structure.}
On TURN, we freeze a Stage~1 Mamba ($D=2048$, without k-recall). For each layer, we fit the same MLP and transposed-convolution architecture on the same 7,680 training trajectories. On 192 frames from 96 held-out trajectories, latent MSE is 0.2759, 0.2773, 0.2770, and 0.2850 for layers 1--4. The reconstructions look similar across layers, with slightly higher error at layer~4 (Fig.~\ref{probe-fig:loopnav-layer}).

These probes separate readability from generation utility. In Memory Maze, the layer that best exposes the current view to a ridge decoder differs from the layer whose removal most disrupts the tested rollouts. The LoopNav readouts likewise reveal broadly similar current-view information across layers. Reconstructing an observation from a state is therefore only one aspect of assessing what that state contributes to the generator.

\clearpage
\section{Mamba history length on OASIS TURN}
\label{sec:exp-oasis-history-length}

We ask whether the Mamba state provides a useful representation of recent views and whether it retains earlier information that helps generation. We vary the history available to Mamba while keeping the DiT context fixed.

\paragraph{Recent-view encoding and earlier history both contribute.}
We compare an OASIS DiT LoRA baseline with two $d_m=2048$ Mamba variants. All use the same pretrained OASIS initialization and the same 32-frame DiT window. The two Mamba variants start from the same Stage~1 weights and train independently. The two-frame variant resets Mamba for each target $t$ and reads only $t-2$ and $t-1$ and their outgoing actions during training and rollout. At 10k updates, we evaluate teacher-forced $x_0$ latent MSE on 96 validation trajectories and closed-loop generation on 240 paired TURN test trajectories (DDIM10, seed 0).

\begin{figure}[H]
  \centering
  \includegraphics[width=\columnwidth]{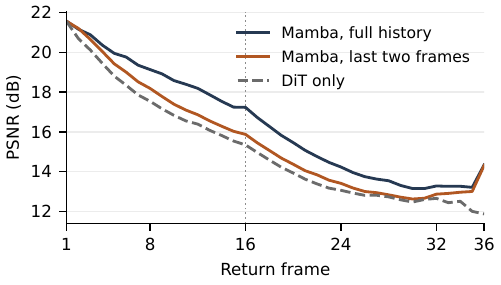}
  \caption{PSNR by return frame. Each point averages the test trajectories that reach that frame.}
  \label{fig:exp-oasis-history-length}
\end{figure}

Two-frame Mamba improves closed-loop PSNR by 0.46~dB over DiT alone, and full-history Mamba adds a further 0.90~dB (Table~\ref{tab:exp-oasis-history-length} and Fig.~\ref{fig:exp-oasis-history-length}). The two-frame gain supports the use of Mamba to encode recent views, and the larger full-history gain indicates that the state also carries useful information from earlier frames.

\begin{table}[H]
  \centering
  \small
  \setlength{\tabcolsep}{3pt}
  \begin{tabular}{@{}lrrrr@{}}
    \toprule
    History in Mamba & Val. MSE $\downarrow$ & PSNR $\uparrow$ & SSIM $\uparrow$ & LPIPS $\downarrow$ \\
    \midrule
    DiT only & 0.073174 & 16.433 & 0.4953 & 0.3993 \\
    Last two frames & 0.066796 & 16.890 & 0.5189 & 0.3645 \\
    Full history & \textbf{0.066663} & \textbf{17.785} & \textbf{0.5462} & \textbf{0.3002} \\
    \bottomrule
  \end{tabular}
  \caption{Teacher-forced validation MSE and closed-loop test quality on TURN at Stage~2 step 10k.}
  \label{tab:exp-oasis-history-length}
\end{table}

\end{document}